\documentclass{article}

\usepackage[T1]{fontenc}
\usepackage{microtype}
\usepackage{graphicx}
\usepackage{booktabs,array}
\usepackage{multirow}
\usepackage{tikz}
\PassOptionsToPackage{hyphens}{url}
\usepackage[hyperfootnotes=false]{hyperref}

\usepackage[preprint]{icml2027}
\makeatletter
\renewcommand{\Notice@String}{}
\renewcommand{\printAffiliationsAndNotice}[1]{\global\icml@noticeprintedtrue%
  \stepcounter{@affiliationcounter}%
  {\let\thefootnote\relax\footnotetext{\hspace*{-\footnotesep}\ificmlshowauthors #1\fi%
      \forloop{@affilnum}{1}{\value{@affilnum} < \value{@affiliationcounter}}{
        \textsuperscript{\arabic{@affilnum}}\ifcsname @affilname\the@affilnum\endcsname%
          \csname @affilname\the@affilnum\endcsname%
        \else
          {\bf AUTHORERR: Missing \textbackslash{}icmlaffiliation.}
        \fi
      }.%
      \ifdefined\icmlcorrespondingauthor@text
         { }Correspondence to: \icmlcorrespondingauthor@text.
      \else
        {\bf AUTHORERR: Missing \textbackslash{}icmlcorrespondingauthor.}
      \fi
    }%
  }%
}
\makeatother

\usepackage{amsmath}
\usepackage{mathtools}
\usepackage{amsthm}
\usepackage{newtxmath}

\hypersetup{
  pdfauthor={Haoqi Wang, Yujie Cui, Bo Li},
  pdftitle={Same Function, Different Edits},
  pdfsubject={},
  pdfkeywords={Model Editing, Reparameterization, SwiGLU, Language Models}
}

\theoremstyle{plain}
\newtheorem{theorem}{Theorem}
\newtheorem{proposition}{Proposition}
\newtheorem{lemma}{Lemma}
\theoremstyle{remark}

\DeclareMathOperator{\diag}{diag}
\DeclareMathOperator{\tr}{tr}
\DeclareMathOperator{\SiLU}{SiLU}

\definecolor{cteal}{HTML}{00726B}
\definecolor{cblue}{HTML}{0072B2}
\definecolor{corange}{HTML}{D55E00}
\definecolor{cpurple}{HTML}{7A5195}
\definecolor{cgray}{HTML}{595959}
\definecolor{clightgray}{HTML}{E6E6E6}

\newcommand{\nn}[1]{\lVert #1\rVert}
\newcommand{\Id}{\mathrm{I}}
\newcommand{\Wgate}{W_{\mathrm{g}}}
\newcommand{\bmid}{b^{\mathrm{mid}}}
\newcommand{\bgf}{b^{\mathrm{GF}}}
\newcommand{\bls}{b^{\mathrm{LS}}}

\icmltitlerunning{Same Function, Different Edits}

\begin{document}

\twocolumn[
  \icmltitle{Same Function, Different Edits}

\icmlsetsymbol{equal}{*}

\begin{icmlauthorlist}
\icmlauthor{Haoqi Wang}{equal,sei}
\icmlauthor{Yujie Cui}{equal,cs}
\icmlauthor{Bo Li}{sei}
\end{icmlauthorlist}

\icmlaffiliation{sei}{School of Electronics and Information, Northwestern Polytechnical University, Xi'an, 710129, China}
\icmlaffiliation{cs}{School of Computer Science, Northwestern Polytechnical University, Xi'an, 710129, China}

\icmlcorrespondingauthor{Bo Li}{libo803@nwpu.edu.cn}

  \icmlkeywords{Model Editing, Reparameterization, SwiGLU, Language Models}

  \vskip 0.3in
]

\printAffiliationsAndNotice{\icmlEqualContribution}

\begin{abstract}
SmoothQuant and AWQ rescale the channels of a language model to reduce quantization error, changing its weights while preserving the function it computes in exact arithmetic. We find that even when the knowledge editor and the editing requests are held fixed, such rescaling can change both the overall success rate and which requests succeed.
By analyzing projected ridge regression in a common coordinate system, we show that rescaling can alter the directions in which an editor may update the weights as well as the cost of moving along those directions. We further show that these two effects can offset each other, such that restoring the original update directions alone can make previously successful edits fail.
Motivated by this interaction, we propose a method that incorporates normalization gains into the balancing of the up and down projections in SwiGLU blocks, aligning both the update directions and their costs without requiring knowledge of the original scaling factors.
Across three language models, adding our rule to the batch-reset and sequential variants of AlphaEdit increased the fraction of CounterFact requests that succeeded on the original model and both rescaled copies by \mbox{1.1--10.9} percentage points.
\end{abstract}

\section{Introduction}
\label{sec:intro}

SmoothQuant (SQ) and AWQ exploit a simple property of linear layers to reduce quantization error in language models \citep{xiao2023smoothquant,lin2024awq}. Dividing the activation of an input channel by a positive factor and multiplying the corresponding weights by the same factor leaves that channel's contribution to the output unchanged. The original model and its rescaled copy therefore compute the same function in exact arithmetic, even though their weights and intermediate activations differ.

In knowledge editing, activations and weights play different roles. ROME and MEMIT, for example, treat the feedforward layers of a Transformer as associative memories \citep{meng2022rome,meng2023memit}. To revise a fact, they use intermediate activations as keys and update the weights to associate those keys with new values. To preserve other facts, AlphaEdit further uses activation statistics collected from background text to restrict the directions in which the weights can change \citep{fang2025alphaedit}. A scaling factor that cancels in the forward pass can thus influence the constraints on an edit.

Previous work has shown that model compression can interfere with knowledge editing \citep{kolbeinsson2025composable}. Since lossy compression can change the function a model computes, this finding leaves a more fundamental question open. Can a knowledge edit succeed on one set of weights and fail on another that represents the same function? We study this question before low-bit quantization, using the same editor to compute weight updates separately for the original model and its rescaled copies given identical editing requests.

\begin{figure*}[t]
\centering
\input{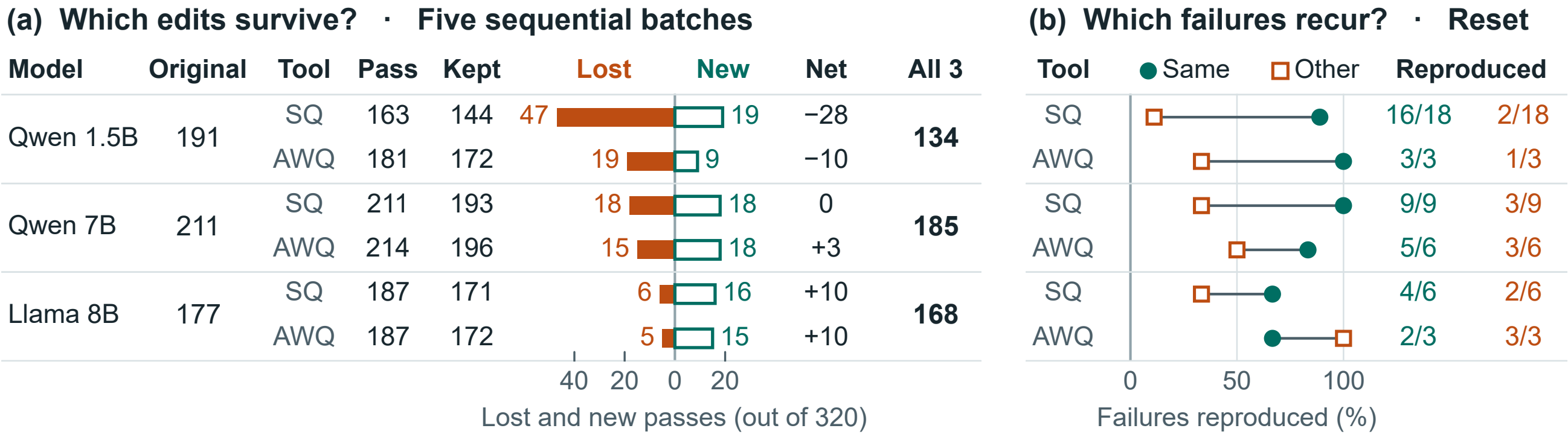}
\caption{\textbf{Original successes can disappear even when the total rises.} (a) Sequential AlphaEdit in SPHERE, 320 requests per model. \emph{Pass} counts successes on each copy, \emph{Kept} those shared with the original, and \emph{All 3} those shared by the original, LMDeploy SmoothQuant (SQ) and MIT AWQ. On Llama the two copies each pass 187 requests but share only 178. (b) In a separate batch-reset study, 39 of 45 full-copy failures recur under the same tool's channel scales alone, 14 under the other tool's scales and 12 under both.}
\label{fig:match}
\end{figure*}

\textbf{Channel rescaling can change which edits succeed.} It can also change the overall success rate. Using the AlphaEdit implementation in SPHERE \citep{liu2026sphere}, we applied the same five successive batches of CounterFact requests to each version. An edit succeeds if the model favors the new answer on the target prompt and its paraphrase, and the original answer on two neighborhood prompts about other subjects. Both rescalings lowered the success rate on Qwen2.5-1.5B and raised it on Llama-3.1-8B (Figure~\ref{fig:match}a). On Qwen2.5-7B, the original model and its SQ copy each passed 211 of 320 requests, while the AWQ copy passed 214. Yet 26 of the requests that succeeded on the original model failed on the SQ copy, the AWQ copy, or both.

To further examine the effect of channel rescaling on knowledge editing, we conducted a separate experiment using a hard-projection variant of AlphaEdit with fixed editing targets and a reset after each batch. Rescaling only the intermediate channels of the edited layers reproduced most of the failures observed under full preprocessing (Figure~\ref{fig:match}b). To understand this finding, we analyze the original and rescaled projected ridge regression problems in a common coordinate system. The projection determines which directions the editor can use to update the weights, while the ridge penalty determines the cost of each update. With aligned editing histories, we show that the two representations yield equivalent updates for every input if and only if they allow the same updates at the same cost (Proposition~\ref{prop:ridge}).

\textbf{Restoring the original writable subspace can increase failures.} Channel rescaling can change both the available directions and the cost of an update, and these two effects can offset each other. For example, rescaling can increase the cost of an update while opening up additional directions that help the editor fit the target. Restoring the original writable subspace alone then removes these additional directions while leaving the higher cost in place. We observed this effect in a controlled rescaling experiment with strong damping. Under the rescaled penalty, restoring the original subspace increased the number of failed edits on all three models. Under the original penalty, the same intervention reduced failures on all three models (Table~\ref{tab:intervene}).

Once the projector excludes a direction, adjusting the penalty cannot recover it. We therefore establish a common coordinate system before constructing the projector. In a SwiGLU block, rescaling an input channel changes the corresponding column of the up projection and the normalization gain by reciprocal factors. These changes cancel in the product of the up-projection matrix and the normalization gains. \textbf{We therefore propose a gain-folded rule that aligns update directions and costs.} The rule balances this effective up projection against the down projection without requiring the original scaling factors (Section~\ref{sec:frame-forecast}).

To measure how often the same edit succeeds across parameterizations, we define \emph{joint success} as the fraction of requests that succeed on the original model and both fully preprocessed copies. Gain folding increased joint success on all three language models under both sequential and batch-reset editing. Across the six settings, the improvement over the corresponding AlphaEdit variant without gain folding ranged from \mbox{1.1 to 10.9} percentage points (Table~\ref{tab:main_tools}).

\section{The Effect of Channel Rescaling on Knowledge Editing}
\label{sec:setup}

\subsection{Following the Same Request}
\label{sec:setup-metrics}

To follow an edit across parameterizations, we start from a BF16 checkpoint ($O$) and make two floating-point copies using LMDeploy SmoothQuant ($L$) and MIT AWQ ($F$) \citep{internlm2023lmdeploy,mithanlab2024llmawq}. Both tools rescale weights throughout the network, including attention. AWQ simulates 4-bit quantization when choosing scales. We stop both procedures before integer packing, although BF16 rounding already introduces small differences between versions (Table~\ref{tab:protocol-preedit}).

Each CounterFact request specifies an old answer and a replacement. The model should favor the replacement on the target prompt and its first paraphrase, and the old answer on two neighborhood prompts about other subjects. For each prompt we score both answers by mean token log probability. The margin is the score of the required answer minus that of the alternative. We count a success only if the edit yields four strictly positive margins, regardless of the initial ranking. This measures preference between candidates. Free generation and broader effects require separate tests \citep{cohen2024ripple,simon2026seed}.

For an editor $m$, let $O_m,L_m,F_m$ denote the requests that pass on the respective versions. Their intersection $J_m=O_m\cap L_m\cap F_m$ records \textbf{joint success}. The four decisions reveal changes that a pass count misses. A request can fail on every version, for instance, but on different prompts. We count one \textbf{flip} per request whenever any decision differs. In sequential editing on 7B, 59 requests flipped between $O$ and SQ, yet only 36 changed pass status. The corresponding counts were 48 and 33 for AWQ and 77 and 53 across all versions. We checked these changes post hoc. Before editing, all four decisions matched the original for 36 of 36 such requests on SQ and 32 of 33 on AWQ.

Switching editors can change which requests pass even on the original model. To track previously successful edits, we fix the set $O_N$ that the native editor passed on the original. We measure retention by $|O_N\cap J_m|$ when retesting all three versions and by $|O_N\cap L_m\cap F_m|$ when retesting only the two rescaled copies.

\subsection{Two Rescalings of a Gated MLP}
\label{sec:setup-group}

To see how rescaling can affect an edit, consider the weight matrix that the editor updates. We edit the down projection $D$ of a bias-free SwiGLU block \citep{zhang2019rmsnorm,shazeer2020glu}. Let $z$ be the RMS-normalized input before the diagonal gain $\Gamma=\diag(\gamma)$. The gate and up projections $\Wgate,U$ form a key with $p$ channels. The key and the block output are
\begin{equation}
 k(z)=\SiLU(\Wgate\Gamma z)\odot (U\Gamma z),\quad f(z)=Dk(z).
 \label{eq:swiglu}
\end{equation}
Two rescalings act on this block. The positive diagonal matrices $S$ and $T$ rescale the intermediate and input channels, respectively, giving
\begin{equation}
 (D',U',\Wgate',\Gamma')=(DS,S^{-1}UT,\Wgate T,T^{-1}\Gamma).
 \label{eq:ts-action}
\end{equation}
The gate output is unchanged, so $k'=S^{-1}k$ and $D'k'=Dk$. The same cancellation holds after editing if $\Delta D'=\Delta D\,S$. Whether the editor computes such an update depends on how it uses the keys. In particular, rescaling changes their second moment on background data from $C=\mathbb{E}[kk^\top]$ to $S^{-1}CS^{-1}$. An editor that uses this matrix to select update directions may therefore select different directions on the two copies.

\subsection{Do the Same Edits Fail When Only Intermediate Channels Are Rescaled?}
\label{sec:matching}

Full preprocessing changes many layers at once. To isolate $S$, we pair each full copy with a copy that applies the same $S$ only to the edited layers. These controls, $L_S$ and $F_S$, leave input gains, attention and all other layers unchanged. We transform the original moment analytically for the controls and recompute it by forward passes for the full copies. In this separate experiment, a hard-projection variant of AlphaEdit \citep{fang2025alphaedit} uses targets from $O$ and resets after each batch of 64 requests. We edit layers 4--8 of Qwen2.5-1.5B, Qwen2.5-7B and Llama-3.1-8B Instruct \citep{qwen2024qwen25,grattafiori2024llama3} on the same two sets of 320 requests each.

\paragraph{Matching failures by request.}
At threshold $0.02$ and damping $10$, we retain requests that the native editor passed on $O$ in all three runs (full preprocessing, isolated scales and the control in \S\ref{sec:coupling-exp}). This leaves 383, 438 and 284 requests in model order. Testing each on both full copies gave 45 failures in 2,210 trials ($2.0\%$). We then matched failures by request and tool in a post hoc analysis. Isolated scaling reproduced 39 of the 45 failures, down to all four prompt decisions. Twenty-five involved only write checks and fourteen only neighborhood checks. Conversely, 39 of the 41 failures under isolated scaling also occurred on the corresponding full copy.

\paragraph{Specificity to the choice of scales.}
Matching the same failures against the \emph{other} tool's scales gave only 14 matches (Figure~\ref{fig:match}b). The difference was larger for $L$ (29 versus 7) than for $F$ (10 versus 7). The two Qwen models accounted for 24 of the 25 additional matches. On Llama the totals were six and five, and the order reversed for $F$. Omitting any one of the ten batches across all models and tools left a difference of 21--24 matches (Appendix~\ref{app:matching}).

The same scales often reproduced the same failures despite differences in rounding, moment estimation and operations elsewhere in the network. To understand how those scales affect the update itself, we next hold the rescaled weights fixed and vary the constraints on the editor.

\section{The Interaction Between the Writable Subspace and the Update Penalty}
\label{sec:coupling}

\subsection{Two Conditions for the Same Edit}
\label{sec:coupling-theory}

A hard projector protects directions with large second moments on background data by retaining only eigendirections with eigenvalues below a threshold $\tau>0$. The retained directions span the writable subspace $\mathcal V=\operatorname{range}(P)$, where $P=\mathbf{1}_{[0,\tau)}(C)$. Write a row of $\Delta D$ as a column $x$. For a key $k$ and unit target, with fixed history $\Sigma_0\succeq0$ and damping $\lambda>0$, the editor solves
\begin{equation}
 x(k)=\arg\min_{x\in\mathcal V}
 (1-k^\top x)^2+x^\top\Sigma_0 x+\lambda\nn{x}_2^2 .
 \label{eq:ridge}
\end{equation}
For a scalar target, multiplying the unit-target solution by the target gives the corresponding update. In a batch, the editor fits several key--target pairs in the same subspace.

To compare the two representations in the same coordinates, substitute $x'=Sx$ into the rescaled problem. The fitting error is unchanged, as is the history term when $\Sigma_0'=S^{-1}\Sigma_0S^{-1}$. Two differences remain possible. The rescaled subspace $\mathcal V'$ maps back to $S^{-1}\mathcal V'$, which may differ from $\mathcal V$. Even for updates feasible in both spaces, the new penalty $\lambda' x^\top S^2 x$ can change their relative costs.

\begin{proposition}[When scalar damping suffices]
\label{prop:ridge}
For fixed subspaces $\mathcal V,\mathcal V'$ independent of $k$, a positive diagonal matrix $S$, a congruently transformed history as above, and $\lambda,\lambda'>0$, the two solutions of~\eqref{eq:ridge} satisfy $x'(S^{-1}k)=Sx(k)$ for all $k\in\mathbb R^p$ if and only if
\begin{equation}
 \mathcal V'=S\mathcal V,\qquad \lambda' PS^2P=\lambda P.
 \label{eq:ridge-cond}
\end{equation}
\end{proposition}
\begin{proof}
These conditions equate the pulled-back feasible subspaces and objectives. Conversely, given an orthonormal basis $Q$ of a feasible subspace and a penalty matrix $R$, the derivative of the solution at $k=0$ is $Q[Q^\top(\Sigma_0+R)Q]^{-1}Q^\top$, or zero on the trivial zero subspace. Matching derivatives first forces equal ranges and then equates the two penalty forms restricted to that common subspace, yielding~\eqref{eq:ridge-cond} (Appendix~\ref{app:proof-ridge}).
\end{proof}

The requirement that updates agree for \emph{all} keys is essential. A particular edit may agree by chance. A single damping coefficient can match costs in every writable direction only if the restricted quadratic form is isotropic. Nor can a threshold always recover the original directions. For $C=\diag(1,4)$, $\tau=2$ and $S=\diag(1,2)$, rescaling makes the moment matrix the identity. No threshold can then select the first direction alone.

\begin{table*}[t]
\caption{\textbf{The penalty can reverse the effect of restoring the writable subspace.} We count failures among the $n$ original passes shared by both damping levels in each run. Starting from $N$, we restore the space ($M$), the penalty ($V$) or both ($R$). Columns $M{-}N$ and $R{-}V$ measure the same intervention under the rescaled and original penalties. Positive values mean more failures. $\mathrm C$ denotes the continuous control and $L_S,F_S$ the isolated tool scales. The last two columns average the relative target residual at layer 4 over ten batches.}
\label{tab:intervene}
\centering
\small\setlength{\tabcolsep}{2.1pt}
\renewcommand{\arraystretch}{1.05}
\begin{tabular*}{\textwidth}{@{\extracolsep{\fill}}llr rrrr >{\color[HTML]{135E68}}r>{\color[HTML]{135E68}}r rrrr >{\color[HTML]{135E68}}r>{\color[HTML]{135E68}}r rr@{}}
\toprule
 & & & \multicolumn{6}{c}{Failures at $\lambda=10$} & \multicolumn{6}{c}{Failures at $\lambda=1$} & \multicolumn{2}{c}{Residual, $\lambda{=}10$} \\
\cmidrule(lr){4-9}\cmidrule(lr){10-15}\cmidrule(lr){16-17}
Model & Scales & $n$ & $N$ & $M$ & $V$ & $R$ & $M{-}N$ & $R{-}V$ & $N$ & $M$ & $V$ & $R$ & $M{-}N$ & $R{-}V$ & $M$ & $N$ \\
\midrule
Qwen 1.5B & $\mathrm{C}$ & 381 & 18 & 77 & 12 & 1 & $\mathbf{+59}$ & $\mathbf{-11}$ & 14 & 6 & 12 & 0 & $\mathbf{-8}$ & $\mathbf{-12}$ & 0.470 & 0.292 \\
 & $L_S$ & 381 & 16 & 5 & 20 & 0 & $-11$ & $-20$ & 18 & 5 & 12 & 1 & $-13$ & $-11$ & 0.007 & 0.306 \\
 & $F_S$ & 381 & 2 & 1 & 5 & 1 & $-1$ & $-4$ & 0 & 2 & 4 & 1 & $+2$ & $-3$ & 0.040 & 0.056 \\
\midrule
Qwen 7B & $\mathrm{C}$ & 438 & 13 & 32 & 4 & 0 & $\mathbf{+19}$ & $\mathbf{-4}$ & 9 & 5 & 6 & 2 & $\mathbf{-4}$ & $\mathbf{-4}$ & 0.431 & 0.372 \\
 & $L_S$ & 438 & 9 & 2 & 8 & 0 & $-7$ & $-8$ & 10 & 4 & 9 & 0 & $-6$ & $-9$ & 0.006 & 0.033 \\
 & $F_S$ & 438 & 6 & 1 & 5 & 1 & $-5$ & $-4$ & 6 & 2 & 4 & 1 & $-4$ & $-3$ & 0.039 & 0.053 \\
\midrule
Llama 8B & $\mathrm{C}$ & 283 & 192 & 197 & 3 & 0 & $\mathbf{+5}$ & $\mathbf{-3}$ & 4 & 2 & 2 & 0 & $\mathbf{-2}$ & $\mathbf{-2}$ & 0.805 & 0.801 \\
 & $L_S$ & 286 & 3 & 4 & 6 & 2 & $+1$ & $-4$ & 4 & 6 & 1 & 1 & $+2$ & $0$ & 0.311 & 0.314 \\
 & $F_S$ & 286 & 2 & 0 & 4 & 3 & $-2$ & $-1$ & 2 & 3 & 2 & 1 & $+1$ & $-1$ & 0.400 & 0.402 \\
\bottomrule
\end{tabular*}

\end{table*}

\subsection{When Does Restoring the Writable Subspace Increase Failures?}
\label{sec:coupling-exp}

Restoring the original subspace can make an edit harder if the extra directions available after rescaling help offset a higher penalty. This tradeoff is explicit under uniform scaling $S=c\Id$. In the original coordinates the eigenvalue cutoff becomes $c^2\tau$ and the penalty coefficient becomes $\lambda c^2$. For $c>1$, the editor pays more for a given update but may gain directions that improve the fit. Restoring the subspace removes those directions while leaving the higher cost in place. For $c<1$, the cost falls but directions may be lost. With nonuniform scaling, neither space need contain the other.

To isolate the effect of the subspace, we hold the rescaled BF16 weights fixed and restore the original subspace under each of two penalties. The native editor $N$ uses $\mathcal V'$ and $\lambda\|x'\|^2$. Given the scales and, when needed, the original protected basis, we restore the subspace to $S\mathcal V$ ($M$), the penalty to $\lambda\|S^{-1}x'\|^2$ ($V$), or both ($R$). Thus $N\to M$ restores the subspace under the rescaled penalty and $V\to R$ under the original penalty (Table~\ref{tab:intervene}).

\paragraph{Subspace restoration under two penalties.}
We make both comparisons with each tool's isolated scales $L_S,F_S$ and with a continuous control $\mathrm C$. The control uses SmoothQuant-style scales computed from peak activations and weights. These scales tend to be larger than those of either tool (Table~\ref{tab:app-scale-anatomy}). Within each run, Table~\ref{tab:intervene} follows the same requests at both damping levels by retaining those that passed on the original at both levels.

Under strong damping in $\mathrm C$, changing the penalty reversed the effect of restoring the subspace on all three models. On Qwen 7B, for example, 438 requests passed on the original at both damping levels. At $\lambda=10$, restoring the subspace raised failures from 13 to 32 under the rescaled penalty and reduced them from four to zero under the original penalty. In the order shown in Table~\ref{tab:intervene}, the changes were $+59,+19,+5$ for $M{-}N$ and $-11,-4,-3$ for $R{-}V$. The differences between these effects shrank from $70,23,8$ at $\lambda=10$ to $4,0,0$ at $\lambda=1$.

\paragraph{Write and neighborhood failures at different damping levels.}
Even with the form of the rescaled penalty fixed, lowering the damping reversed which subspace retained more edits under $\mathrm C$. At $\lambda=10$, 97 model--request pairs passed only under $N$ and 14 only under $M$. On all 97, $M$ failed a write check but passed both neighborhood checks. At $\lambda=1$, both rules passed 93 of those pairs. Across the full set of shared original successes at this lower damping level, five pairs passed only under $N$ and 19 only under $M$. For all 19, $N$ failed only on neighborhood prompts. At $\lambda=1$, the net gains from $N\to M$ were 8, 4 and 2 edits across the three models.

In a separate check, we rounded the scales to powers of two. Restoring both the subspace and the penalty then reproduced all 5,120 candidate scores and all 50 weight writebacks on each model (Appendix~\ref{app:controlled}).

\paragraph{Tool scales at the same damping.}
The continuous control can produce far more failures than either tool. At damping 10, we compared the 284 Llama requests that passed on the original in all three runs (Figure~\ref{fig:match}b). Native editing lost 193 under $\mathrm C$, versus six and three on the full $L,F$ copies. With either tool's isolated scales, restoring the subspace helped both Qwen models even at $\lambda=10$. On 7B, $L_S$ enlarged the protected subspace at layer 4 from 2,083 to 12,608 dimensions. Restoring the original subspace reduced the residual from $0.033$ to $0.006$ and failures from nine to two. On Llama the dimension rose from 22 to 63. Restoring the subspace changed the count by only one or two failures, comparable to the count remaining under $R$ (Appendix~\ref{app:scale-arms}).

The two interventions also recovered different requests. Of the 39 failures reproduced with isolated tool scales in \S\ref{sec:matching}, restoring the subspace alone ($M$) recovered 30 and restoring the penalty alone ($V$) recovered 13. Restoring both ($R$) recovered 37. Four of these 37 required both changes. Across all 2,210 trials with isolated scales, counting newly introduced failures as well, $R$ reduced the total from 41 to four (Appendix~\ref{app:scale-arms}).

\section{Aligning Update Directions and Costs via Gain Folding}
\label{sec:frame-forecast}

\subsection{Balancing the Effective Up Projection and the Down Projection}
\label{sec:frame-align}

The interventions above use the original scales and, in some cases, the original protected subspace. Neither may be available with a rescaled checkpoint. Once the projector excludes a direction, changing the penalty cannot recover it (Proposition~\ref{prop:ridge}). We therefore align the keys before constructing the projector. If a positive diagonal matrix $B$ transforms as $B'=BS$, then $B'k'=Bk$. The editor can then select directions and assign costs in the same coordinates on both versions.

For intermediate rescaling alone, the two projections supply the required scales. Let $d_i$ be column $i$ of $D$ and $u_i^\top$ row $i$ of $U$. Balancing their norms gives $b_i^{\mathrm{mid}}=\sqrt{\nn{d_i}_2/\nn{u_i}_2}$ (rule $E$). This cancels $S$, but rescaling the input channels in~\eqref{eq:ts-action} introduces an extra factor,
\begin{equation}
 (\bmid_i)'=s_i\bmid_i e^{\rho_i},\qquad
 \rho_i=\tfrac12\log\frac{\nn{u_i}_2}{\nn{u_i^\top T}_2}.
 \label{eq:mid-drift}
\end{equation}
This factor can move eigenvalues across the cutoff even when $T$ is uniform. The input rescaling cancels in the effective up projection acting on $z$, since $U'\Gamma'=S^{-1}U\Gamma$. Balancing $U\Gamma$ against $D$ therefore gives the \textbf{gain-folded rule} $G$,
\begin{equation}
 \bgf_i=\sqrt{\frac{\nn{d_i}_2}{\nn{u_i^\top\Gamma}_2}},
 \qquad B=\diag(\bgf).
 \label{eq:gain-folded}
\end{equation}
For a channel with two positive norms, this is the unique positive scale that equalizes $\nn{d_i/b_i}_2$ and $\nn{b_i u_i^\top\Gamma}_2$. Such channels form the initial active set $\mathcal A_0$, which includes every channel in our experiments. Uniqueness follows from balance. Equivariance alone also permits choices such as $b_i=\nn{d_i}_2$. Folding the gain into the norm calculation leaves the model's forward pass unchanged.

\begin{algorithm}[t]
\caption{Editing in a common frame at step $t$}
\label{alg:frame}
\begin{algorithmic}
 \STATE Skip empty $\mathcal A_0$. On $\mathcal A_0$ both copies freeze $B_t=B_0$ or both recompute~\eqref{eq:gain-folded} with positive active norms.
 \STATE Map $D^*=DB_t^{-1}$, $K^*=B_tK$, $C^*=B_tCB_t$.
 \STATE For $t>0$ transport cached state $\Xi_t$ from the preceding frame with $R_t=B_tB_{t-1}^{-1}$. Start from identical state.
 \STATE Run the editor on $D^*,K^*,C^*$, residual targets $Y$ and aligned state. Form any projector from $C^*$.
 \STATE Write $\Delta D=\Delta D^*B_t$ (zero outside $\mathcal A_0$). Update state in this frame, mapping new keys by $B_t$.
\end{algorithmic}
\end{algorithm}

\begin{theorem}[Equivariance to both MLP scalings]
\label{thm:wrap}
Let the edited blocks satisfy~\eqref{eq:ts-action} and all other submaps agree over $\mathbb R$. Both copies follow Algorithm~\ref{alg:frame} with identical initial working state, edit order, frame policy and deterministic rules for solving, tie-breaking, state transport and state updates. At every step assume $K'=S^{-1}K$, $C'=S^{-1}CS^{-1}$ and $Y'=Y$. If these rules use only aligned inputs, then $\Delta D'=\Delta D\,S$ at every edited layer and batch, preserving functional equality.
\end{theorem}
\begin{proof}
The active sets agree, and~\eqref{eq:gain-folded} yields $B'_t=B_t S$, so $D^*,K^*,C^*$ and the transport ratios $R_t$ match across copies. Starting from the same state, the two copies therefore produce identical updates in working coordinates. Multiplying by $B'_t$ gives $\Delta D'=\Delta D\,S$. The updated blocks therefore compute the same function and yield identical post-edit working keys. The result follows by induction (Appendix~\ref{app:proof-wrap}).
\end{proof}

In practice, BF16 rounding and independently fitted targets can break input alignment. Even when the inputs align exactly, the guarantee concerns agreement across versions. It leaves open which of the native editor's successes the new rule retains.

\paragraph{Equivariance and retention.}
The distinction arises because $G$ also changes the optimization problem on $O$. It replaces $C$ with $BCB$ and, in original coordinates, induces the penalty matrix $\lambda B^{-2}$. If the native editor produces different functions on two equivalent copies, an equivariant rule cannot reproduce both. Reproducing a particular past update requires reference information. We therefore report retention alongside joint success.

\paragraph{A single correction per layer.}
To isolate the role of channelwise correction, we construct a baseline $H$ that uses the same normalization gains as $G$ but applies one scalar per layer. Multiplying all the scales in $E$ by the same factor preserves their ratios within the layer. We choose the factor
\begin{equation}
 \bls_i=a\bmid_i,\qquad
 \log a=\tfrac1p\sum_i\log(\bgf_i/\bmid_i).
 \label{eq:layer-scaled}
\end{equation}
Here $p$ counts active channels. Writing $\bar\rho$ for the mean log drift within a layer gives $\log a'=\log a-\bar\rho$ and hence
\begin{equation}
 (\bls_i)'=s_i\bls_i\exp(\rho_i-\bar\rho).
 \label{eq:ls-drift}
\end{equation}
Subtracting the layer mean makes $H$ the scalar correction with the least squared log drift. The largest absolute deviation, however, is at least half the range of $\rho_i$ for any scalar correction (Appendix~\ref{app:scalar-limit}). Under the theorem's assumptions, $G$ also removes the deviations that remain after centering.

\subsection{Predicting the First-Layer Response}
\label{sec:forecast}

When most of the drift is shared within a layer, a joint shift in threshold and damping can approximate how the rescaled model responds under $E$. Consider the first edited layer, where the history is zero. For working keys and second moment $K,C$, write $P(u)=\mathbf{1}_{[0,u)}(C)$ and $J(u)=K^\top P(u)K$. Given residual targets $Y$, the fitted change is $\Delta D^*K=Y A$, where
\begin{equation}
 A(u,\lambda)=J(u)(J(u)+\lambda\Id)^{-1}.
 \label{eq:response}
\end{equation}
For a single key, $A$ is a scalar \citep{liu2026gedit}. In a batch, the Gram matrix couples the responses to different keys \citep{meng2023memit,schroder2026calibrated}. For $Y\ne0$, weighting the response by the targets gives the normalized decrease in the regularized objective, $\tr(Y^\top Y A)/\nn{Y}_F^2$ (Appendix~\ref{app:proof-inertia}).

The layerwise correction links this response to both hyperparameters. On copy $X$, multiplying the coordinate scales by $a_X$ multiplies the second moment and, at the corresponding cutoff, the projected Gram matrix by $a_X^2$. Thus $A_{H_X}(\tau,\lambda)=A_{E_X}(\tau/a_X^2,\lambda/a_X^2)$ exactly. If $H$ nearly aligns the keys and moments across copies, the original spectrum and the two unedited models give the prediction
\begin{equation}
 A_{E_X}(\tau,\lambda)\approx A_{E_O}(\tau r,\lambda r),
 \qquad r=(a_X/a_O)^2.
 \label{eq:cross-forecast}
\end{equation}
For $r>1$, the higher cutoff can make more directions available, while the stronger penalty discourages larger updates. Within a single batch, the balance between these effects can differ by direction.

\begin{proposition}[Response inertia]
\label{prop:inertia}
For fixed $K,C,\tau$ and positive $r,\lambda$, $A(\tau r,\lambda r)-A(\tau,\lambda)$ and $J(\tau r)-rJ(\tau)$ have the same counts of positive, negative and zero eigenvalues.
\end{proposition}
\begin{proof}
Let $M_s=\Id+J(\tau s)/(\lambda s)$ and $Q=M_1^{-1/2}M_r M_1^{-1/2}$. The response difference is congruent to $\Id-Q^{-1}$, which has the inertia of $Q-\Id$ since $Q\succ0$. The latter is congruent to $(J(\tau r)-rJ(\tau))/(\lambda r)$.
\end{proof}

The same argument applies to the intervention in \S\ref{sec:coupling-exp}. At equal damping, the difference between the response matrices of $N$ and $M$ has the same counts of positive, negative and zero eigenvalues as $K'^\top(P_N-P_M)K'$. These counts are independent of $\lambda$. With keys and targets fixed, varying the damping can reverse the sign of the weighted response difference only if this matrix has both positive and negative eigenvalues (Appendix~\ref{app:two-key-case}).

\begin{table*}[t]
\caption{\textbf{Joint success and retention can move in opposite directions.} Joint success counts requests passing all four checks on all three copies. $H$ and $G$ differ by at most three joint passes. $H$ removes the layer means, which account for over $99.9\%$ of $E$'s squared log drift (Figure~\ref{fig:diagnosis}b). Fixed list rechecks $O_N$. Flips and per-copy totals use all requests.}
\label{tab:main_tools}
\centering
\small\setlength{\tabcolsep}{2.1pt}
\renewcommand{\arraystretch}{1.08}
\begin{tabular*}{\linewidth}{@{\extracolsep{\fill}}lrrrrrrrrr@{}}
\toprule
 & \multicolumn{4}{c}{Joint passes $\uparrow$} & \multicolumn{5}{c}{Native $\to$ gain-folded} \\
\cmidrule(lr){2-5}\cmidrule(lr){6-10}
Model & $N$ & $E$ & $H$ & $G$ & Fixed list $/\,|O_N|$ & Flips $\downarrow$ & Original & SQ & AWQ \\
\midrule
\multicolumn{10}{@{}l}{\textit{Reset after each batch $\cdot$ adapted AlphaEdit $\cdot$ shared targets $\cdot$ 960 requests}} \\
Qwen2.5-1.5B & 529 & 552 & 561 & \textbf{563} & $529{\to}560$ / 568 & $86{\to}21$ & $568{\to}570$ & $548{\to}570$ & $569{\to}567$ \\
Qwen2.5-7B   & 616 & \textbf{632} & 630 & 627 & $616{\to}624$ / 639 & $47{\to}26$ & $639{\to}639$ & $632{\to}637$ & $635{\to}636$ \\
Llama-3.1-8B & 404 & 339 & \textbf{482} & \textbf{482} & $404{\to}402$ / 414 & $126{\to}19$ & $414{\to}488$ & $463{\to}488$ & $450{\to}489$ \\
\midrule
\multicolumn{10}{@{}l}{\textit{Five sequential batches $\cdot$ SPHERE $\cdot$ recomputed targets $\cdot$ 320 requests}} \\
Qwen2.5-1.5B & 134 & 165 & 168 & \textbf{169} & $134{\to}168$ / 191 & $127{\to}52$ & $191{\to}183$ & $163{\to}194$ & $181{\to}181$ \\
Qwen2.5-7B   & 185 & 178 & 192 & \textbf{194} & $185{\to}191$ / 211 & $77{\to}56$ & $211{\to}216$ & $211{\to}215$ & $214{\to}211$ \\
Llama-3.1-8B & 168 & 146 & 186 & \textbf{188} & $168{\to}173$ / 177 & $47{\to}24$ & $177{\to}194$ & $187{\to}192$ & $187{\to}197$ \\
\bottomrule
\end{tabular*}
\end{table*}

\paragraph{From the first edited layer to the final prediction.}
We tested the prediction on the full copies in FP64 before writing back the updates. In all 18 model--group--tool comparisons, each covering five reset batches, shifting both threshold and damping gave lower normalized Frobenius error than shifting either alone. The error was $0.008$ to $0.131$ times that of predicting no change. The predicted counts of positive, negative and zero eigenvalues matched in all 90 batches, including the 31 with a positive eigenvalue (tolerance in Appendix~\ref{app:proof-inertia}).

Predicting the first layer's response does not settle whether the edit will succeed. Rescaling reduced the weighted response $\tr(Y^\top Y A)/\nn{Y}_F^2$ in every batch. After four further layers of editing under $E$, however, the rescaled copies gained 2--6 passes over the original in all four Qwen model--tool combinations, whereas Llama lost 69 on $L$ (Appendix~\ref{app:forecast}).

\section{Joint Success and Retention Across Parameterizations}
\label{sec:tools}

To evaluate the completed edits, we follow each request across the original model and both fully preprocessed copies. Both tools calibrate on the first eight of 400 WikiText-103 blocks of 512 tokens each \citep{merity2017pointer}. We edit the down projections in layers 4--8. We first fix $(\tau,\lambda)=(0.02,10)$, then let each method choose its settings on the original.

\subsection{Joint Success Can Rise as Retention Falls}
\label{sec:tools-main}

In the reset protocol, adapted AlphaEdit uses targets shared from $O$ and resets after each batch of 64 requests (15 batches per model). In the sequential protocol, SPHERE's AlphaEdit processes the first five batches with soft attenuation and accumulates key statistics across batches. It keeps the coordinate system fixed but refits the targets in each round. We evaluate all 320 requests after the fifth batch (Appendix~\ref{app:protocol-editors}).

\paragraph{Joint success across versions.}
Both $H$ and $G$ increased joint success and reduced flips relative to $N$ in all six model--protocol combinations (Table~\ref{tab:main_tools}). With $G$, 9 to 78 more requests passed on all three versions. The individual copies showed different patterns. SQ gained successes in all six settings. AWQ gained in three, tied in one and lost in two. On matched hardware for 7B and 8B, switching from $N$ to $G$ changed reset compute time by $-9.2\%$ to $+7.7\%$ (Appendix~\ref{app:runtime}).

\paragraph{Changes in answer preferences.}
One CounterFact request changes the headquarters of the United States Soccer Federation from Chicago to Mumbai. The answer for \emph{The A.V. Club} should remain Chicago. After sequential editing on Qwen 7B, all three versions favored Mumbai for the federation, but SQ also favored Mumbai for \emph{The A.V. Club}. Using $G$ restored the preference for Chicago on SQ (Appendix~\ref{app:robustness-reps}). AWQ already favored Chicago, but its lead over Mumbai grew from $7.55$ to $10.28$, close to the original model's $10.36$ under $G$. To capture such shifts, we compare each margin with its counterpart on the original under the same rule. The mean absolute gap over requests and prompts fell from $N$ to $G$ in all 12 settings (Table~\ref{tab:margin-gap}). In sequential editing on 7B, the AWQ gap fell from $1.614$ to $1.329$ overall and from $1.480$ to $1.225$ on the 252 requests with no flip between $O$ and AWQ under either rule.

\begin{figure*}[t]
\centering
\input{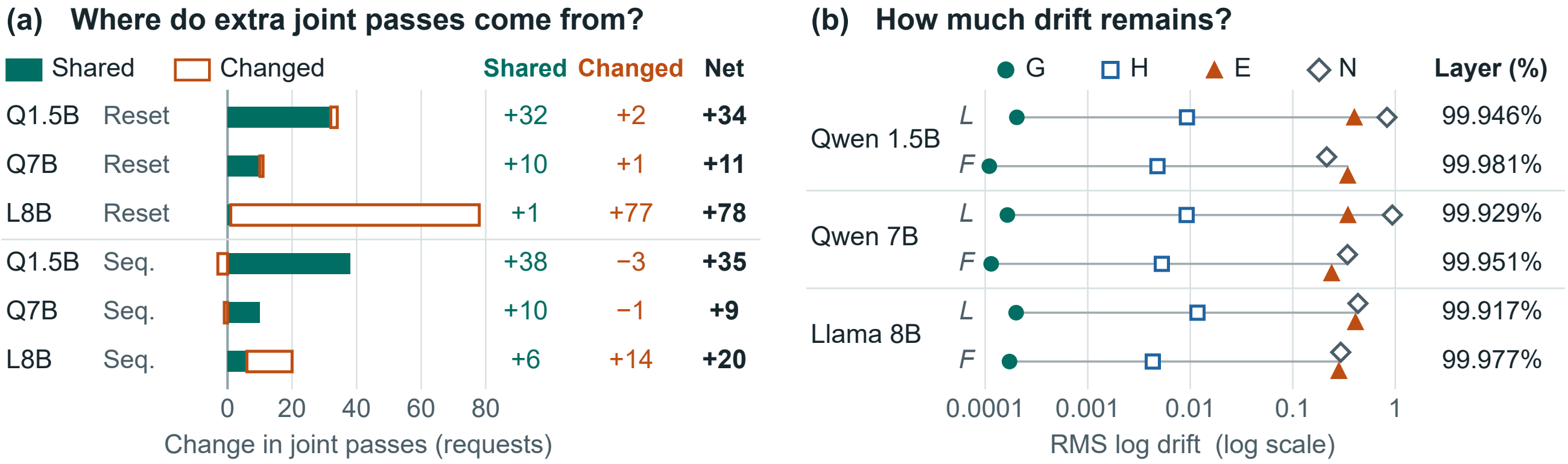}
\caption{\textbf{What changes when the editor uses a common frame?} (a) The joint-pass change from $N$ to $G$ decomposes via~\eqref{eq:start-decomp} into a contribution from shared original passes and a contribution from differences between the original pass sets, using 960 requests per model for reset and 320 for sequential. (b) Pre-edit root mean square log drift across layers 4--8 relative to each rule's own scale-adjusted original frame. Percentages report the fraction of $E$'s squared log drift explained by layer means, and overlapping symbols are offset vertically.}
\label{fig:diagnosis}
\end{figure*}

\paragraph{Retention of previously successful edits.}
The largest gain in joint success illustrates why retention needs a separate measure. On Llama with resets, $G$ added 78 joint successes ($404\to482$). Yet of the 414 requests that $N$ passed on the original, the number retained fell from 404 to 402. The two rules already differ in which requests they pass on the original. We decompose the change in joint success according to whether both rules or only one passed the request there,
\begin{align}
 |J_G|-|J_N|
 &= (|J_G\cap O_N|-|J_N\cap O_G|) \nonumber\\
 &\quad + (|J_G\setminus O_N|-|J_N\setminus O_G|).
 \label{eq:start-decomp}
\end{align}
On Llama, requests that both rules passed on the original contributed just $+1$. Requests on which the rules already disagreed on the original contributed the remaining $+77$ (Figure~\ref{fig:diagnosis}a).

On 7B with sequential editing, retention rose alongside joint success. Of the 211 native successes, $G$ retained 191, up from 185. It recovered 15 and lost nine others. Eight of the 11 requests that had failed only on SQ now passed on all three versions. All eight already passed on AWQ. Recovering them increased joint success without adding a single pass on AWQ.

\paragraph{Recovery on matched requests.}
We now return to the reset experiment in \S\ref{sec:matching} and count each of its 1,105 model--request pairs once. The 45 failures on full copies involved 38 pairs because a request could fail on both copies. The 39 failures reproduced by isolated scaling involved 34 pairs. Of these, 24 passed on all three versions under $G$ (Table~\ref{tab:trace}). Across the entire set, $G$ recovered 27 pairs and lost three. Rule $H$ recovered 28 and lost four. Both raised the joint count from 1,067 to 1,091. Rule $E$ recovered 31 but lost 52, including 47 on Llama.

\subsection{Layer Means Account for Most of the Squared Log Drift}
\label{sec:tools-layer-scaled}

The size of the drift shared within a layer helps explain why $H$ and $G$ give such similar joint counts. The layer means that $H$ removes (Equation~\eqref{eq:ls-drift}) account for $99.917\%$--$99.981\%$ of the squared log drift under $E$ (Figure~\ref{fig:diagnosis}b). In exact arithmetic, $G$ also removes the deviations from those means. In BF16, $G$ reduced both the maximum absolute and the root mean square log drift relative to $H$ in all 30 model--tool--layer comparisons, using each rule's own original coordinates as its reference (Table~\ref{tab:scalar-limit}). Even fitting a separate optimal scalar to $E$ for each layer and metric left more drift than $G$.

\paragraph{Coordinate drift and decision flips.}
A smaller coordinate drift need not change the sign of an answer margin. With input scaling $T$ alone in the edited layers of Qwen 1.5B, 15--18 of 320 requests flipped under $E$ and 1--2 under $G$ (Appendix~\ref{app:local-st}). With full preprocessing and resets, $G$ produced fewer flips than $H$ in four of 18 paired comparisons. The two rules disagreed on joint success for only two pairs in Table~\ref{tab:trace}. In sequential editing on 7B, $G$ gained 12 joint successes over $H$ and lost ten, for a net gain of two.

\subsection{Reusing Settings With Independently Fitted Targets}
\label{sec:reuse}

The reset experiments so far share targets across versions. To test whether settings chosen on the original still transfer when targets differ, we let each version of 7B and 8B estimate its own background moment and fit its own targets $Z_X$. We retain hard projection and batch resets. The split from the Qwen 1.5B shared-target study (Appendix~\ref{app:transfer}) gives 320 development and 320 held-out requests, all disjoint from the main evaluation.

For each rule, we choose one of nine threshold--damping pairs on $O$ and apply it unchanged to both copies (Table~\ref{tab:reuse}).

\begin{table}[t]
\caption{\textbf{Reusing the original settings with independently fitted targets.} Each rule selects its settings on $O$, and we report joint passes and requests with any decision flip across 320 held-out requests per model.}
\label{tab:reuse}
\centering
\small
\setlength{\tabcolsep}{3pt}
\renewcommand{\arraystretch}{1.04}
\begin{tabular*}{\columnwidth}{@{\extracolsep{\fill}}lrrrr@{}}
\toprule
 & \multicolumn{2}{c}{Qwen 7B} & \multicolumn{2}{c}{Llama 8B}\\
\cmidrule(lr){2-3}\cmidrule(lr){4-5}
Method & Joint $\uparrow$ & Flips $\downarrow$ & Joint $\uparrow$ & Flips $\downarrow$\\
\midrule
Native ($N$) & 213 & 25 & 167 & 28\\
Mid-balance ($E$) & 224 & 10 & 169 & 25\\
Layer scalar ($H$) & 225 & 10 & 163 & 24\\
Gain-folded ($G$) & 224 & 11 & 170 & 21\\
\bottomrule
\end{tabular*}

\end{table}

\paragraph{Agreement on success and failure.}
Every new joint success under $G$ came from a request on which the versions had disagreed under native reuse (Table~\ref{tab:states}). Of the 25 disagreements on 7B, 14 became joint successes and seven became failures on the same prompts across versions. Of the 28 on 8B, four became joint successes and five became identical failures. Those five had already failed on every version, but on different prompts.

Three requests on 7B and one on 8B lost joint success. This leaves net gains of 11 on 7B ($+1,+2,+5,+1,+2$ by batch) and three on 8B ($+1,0,-1,0,+3$). On the fixed native lists, $G$ retained 223 of 229 and 169 of 178 requests across all versions (Appendix~\ref{app:independent}). Restricting the comparison to requests that initially failed the direct prompt but passed both neighborhood checks on every version gave net gains of eight in 227 and three in 230 (Appendix~\ref{app:transitions}).

Choosing settings once for $G$ required nine grid evaluations per model. Tuning $N$ separately on each version required 27. The joint counts for these two strategies differed by three requests on each model (Appendix~\ref{app:ind-pairs}).

\paragraph{Gains on both copies can mask a decline in joint success.}
On 8B we held the settings of $G$ fixed and replaced shared targets $Z_O$ with locally fitted targets $Z_X$. SQ gained three passes and AWQ gained five, yet joint successes fell from 173 to 170 and flips rose from nine to 21. Among the 177 requests that passed on the original, each copy gained two and lost four. The increase on each copy came from outside this set, where $L$ gained five net passes and $F$ seven. None could contribute to joint success because the original failed.

\paragraph{Other editing algorithms.}
\label{sec:tools-robust}
Table~\ref{tab:main_tools} evaluates $G$ on full copies under two AlphaEdit protocols. To examine other editors, we tested $E$ under intermediate rescaling alone. Relative to $N$, sequential joint success rose for AlphaEdit on Llama-3-8B and for CrispEdit \citep{ikram2026crispedit}, AdaPE \citep{qian2026adape} and SPHERE on Qwen 7B. On the AWQ-style copy the two rules tied in total passes across editors. Under power-of-two SQ scaling, CrispEdit retained fewer correct neighborhood answers (Appendix~\ref{app:legacy}).

\section{Related Work}
\label{sec:related}

\paragraph{Constraints on knowledge edits.}
Least-squares editors \citep{meng2022rome,meng2023memit} can restrict an update through projection \citep{fang2025alphaedit}, energy control \citep{liu2026sphere} or feature selection \citep{park2026suit}. GEdit combines low-rank subspace protection with adaptive regularization \citep{liu2026gedit}. We study how a change of coordinates affects the constraints of a fixed editor and when the resulting updates remain equivalent.

The dependence on coordinates matters when attributing an effect to a projector. \citet{wang2026labyrinth} show how accumulated constraints can stabilize sequential edits. \citet{yang2026fisheredit} find that an AlphaEdit projector on Llama-3-8B-Instruct is close to the identity. Our paired interventions show that even with weights and requests fixed, damping can reverse the effect of subspace restoration on retention. This finding complements spectral analyses of editing collapse \citep{zhang2026revive} and motivates comparing channelwise and layerwise corrections \citep{yang2026locft}.

\paragraph{Parameter symmetries.}
Reparameterization can change sharpness \citep{dinh2017sharp,dasilva2025sharpness}, gradient measurements \citep{kim2026grr} and training trajectories \citep{kim2026trajectory}. Prior work uses parameter symmetries to balance factorizations \citep{stock2019equinorm,castin2026balora}, design optimizers \citep{neyshabur2015pathsgd} and compress models \citep{ashkboos2024quarot}. We use the canonicalization principle of \citet{kaba2023canonicalization}. In projected editing, a spectral cutoff can exclude an update direction altogether. Adjusting the cost of the remaining directions cannot restore it. Proposition~\ref{prop:ridge} characterizes how both the subspace and the penalty on it must transform. Folding the gain into the balance satisfies both conditions under the two MLP rescalings.

\paragraph{Agreement on individual predictions.}
Work on prediction churn and predictive multiplicity examines where predictors with similar overall performance disagree \citep{cormier2016churn,marx2020multiplicity}. Our comparison starts from parameterizations that compute the same function in exact arithmetic. Whereas prior work studies the interaction between editing and lossy compression \citep{kolbeinsson2025composable}, we isolate the rescaling step. Recomputing an edit on the rescaled weights can already produce disagreement before quantization.

\section{Conclusion}
\label{sec:conclusion}

In exact arithmetic, the paired channel rescalings in~\eqref{eq:ts-action} preserve the function of an already edited model. Recomputing the edit on the rescaled weights can nevertheless change which requests succeed. In sequential editing on Qwen 7B, 26 of the 211 requests that succeeded on the original failed on SQ, AWQ or both, even though neither copy had a lower success rate. Gain folding recovered 15 and lost nine others. For \emph{The A.V. Club}, it restored the preference for Chicago on SQ and brought the AWQ margin within about $0.08$ of that on the original under the same rule.

The controlled hard-projection experiments show why a comparison of projectors depends on the penalty. With the same rescaled weights, restoring the original subspace could either increase or decrease failures depending on the cost assigned to updates. We therefore recommend comparing projectors at matched penalties in common coordinates and repeating the comparison across damping levels. Under the theorem's assumptions, gain folding aligns both the writable subspace and the penalty before the editor solves for an update.

Our experiments measure candidate preferences on floating-point models. How the findings extend to low-bit packing and free generation remains open. Even here, a method can raise joint success while retaining fewer of the original successes. To reuse a validated set of edits, we must track which requests still succeed on each version.

\clearpage
\section*{Impact Statement}
Even a successful edit can alter a neighboring fact, and tracking requests across copies can surface this failure before deployment. Because a false or biased edit can pass just as consistently, verifying the intended fact, authorizing the change, and testing for unintended effects remain essential.

\section*{AI Disclosure Statement}
Generative AI tools assisted this work in theoretical drafting, experimental code implementation, data analysis, and manuscript language polishing.
All mathematical derivations, code logic, experimental logs, tables, figures, and references were manually reviewed by the authors.
The authors take full responsibility for the integrity and accuracy of the manuscript.

\bibliographystyle{icml2027}
\bibliography{refs}

\clearpage
\onecolumn
\appendix
\raggedbottom
\section{Proofs, Coordinate Derivations, and Algebraic Boundaries}
\label{app:proofs}

\paragraph{Standing setup.}
We use the notation of Section~\ref{sec:setup-group} (Eqs.~\eqref{eq:swiglu}--\eqref{eq:ts-action}) for a bias-free SwiGLU block preceded by RMSNorm. The assumption of zero bias applies to the edited block. Attention and unedited blocks may have biases.
Here $z \in \mathbb{R}^{d_{\mathrm{model}}}$ is the pre-gain RMS-normalized input, $\Gamma = \diag(\gamma)$ has arbitrary real $\gamma \in \mathbb{R}^{d_{\mathrm{model}}}$ (possibly signed or zero), $\Wgate, U \in \mathbb{R}^{p \times d_{\mathrm{model}}}$ (row $i$ of $U$ is $u_i^\top$), $D \in \mathbb{R}^{d_{\mathrm{model}} \times p}$ (column $i$ of $D$ is $d_i$), and $S = \diag(s)$ ($s \in \mathbb{R}_{>0}^{p}$) and $T = \diag(t)$ ($t \in \mathbb{R}_{>0}^{d_{\mathrm{model}}}$) are positive diagonal rescalings. The active-channel domain is
\begin{equation}
  \mathcal{A}
  := \bigl\{ i \in \{1,\dots,p\} : \nn{d_i}_2 > 0 \;\text{and}\; \nn{u_i^\top \Gamma}_2 > 0 \bigr\}.
  \label{eq:active-set}
\end{equation}
We first derive the identities over $\mathbb{R}$. We then specify which steps are sensitive to BF16 rounding or to changes elsewhere in the network.

\subsection{Equivariance Under Scalar Damping and Controlled Quadratic Forms}
\label{app:proof-ridge}

\begin{proof}[Proof of Proposition~\ref{prop:ridge}]
Write one row of $\Delta D$ as a column vector $x \in \mathbb{R}^p$, so the scalar output increment on key $k$ is $k^\top x$.
Under $(D', U') = (DS, S^{-1}U)$ with $S = \diag(s)$ ($s \in \mathbb{R}_{>0}^{p}$), we have $k' = S^{-1}k$ and $\Sigma_0' = S^{-1}\Sigma_0 S^{-1} \succeq 0$, while $\Delta D' = \Delta D\, S$ reads rowwise as $x'(S^{-1}k) = S x(k)$.
For any subspace $W \subseteq \mathbb{R}^p$ and symmetric $R \succ 0$, let $x_{W,R}(k) := \arg\min_{x \in W} \phi_{W,R}(x; k)$ minimize the strictly convex objective
\begin{equation}
  \phi_{W,R}(x; k) := (1 - k^\top x)^2 + x^\top (\Sigma_0 + R) x.
  \label{eq:quad-generic}
\end{equation}
Pulling the rescaled minimizer back via $\tilde{x}(k) := S^{-1} x'(S^{-1}k)$ on $\tilde{\mathcal{V}} := S^{-1} \mathcal{V}'$ preserves $(k')^\top x' = k^\top x$ and $(x')^\top \Sigma_0' x' = x^\top \Sigma_0 x$, while giving $\lambda' \nn{x'}_2^2 = x^\top (\lambda' S^2) x$. Thus $\tilde{x}(k) = x_{\tilde{\mathcal{V}}, \lambda' S^2}(k)$, and equivariance holds for all $k \in \mathbb{R}^p$ iff $x_{\mathcal{V}, \lambda\Id}(k) = x_{\tilde{\mathcal{V}}, \lambda' S^2}(k)$ for all $k \in \mathbb{R}^p$.

\emph{Sufficiency.} If $\mathcal{V}' = S \mathcal{V}$ and $\lambda' P S^2 P = \lambda P$, then $\tilde{\mathcal{V}} = \mathcal{V}$. When $\mathcal{V} = \{0\}$, both minimizers vanish (with $P = 0$ satisfying the penalty identity vacuously). When $\dim(\mathcal{V}) \ge 1$, every $x \in \mathcal{V}$ obeys $x = P x$, so $\lambda' x^\top S^2 x = x^\top(\lambda' P S^2 P)x = \lambda \nn{x}_2^2$. The two objectives therefore coincide on $\mathcal{V}$, yielding identical minimizers for all $k$.

\emph{Necessity.} Set $M_{\{0\}, R} := 0$, and for $d = \dim(W) \ge 1$ with an orthonormal basis $Q \in \mathbb{R}^{p \times d}$ ($Q^\top Q = \Id_d$, $\operatorname{range}(Q) = W$), set $M_{W,R} := Q H_Q^{-1} Q^\top$ where $H_Q := Q^\top (\Sigma_0 + R) Q \succ 0$. Substituting $x = Q\alpha$ gives the normal equations $(H_Q + u u^\top)\alpha = u$ ($u = Q^\top k$). Since $(H_Q + u u^\top)(H_Q^{-1} u) = (1 + u^\top H_Q^{-1} u) u$, we obtain the closed form (valid also for $d = 0$)
\begin{equation}
  x_{W,R}(k) = \frac{M_{W,R} k}{1 + k^\top M_{W,R} k}
  \qquad \forall k \in \mathbb{R}^p.
  \label{eq:sherman-morrison}
\end{equation}
Differentiating $t \mapsto x_{W,R}(t h)$ at $t = 0$ gives $M_{W,R} h$ for all $h \in \mathbb{R}^p$, so $x_{\mathcal{V}, \lambda\Id} \equiv x_{\tilde{\mathcal{V}}, \lambda' S^2}$ forces $M_{\mathcal{V}, \lambda\Id} = M_{\tilde{\mathcal{V}}, \lambda' S^2}$.
Because $\operatorname{range}(M_{W,R}) = W$ in every dimension, $\mathcal{V} = \tilde{\mathcal{V}} = S^{-1} \mathcal{V}'$, i.e., $\mathcal{V}' = S \mathcal{V}$.
If $\mathcal{V} = \{0\}$, then $P = 0$ and $\lambda' P S^2 P = \lambda P$ holds trivially. If $d = \dim(\mathcal{V}) \ge 1$, pick an orthonormal basis $Q$ of $\mathcal{V}$ ($P = Q Q^\top$). Conjugating $M_{\mathcal{V}, \lambda\Id} = M_{\mathcal{V}, \lambda' S^2}$ by $Q^\top(\cdot)Q$ gives $[Q^\top(\Sigma_0 + \lambda\Id)Q]^{-1} = [Q^\top(\Sigma_0 + \lambda' S^2)Q]^{-1}$. Inverting both positive definite matrices, canceling $Q^\top \Sigma_0 Q$, and lifting via $Q(\cdot)Q^\top$ yields $\lambda' P S^2 P = \lambda P$.
\end{proof}

Two small examples clarify Proposition~\ref{prop:ridge}. First, $\lambda' P S^2 P = \lambda P$ constrains only the compression of $S^2$ onto $\mathcal{V}$, requiring neither scalar $S$ nor $S^2$-invariance of $\mathcal{V}$. For $S = \diag(1, \sqrt{3})$, $\mathcal{V} = \operatorname{span}\{(1, 1)^\top\}$, $\mathcal{V}' = S \mathcal{V}$, and $\lambda' = \lambda/2$, we have $P S^2 P = 2P$ even though $S^2(1, 1)^\top = (1, 3)^\top \notin \mathcal{V}$.
Second, equal writable dimension does not imply the same writable subspace. For $C = \begin{psmallmatrix} 2 & 1 \\ 1 & 2 \end{psmallmatrix}$ and $\tau = 2$, we have $\mathcal{V} = \operatorname{span}\{(1, -1)^\top\}$, and under $S = \diag(1, 2)$ the equivariant subspace is $S \mathcal{V} = \operatorname{span}\{(1, -2)^\top\}$.
Yet $C' = S^{-1} C S^{-1} = \begin{psmallmatrix} 2 & 1/2 \\ 1/2 & 1/2 \end{psmallmatrix}$ has eigenvalues $(5 \pm \sqrt{13})/4 \in (1/4, 1/2) \cup (2, 9/4)$, so at $\tau' = 2$ the subspace $\mathcal{V}' = \operatorname{range}(\mathbf{1}_{[0,2)}(C'))$ satisfies $\dim(\mathcal{V}') = 1 = \dim(S \mathcal{V})$ while $C'(1, -2)^\top = (1, -1/2)^\top \notin S \mathcal{V}$, forcing $\mathcal{V}' \neq S \mathcal{V}$.

\paragraph{Single-step quadratic forms of the controlled $2 \times 2$ interventions.}
The controlled experiments vary only $S$ (Appendix~\ref{app:protocol-controlled}). All four interventions ($R, V, M, N$) start from the same rescaled BF16 checkpoint, use the same analytically transformed moment $C' = S^{-1} C S^{-1}$ and share the same fixed layer-8 targets $Z$. At the first edited layer ($\ell = 4$), each intervention thus sees identical keys and residuals $(K', Y)$ as measured on that BF16 checkpoint. Once these updates are written back, the inputs to later layers ($\ell > 4$) can differ across interventions. Define $K := S K'$ using the observed $K'$ and map each update $\Delta D' = (X')^\top \in \mathbb{R}^{d_{\mathrm{model}} \times p}$ back to $X := S^{-1} X'$. Then $\Delta D' K' = X^\top K$ holds identically.
For the observed layer-4 inputs $(K', Y)$, the change of variables in Table~\ref{tab:intervention-quad} is exact before rounding the update to BF16. Under exact symmetry over $\mathbb R$, $(S K',Y)$ coincides with the original input pair. For the tested dyadic scales $D$, the BF16 round trip checks two quantities. Intervention $R$ matches $O$ in candidate scores and, after undoing the rescaling, in the edited weights (Appendix~\ref{app:controlled}). We did not compare intermediate keys and residuals entry by entry.
Denote orthonormal bases of the physical protected subspaces $\operatorname{range}(\mathbf{1}_{[\tau, \infty)}(C))$ and $\operatorname{range}(\mathbf{1}_{[\tau, \infty)}(C'))$ by $U_O$ and $U_{\mathrm{sc}}$, with writable complements $\mathcal{W}_O := \operatorname{range}(U_O)^\perp$ and $\mathcal{W}_{\mathrm{sc}} := \operatorname{range}(U_{\mathrm{sc}})^\perp$.

\begin{table}[t]
\centering
\caption{Exact single-step quadratic forms at the shared realized layer-4 inputs $(K',Y)$ before BF16 writeback. Set $K=SK'$ and $X=S^{-1}X'$ with $\Delta D'=(X')^\top$. Arms $R$ and $V$ write back $X'=S\widetilde X$, giving $X=\widetilde X$. Each arm minimizes $\nn{Y-X^\top K}_F^2+\lambda\,\mathcal R(X)$ with the columns of $X$ constrained to its feasible subspace.}
\label{tab:intervention-quad}
\vspace{4pt}
\small
\setlength{\tabcolsep}{4.5pt}
\begin{tabular}{@{}lllllll@{}}
\toprule
Arm & Working keys & Excluded basis & Writeback & Feasible $X$ & Penalty $\mathcal{R}(X)$ & Writable dim. \\
\midrule
Both-Restored ($R$) & $S K' = K$ & $U_O$ & $\Delta D' = \widetilde{X}^\top S$ & $\mathcal{W}_O$ & $\nn{X}_F^2$ & $\dim(\mathcal{W}_O)$ \\
Subspace-Shift ($V$) & $S K' = K$ & $\operatorname{orth}(S U_{\mathrm{sc}})$ & $\Delta D' = \widetilde{X}^\top S$ & $S^{-1}\mathcal{W}_{\mathrm{sc}}$ & $\nn{X}_F^2$ & $\dim(\mathcal{W}_{\mathrm{sc}})$ \\
Cost-Shift ($M$) & $K'$ & $\operatorname{orth}(S^{-1} U_O)$ & $\Delta D' = (X')^\top$ & $\mathcal{W}_O$ & $\tr(X^\top S^2 X)$ & $\dim(\mathcal{W}_O)$ \\
Both-Shifted ($N$) & $K'$ & $U_{\mathrm{sc}}$ & $\Delta D' = (X')^\top$ & $S^{-1}\mathcal{W}_{\mathrm{sc}}$ & $\tr(X^\top S^2 X)$ & $\dim(\mathcal{W}_{\mathrm{sc}})$ \\
\bottomrule
\end{tabular}
\end{table}

Table~\ref{tab:intervention-quad} follows directly from symmetric positive diagonal $S$. In~$V$, $(S U_{\mathrm{sc}})^\top \widetilde{X} = U_{\mathrm{sc}}^\top (S\widetilde{X}) = U_{\mathrm{sc}}^\top X'$, so $\widetilde{X} \perp \operatorname{span}(S U_{\mathrm{sc}}) \iff X' \in \mathcal{W}_{\mathrm{sc}} \iff X \in S^{-1}\mathcal{W}_{\mathrm{sc}}$ with $\nn{\widetilde{X}}_F^2 = \nn{X}_F^2$.
In~$M$, $(S^{-1} U_O)^\top X' = U_O^\top (S^{-1} X') = U_O^\top X$, so $X' \perp \operatorname{span}(S^{-1} U_O) \iff X \in \mathcal{W}_O$ with $\nn{X'}_F^2 = \tr(X^\top S^2 X)$. Arms~$R$ and~$N$ are immediate. Hence $(R, M)$ share the pulled-back subspace $\mathcal{W}_O$, whereas $(V, N)$ share $S^{-1}\mathcal{W}_{\mathrm{sc}}$. For non-scalar $S$, neither a layer's geometric mean $\operatorname{GM}(S)$ nor differing writable dimensions $\dim(\mathcal{W}_{\mathrm{sc}})$ and $\dim(\mathcal{W}_O)$ implies a channelwise ordering, a Loewner ordering between $C'$ and $C$, or subspace inclusion between $\mathcal{W}_O$ and $S^{-1}\mathcal{W}_{\mathrm{sc}}$.
Even with $S = \diag(1, 2) \succeq \Id$, the $2 \times 2$ example above already yields an indefinite $C - C'$ and $S^{-1}\mathcal{W}_{\mathrm{sc}} \neq \mathcal{W}_O$ at equal dimension. Taking the direct sum with a third coordinate $(c_3 = 3, s_3 = 2)$ at $\tau = 2$ keeps $\dim(\mathcal{W}_O) = 1$ (since $3 \ge 2$) while raising $\dim(\mathcal{W}_{\mathrm{sc}})$ to $2$ (since $3/4 < 2$), yet the original line still satisfies $\mathcal{W}_O \not\subseteq S^{-1}\mathcal{W}_{\mathrm{sc}}$.
Lowering $\lambda$ reduces the weight of $\lambda\tr(X^\top S^2 X)$ relative to the data fit. This alone does not determine the sign of $M - V$ or $M - N$ (Section~\ref{sec:coupling-exp}). The layerwise controls $K$ and $J$ multiply working keys and updates by $c_\ell > 0$. Setting $K_{\mathrm{work}} = c_\ell K'$, $C_{\mathrm{work}} = c_\ell^2 C'$ and $\Delta D' = c_\ell \Delta D_{\mathrm{work}}$ gives $\mathbf{1}_{[0,\tau)}(c_\ell^2 C') = \mathbf{1}_{[0, \tau/c_\ell^2)}(C')$ and the penalty $(\lambda/c_\ell^2)\nn{\Delta D'}_F^2$ in physical coordinates. The effective parameters in those coordinates are therefore $(\tau/c_\ell^2, \lambda/c_\ell^2)$.

\subsection{Spectral Lower Bound on Worst-Case Scalar Damping Recovery}
\label{app:cost-lower-bound}

\begin{lemma}[Minimax scalar penalty error and interlacing lower bound]
\label{lem:cost-lower-bound}
Let $\mathcal{V} \subseteq \mathbb{R}^p$ be a fixed writable subspace with $w = \dim(\mathcal{V}) \ge 1$ and $q = p - w$. Let $S = \diag(s)$ ($s \in \mathbb{R}_{>0}^{p}$) have squared entries sorted as $0 < s_{(1)}^2 \le \cdots \le s_{(p)}^2$, and set $a := \min_{x \in \mathcal{V},\, \nn{x}_2 = 1} x^\top S^2 x$ and $b := \max_{x \in \mathcal{V},\, \nn{x}_2 = 1} x^\top S^2 x$. Then
\begin{equation}
  \min_{c > 0}\; \max_{x \in \mathcal{V},\, \nn{x}_2 = 1} \bigl|c\, x^\top S^2 x - 1\bigr|
  = \frac{b - a}{b + a}
  \ge \max\!\left(0,\; \frac{s_{(p-q)}^2 - s_{(q+1)}^2}{s_{(p-q)}^2 + s_{(q+1)}^2}\right),
  \label{eq:minimax-bound}
\end{equation}
uniquely attained at $c^* = 2 / (a + b)$.
\end{lemma}

\begin{proof}
By convexity of $t \mapsto |ct - 1|$ on $[a, b]$, $m(c) := \max_{x \in \mathcal{V},\, \nn{x}_2 = 1} |c\, x^\top S^2 x - 1| = \max(|ca - 1|, |cb - 1|)$. Thus $b(1 - m(c)) \le cab \le a(1 + m(c))$, giving $m(c) \ge (b - a)/(b + a)$, with equality uniquely at $1 - ca = cb - 1$, i.e., $c^* = 2/(a + b)$. For the lower bound, let $\pi$ permute $\{1, \dots, p\}$ so that $s_{\pi(j)}^2 = s_{(j)}^2$, and set $E_{\mathrm{low}} := \operatorname{span}\{e_{\pi(1)}, \dots, e_{\pi(q+1)}\}$ and $E_{\mathrm{high}} := \operatorname{span}\{e_{\pi(p-q)}, \dots, e_{\pi(p)}\}$.
Because $w = p - q \ge 1$, Grassmann's formula gives $\dim(\mathcal{V} \cap E_{\mathrm{low}}) \ge 1$ and $\dim(\mathcal{V} \cap E_{\mathrm{high}}) \ge 1$.
Picking unit vectors $v \in \mathcal{V} \cap E_{\mathrm{low}}$ and $u \in \mathcal{V} \cap E_{\mathrm{high}}$ yields $a \le v^\top S^2 v \le s_{(q+1)}^2$ and $b \ge u^\top S^2 u \ge s_{(p-q)}^2$ (equivalently by Cauchy interlacing on $Q^\top S^2 Q$).
Since $(b - a)/(b + a) = 1 - 2/(1 + b/a)$ increases with $b/a$,~\eqref{eq:minimax-bound} follows whenever $s_{(p-q)}^2 > s_{(q+1)}^2$ and holds trivially otherwise.
\end{proof}

\begin{table}[t]
\centering
\caption{Dimension-only spectral lower bound $\max\bigl(0, (s_{(p-q)}^2 - s_{(q+1)}^2)/(s_{(p-q)}^2 + s_{(q+1)}^2)\bigr)$ from Lemma~\ref{lem:cost-lower-bound} across layers 4--8, evaluated from original ($O$) writable dimensions ($\tau = 0.02$) and controlled scales $C$ (Cont-SQ), $D$ (Pow2-SQ), and $A$ (Ctrl-AWQ). Positive entries rule out uniform scalar penalty recovery on $\mathcal{V}$, whereas zero entries are vacuous. The ranks come from the controlled moment path in Appendix~\ref{app:protocol-controlled}.}
\label{tab:cost-lower-bound}
\vspace{4pt}
\small
\setlength{\tabcolsep}{6pt}
\begin{tabular}{@{}llrrrrr@{}}
\toprule
Model & Scaling & Layer 4 & Layer 5 & Layer 6 & Layer 7 & Layer 8 \\
\midrule
\multirow{3}{*}{Qwen2.5-1.5B}
 & Cont-SQ ($C$)  & 0.1869 & 0.5278 & 0.2712 & 0.3035 & 0.3152 \\
 & Pow2-SQ ($D$)  & 0.0000 & 0.0000 & 0.0000 & 0.0000 & 0.0000 \\
 & Ctrl-AWQ ($A$) & 0.0637 & 0.1608 & 0.0410 & 0.0604 & 0.0642 \\
\midrule
\multirow{3}{*}{Qwen2.5-7B}
 & Cont-SQ ($C$)  & 0.8592 & 0.7793 & 0.5079 & 0.4134 & 0.2833 \\
 & Pow2-SQ ($D$)  & 0.8824 & 0.8824 & 0.6000 & 0.6000 & 0.6000 \\
 & Ctrl-AWQ ($A$) & 0.6024 & 0.6833 & 0.2102 & 0.0709 & 0.0514 \\
\midrule
\multirow{3}{*}{Llama-3.1-8B}
 & Cont-SQ ($C$)  & 0.9710 & 0.9552 & 0.9439 & 0.9533 & 0.9367 \\
 & Pow2-SQ ($D$)  & 0.9692 & 0.9692 & 0.9692 & 0.9692 & 0.9692 \\
 & Ctrl-AWQ ($A$) & 0.6948 & 0.7001 & 0.6735 & 0.6974 & 0.6340 \\
\bottomrule
\end{tabular}
\end{table}

For Qwen2.5-1.5B with Pow2-SQ, $s_{(q+1)}^2 = s_{(p-q)}^2 = 16$, so the lower bound in~\eqref{eq:minimax-bound} is zero. The bound in~\eqref{eq:minimax-bound} omits the overall scale, changes in the subspace and key directions within $\mathcal{V}$. It therefore cannot predict how many edits fail. For example, on Llama-3.1-8B with Ctrl-AWQ ($A$) it ranges from $0.6340$ to $0.7001$, with $6$ failures under the native rule ($N$) and $8$ under Cost-Shift ($M$). On Qwen2.5-1.5B with Cont-SQ ($C$) the bound is lower ($0.1869$--$0.5278$), but the corresponding failure counts are $19$ and $79$ (Table~\ref{tab:controlled}).

\subsection{Multi-Layer Sequential Equivariance (Theorem~\ref{thm:wrap})}
\label{app:proof-wrap}

\begin{lemma}[Active-channel invariance and gain-folded covariance]
\label{lem:active-scale}
Let $(D, U, \Wgate, \Gamma)$ and $(D', U', \Wgate', \Gamma')$ be bias-free SwiGLU+RMSNorm parameters with arbitrary real $\gamma \in \mathbb{R}^{d_{\mathrm{model}}}$, related by~\eqref{eq:ts-action} for $S = \diag(s)$ ($s \in \mathbb{R}_{>0}^{p}$) and $T = \diag(t)$ ($t \in \mathbb{R}_{>0}^{d_{\mathrm{model}}}$).
Then for all $z \in \mathbb{R}^{d_{\mathrm{model}}}$, $\Wgate'\Gamma' = \Wgate\Gamma$, $U'\Gamma' = S^{-1}U\Gamma$, $k'(z) = S^{-1}k(z)$, and $D'k'(z) = Dk(z)$.
Moreover, $\nn{d_i'}_2 = s_i\nn{d_i}_2$ and $\nn{(u_i')^\top \Gamma'}_2 = s_i^{-1}\nn{u_i^\top \Gamma}_2$ for every $i$, so $\mathcal{A}$ in~\eqref{eq:active-set} is invariant ($\mathcal{A}' = \mathcal{A}$), inactive channels $i \notin \mathcal{A}$ satisfy $d_i k_i(z) \equiv 0$, and on $\mathcal{A}$ the matrix $B = \diag(\bgf)$ in~\eqref{eq:gain-folded} is positive diagonal with $B' = B S$.
\end{lemma}

\begin{proof}
Since $T T^{-1} = \Id_{d_{\mathrm{model}}}$ regardless of the signs or zeros of $\gamma$, $\Wgate'\Gamma' = (\Wgate T)(T^{-1}\Gamma) = \Wgate\Gamma$ and $U'\Gamma' = (S^{-1} U T)(T^{-1}\Gamma) = S^{-1}U\Gamma$, so $(u_i')^\top \Gamma' = s_i^{-1} u_i^\top \Gamma$.
Substituting into~\eqref{eq:swiglu} gives $k'(z) = S^{-1}k(z)$ and $D'k'(z) = Dk(z)$.
Positivity of $s_i$ yields $\nn{d_i'}_2 = s_i \nn{d_i}_2$ and $\nn{(u_i')^\top \Gamma'}_2 = s_i^{-1} \nn{u_i^\top \Gamma}_2$, hence $\mathcal{A}' = \mathcal{A}$.
For $i \notin \mathcal{A}$, either $d_i = 0$ or $u_i^\top \Gamma = 0$ (forcing $k_i(z) \equiv 0$), so $d_i k_i(z) \equiv 0$.
For $i \in \mathcal{A}$, $(\bgf_i)' = \sqrt{s_i\nn{d_i}_2 / (s_i^{-1}\nn{u_i^\top \Gamma}_2)} = s_i \bgf_i$, giving $B' = B S$.
\end{proof}

Let $\mathcal{A}_{\ell, 0}$ denote the set of active channels~\eqref{eq:active-set} in layer $\ell$ at $t = 0$. For each initially inactive channel ($i \notin \mathcal{A}_{\ell, 0}$), our wrapper leaves the corresponding column fixed. It restricts $B_{\ell, t}$ and all updates to $\mathcal{A}_{\ell, 0}$, setting $\Delta (D_{\ell, t})_i = \Delta (D_{\ell, t}')_i = 0$ for $i \notin \mathcal{A}_{\ell, 0}$. Thus $d_i' k_i'(z) = d_i k_i(z) \equiv 0$ on both copies. Other equivariant algorithms need not freeze these columns. Since $(U, \Wgate, \Gamma)$ remain fixed when we edit the down projection, the two ways in which a channel can be inactive have different consequences.
If $u_i^\top \Gamma = 0$, the denominator in~\eqref{eq:gain-folded} vanishes and $k_i(z) = k_i'(z) \equiv 0$. Channel $i$ remains outside $\mathcal{A}_\ell$, so even a nonzero column update would preserve $d_i' k_i'(z) = d_i k_i(z) \equiv 0$. If $d_i = 0$ and $u_i^\top \Gamma \neq 0$, the scale in~\eqref{eq:gain-folded} is $\bgf_i = 0$ and cannot be inverted. A nonzero update would bring channel $i$ into $\mathcal{A}_\ell$. An algorithm that does not rely on~\eqref{eq:gain-folded} or a fixed set $\mathcal{A}_{\ell, 0}$ could still update that column equivariantly.
Equation~\eqref{eq:active-set} tests only $\nn{d_i}_2 > 0$ and $\nn{u_i^\top \Gamma}_2 > 0$. If both hold, a channel with a zero row in $\Wgate \Gamma$ still belongs to $\mathcal{A}_{\ell, 0}$ and has an invertible scale $\bgf_i > 0$, even though $k_i(z) \equiv 0$. All channels in layers 4--8 of our three checkpoints are active. Below we restrict $B_{\ell, t}$ and the update to $\mathcal{A}_{\ell, 0}$. At each step $t = 0, \dots, N_{\mathrm{step}} - 1$, we edit layers $\mathcal{L} = (\ell_1, \dots, \ell_L)$ in order on checkpoints $\theta_t, \theta_t'$. Each layer $\ell \in \mathcal{L}$ uses one of two policies for its working coordinates.
With a \emph{frozen frame}, we keep $B_{\ell, t} \equiv B_{\ell, 0}$ on $\mathcal{A}_{\ell, 0}$. The matrix $B_{\ell, 0}' = B_{\ell, 0} S_\ell$ remains positive diagonal on $\mathcal{A}_{\ell, 0}$ at every step. If an update sets a column of $D_{\ell, t}$ to zero, then $(d_{\ell, t})_i = (d_{\ell, t}')_i = 0$. That channel leaves the current active set $\mathcal{A}_{\ell, t}$, but $D_{\ell, t}' = D_{\ell, t} S_\ell$ still holds.
With a \emph{recomputed frame}, we recalculate $B_{\ell, t}$ from~\eqref{eq:gain-folded} at the start of step $t$. We assume in addition that updated columns on $\mathcal{A}_{\ell, 0}$ remain nonzero, so $\nn{(d_{\ell, t})_i}_2 > 0$ and $\mathcal{A}_{\ell, t} = \mathcal{A}_{\ell, 0}$. Lemma~\ref{lem:active-scale} then gives an invertible matrix $B_{\ell, t}' = B_{\ell, t} S_\ell$. The frame-transition ratio is $R_{\ell, 0} := \Id$ at $t = 0$. We set $R_{\ell, t} := B_{\ell, t} B_{\ell, t-1}^{-1}$ only for $t \ge 1$. In a frozen frame, $R_{\ell, t} \equiv \Id$.
At $t = 0$ we initialize the persistent state identically on both copies. At the start of each subsequent step $t$, we transport the state $\Xi_{\ell, t}$ from the previous frame $B_{\ell, t-1}$ into the current frame $B_{\ell, t}$ by setting $\widetilde{\Xi}_{\ell, t} := \mathcal{T}_{R_{\ell, t}}(\Xi_{\ell, t})$. Cached working keys transform as $K_s^* \mapsto R_{\ell, t} K_s^*$ and their second moments as $\Sigma_t^* \mapsto R_{\ell, t} \Sigma_t^* R_{\ell, t}$. The transport is the identity at $t = 0$ and whenever $B$ is frozen.

\begin{proof}[Proof of Theorem~\ref{thm:wrap} (multi-layer sequential induction)]
Entering step $t$ (base case $t = 0$), we maintain three outer induction hypotheses. (i)~All non-edited sub-maps of $\theta_t$ and $\theta_t'$---the prefix map up to layer $\ell_1$, every inter-block map between $\ell_j$ and $\ell_{j+1}$ ($1 \le j < L$), and the suffix map from $\ell_L$ to output logits---coincide \emph{as functions} (not merely in output value on the current prompt).
(ii)~Every edited layer $\ell \in \mathcal{L}$ satisfies~\eqref{eq:ts-action} with the same $(T_\ell, S_\ell)$ (in particular, $D_{\ell, t}' = D_{\ell, t} S_\ell$ on all channels, with updates confined to $\mathcal{A}_{\ell, 0}$ and zero updates on $i \notin \mathcal{A}_{\ell, 0}$ in both copies). (iii)~Persistent states match ($\Xi_{\ell, t}' = \Xi_{\ell, t}$, with $B_{\ell, t-1}' = B_{\ell, t-1} S_\ell$ for $t \ge 1$).

Within step $t$, we induct over $j = 1, \dots, L$. Suppose every earlier edited layer $\ell_m$ ($m < j$, vacuous at $j = 1$) already satisfies $D_{\ell_m, t+1}' = D_{\ell_m, t+1} S_{\ell_m}$ on $\mathcal{A}_{\ell_m, 0}$ (with zero updates outside $\mathcal{A}_{\ell_m, 0}$ in both copies, hence on all channels). By Lemma~\ref{lem:active-scale}, each earlier edited block in $\theta$ and its counterpart in $\theta'$ remain function-equivalent and compute the same updated map $z \mapsto D_{\ell_m, t+1}' k'(z) = D_{\ell_m, t+1} k(z)$ (regardless of whether it differs from the pre-edit map, e.g., under zero increments or vanishing activations).
Composed with the identical prefix and inter-block maps from~(i), this ensures that both copies produce identical layer-boundary representations up to $\ell_j$ on any shared input. Hence pre-gain inputs at $\ell_j$ match ($z_{\ell_j}' = z_{\ell_j}$), giving $K_{\ell_j, t}' = S_{\ell_j}^{-1} K_{\ell_j, t}$ and $C_{\ell_j, t}' = S_{\ell_j}^{-1} C_{\ell_j, t} S_{\ell_j}^{-1}$ (or matching pre-edit cached moments).
Theorem~\ref{thm:wrap} explicitly assumes $Y_{\ell_j,t}'=Y_{\ell_j,t}$, because agreement on the prompts alone does not determine the optimization path or target vectors. When targets $Z_t$ are locked externally (as in the reset suite), identical $Z_t$ combined with matching current target-layer activations (from the matched upstream maps) yields $Y_{\ell_j, t}' = Y_{\ell_j, t}$. When targets are instead generated per step, this equality requires the target-optimization rule itself to yield $Z_t' = Z_t$.

Under either frame policy, $B_{\ell_j, t}' = B_{\ell_j, t} S_{\ell_j}$, aligning all pre-update working quantities in frame $B_{\ell_j, t}$ so that
\begin{equation}
  D_{\ell_j, t}^{*\prime} = (D_{\ell_j, t} S_{\ell_j})(B_{\ell_j, t} S_{\ell_j})^{-1} = D_{\ell_j, t}^*,
  \quad
  K_{\ell_j, t}^{*\prime} = K_{\ell_j, t}^*,
  \quad
  C_{\ell_j, t}^{*\prime} = C_{\ell_j, t}^*.
\end{equation}
At $t = 0$, $R_{\ell_j, 0}' = R_{\ell_j, 0} = \Id$. For $t \ge 1$, canceling $S_{\ell_j}$ yields
\begin{equation}
  R_{\ell_j, t}' = B_{\ell_j, t}' (B_{\ell_j, t-1}')^{-1} = (B_{\ell_j, t} S_{\ell_j})(B_{\ell_j, t-1} S_{\ell_j})^{-1} = R_{\ell_j, t}
  \qquad (t \ge 1),
  \label{eq:frame-ratio-inv}
\end{equation}
so $\widetilde{\Xi}_{\ell_j, t}' = \mathcal{T}_{R_{\ell_j, t}'}(\Xi_{\ell_j, t}') = \widetilde{\Xi}_{\ell_j, t}$.
Any deterministic working-frame editor $\Phi$ depending only on $(D_{\ell_j, t}^*,\allowbreak K_{\ell_j, t}^*,\allowbreak C_{\ell_j, t}^*,\allowbreak Y_{\ell_j, t},\allowbreak \widetilde{\Xi}_{\ell_j, t})$---\allowbreak including consistent eigenspace selection or tie-breaking under spectral degeneracy---therefore returns $\Delta D_{\ell_j, t}^{*\prime} = \Delta D_{\ell_j, t}^*$.
Physical writeback yields $\Delta D_{\ell_j, t}' = \Delta D_{\ell_j, t}^{*\prime} B_{\ell_j, t}' = \Delta D_{\ell_j, t}\, S_{\ell_j}$ and $D_{\ell_j, t+1}' = D_{\ell_j, t+1} S_{\ell_j}$ on $\mathcal{A}_{\ell_j, 0}$ (and on all channels, since updates vanish outside $\mathcal{A}_{\ell_j, 0}$), so the two updated blocks compute the same post-edit function $z \mapsto D_{\ell_j, t+1}' k'(z) = D_{\ell_j, t+1} k(z)$, completing the inner induction.

Finally, consider deterministic post-writeback state updates---executed either after each layer $\ell_j$ or after all layers $\ell_1, \dots, \ell_L$ finish writing back at step $t$ (as when wrapped SPHERE re-extracts post-writeback physical keys $K_{\ell, t}^{\mathrm{post}}$ to accumulate working-key history). Because the updated blocks remain function-equivalent across both copies and the unchanged non-edited maps in~(i) still coincide, the two updated models define the same post-writeback network maps and produce identical pre-gain inputs ($z_\ell^{\mathrm{post},\prime} = z_\ell^{\mathrm{post}}$). Lemma~\ref{lem:active-scale} then yields $K_{\ell, t}^{\mathrm{post},\prime} = S_\ell^{-1} K_{\ell, t}^{\mathrm{post}}$.
Expressed in step $t$'s working frame $B_{\ell, t}$ (before any step-$(t+1)$ frame recomputation), both the post-writeback working keys $K_{\ell, t}^{\mathrm{post},*} := B_{\ell, t} K_{\ell, t}^{\mathrm{post}}$ and the post-writeback working weights $D_{\ell, t}^{\mathrm{post},*} := D_{\ell, t+1} B_{\ell, t}^{-1} = D_{\ell, t}^* + \Delta D_{\ell, t}^*$ match, giving $K_{\ell, t}^{\mathrm{post},*\prime} = K_{\ell, t}^{\mathrm{post},*}$ and $D_{\ell, t}^{\mathrm{post},*\prime} = D_{\ell, t}^{\mathrm{post},*}$.
(Under recomputed frames, the next step's working weight $D_{\ell, t+1}^* := D_{\ell, t+1} B_{\ell, t+1}^{-1}$ is formed separately in frame $B_{\ell, t+1}$ upon entering step $t + 1$.)
Any deterministic update forming $\Xi_{\ell, t+1}$ (still represented in frame $B_{\ell, t}$) from $(\widetilde{\Xi}_{\ell, t},\allowbreak \Delta D_{\ell, t}^*,\allowbreak D_{\ell, t}^{\mathrm{post},*},\allowbreak K_{\ell, t}^{\mathrm{post},*})$ therefore satisfies $\Xi_{\ell, t+1}' = \Xi_{\ell, t+1}$, restoring~(i)--(iii) at step $t + 1$.
\end{proof}

These conditions apply to the wrapper. Native SPHERE works directly in physical coordinates with $B_\ell = \Id$.
In our sequential experiments with the wrapper (Appendix~\ref{app:protocol-editors}), we compute $B_\ell$ once from the unedited weights and keep it fixed across all five batches ($R_{\ell, t} = \Id$). The hard projector, the soft directional attenuation based on $D_{\ell, t}^*$ and the history matrix accumulated from post-update keys thus share one coordinate system.
SPHERE applies soft attenuation after solving the hard-projection problem. The update it writes back can therefore differ from the solution of that problem. In sequential BF16 editing, rounding and repeated target fitting can also cause the maps and targets to differ across copies, allowing their trajectories to diverge. In exact arithmetic, Theorem~\ref{thm:wrap} applies to any positive diagonal rule satisfying $B' = BS$ under its other assumptions.

\subsection{Exact Two-Channel Example on the Original Checkpoint}
\label{app:two-channel}

Even on $O$, gain-folded coordinates induce physical penalty $\lambda B^{-2}$ ($\neq \lambda\Id$ when $B \neq \Id$) and working moment $C^* = B C B$, so $G$ can exclude, weaken, or strengthen the first-layer response relative to $N, E, H$. Take a bias-free SwiGLU+RMSNorm block with $d_{\mathrm{model}} = p = 2$, $U = D = \Id_2$, and $\Gamma = \diag(1/4, 4)$. Since $\nn{d_i}_2 = \nn{u_i}_2 = 1$ while $\nn{u_1^\top \Gamma}_2 = 1/4$ and $\nn{u_2^\top \Gamma}_2 = 4$,
\begin{equation}
  B_N = B_E = \Id_2,
  \qquad
  B_G = \diag(2, 1/2),
  \qquad
  a = \exp\!\left(\tfrac{1}{2}\bigl(\log 2 + \log\tfrac{1}{2}\bigr)\right) = 1
  \implies
  B_H = \Id_2.
\end{equation}
To realize exact physical keys $e_1, e_2$, and $0$ through RMSNorm ($\epsilon = 10^{-6}$) and SwiGLU, take pre-RMSNorm inputs $h^{(i)} = \sqrt{2}\, e_i$ ($i \in \{1, 2\}$) and $h^{(0)} = 0$.
Then $\operatorname{RMS}(h^{(i)}) = \sqrt{1 + \epsilon}$ and $\Gamma z^{(i)} = \alpha_i e_i$ with $\alpha_i := \gamma_i \sqrt{2/(1+\epsilon)} > 0$.
Because $\SiLU(t) = t/(1 + e^{-t})$ increases strictly from $0$ to $\infty$ on $[0, \infty)$, each $i$ admits a unique $\omega_i > 0$ solving $\SiLU(\omega_i \alpha_i) = 1/\alpha_i$. Setting $\Wgate = \diag(\omega_1, \omega_2)$ yields $k(z^{(i)}) = e_i$ and $k(z^{(0)}) = 0$. A 400-sample background set with $n_1$ copies of $h^{(1)}$, $n_2$ of $h^{(2)}$, and $400 - n_1 - n_2$ of $h^{(0)}$ produces $C = \diag(n_1/400, n_2/400)$. For a single hard-projected edit key $k = e_i$ at $\tau = 0.02$ and $\lambda = 10$ in frame $B = \diag(b_1, b_2)$, the fitted response is
\begin{equation}
  A_i(b_i)
  = \mathbf{1}\{b_i^2 C_{ii} < 0.02\}\,\frac{b_i^2}{b_i^2 + 10}.
  \label{eq:two-channel-resp}
\end{equation}

\begin{table}[t]
\centering
\caption{Exact-arithmetic first-layer fitted response~\eqref{eq:two-channel-resp} on the two-channel SwiGLU+RMSNorm block ($U = D = \Id_2$, $\Gamma = \diag(1/4, 4)$, $\tau = 0.02$, $\lambda = 10$), where $B_N = B_E = B_H = \Id_2$ and $B_G = \diag(2, 1/2)$.}
\label{tab:two-channel}
\vspace{4pt}
\small
\setlength{\tabcolsep}{6pt}
\begin{tabular}{@{}lcrrl@{}}
\toprule
Background counts $(n_1, n_2)$ & Edit key & $N, E, H$ & $G$ & Mechanism \\
\midrule
$(4, 1)$ & $e_1$ & $1/11$ & $0$    & Working moment $C^*_{11}$ moves $0.01 \to 0.04 \ge 0.02$ (excluded) \\
$(1, 1)$ & $e_2$ & $1/11$ & $1/41$ & Both writable; $b_2 = 1/2$ raises effective damping $10 \to 40$ \\
$(1, 1)$ & $e_1$ & $1/11$ & $2/7$  & Both writable; $b_1 = 2$ lowers effective damping $10 \to 2.5$ \\
\bottomrule
\end{tabular}
\end{table}

Table~\ref{tab:two-channel} gives all three outcomes for the linear response of one layer in exact arithmetic. Predicting task accuracy would also require the effect of that response on the rest of the model.

\subsection{Coordinate Drift, First-Layer Scaling Laws, and Proof of Proposition~\ref{prop:inertia}}
\label{app:proof-inertia}

\paragraph{Exact $(T, S)$ drift and BF16 log-rounding decomposition.}
On the active-channel domain $\mathcal{A}$ in~\eqref{eq:active-set}, $\nn{u_i^\top \Gamma}_2 > 0$ implies $\nn{u_i}_2 > 0$ and $\nn{u_i^\top T}_2 > 0$ for any positive diagonal $T$. Over $\mathbb{R}$,~\eqref{eq:ts-action} gives $(\bmid_i)' = s_i \bmid_i e^{\rho_i}$ with $\rho_i = \frac{1}{2}\log(\nn{u_i}_2 / \nn{u_i^\top T}_2)$~\eqref{eq:mid-drift}, so drift occurs iff $\nn{u_i^\top T}_2 \neq \nn{u_i}_2$.
Substituting $(\bgf_{\ell i})' = s_i \bgf_{\ell i}$ and $(\bmid_{\ell i})' = s_i \bmid_{\ell i} e^{\rho_{\ell i}}$ into~\eqref{eq:layer-scaled} across $p$ active channels yields $\log a_\ell' = \log a_\ell - \bar{\rho}_\ell$ ($\bar{\rho}_\ell := \frac{1}{p}\sum_{i=1}^p \rho_{\ell i}$) and $(\bls_{\ell i})' = s_i \bls_{\ell i} e^{\rho_{\ell i} - \bar{\rho}_\ell}$~\eqref{eq:ls-drift}, canceling $S$ and the layer mean $\bar{\rho}_\ell$.

For BF16-rounded saved weights $(\widehat{D}, \widehat{U}, \widehat{\Gamma})$ on channels remaining active after rounding ($\nn{\widehat{d}_i}_2, \nn{\widehat{u}_i}_2, \nn{\widehat{u}_i^\top \widehat{\Gamma}}_2 > 0$, satisfied across all measured channels in layers 4--8), write $b^E := \bmid$, $b^G := \bgf$, $b^H := \bls$, and define $z_i^E := \log(\widehat{b}_i^E / (s_i b_i^E))$ (and analogously $z_i^G, z_i^H$) together with
\begin{equation}
  \delta_i^D := \log\frac{\nn{\widehat{d}_i}_2}{s_i \nn{d_i}_2},
  \qquad
  \delta_i^U := \log\frac{s_i \nn{\widehat{u}_i}_2}{\nn{u_i^\top T}_2},
  \qquad
  \delta_i^{U\Gamma} := \log\frac{s_i \nn{\widehat{u}_i^\top \widehat{\Gamma}}_2}{\nn{u_i^\top \Gamma}_2}.
\end{equation}
Dropping the layer index $\ell$ and denoting active-channel means by overlines, we obtain from~\eqref{eq:gain-folded} and~\eqref{eq:layer-scaled}
\begin{equation}
  z_i^E = \rho_i + \tfrac{1}{2}(\delta_i^D - \delta_i^U),
  \qquad
  z_i^G = \tfrac{1}{2}(\delta_i^D - \delta_i^{U\Gamma}),
  \qquad
  z_i^H = z_i^E - \overline{z^E} + \overline{z^G}.
  \label{eq:bf16-drift}
\end{equation}
Because $z_i^E - \overline{z^E}$ is orthogonal to the constant $\overline{z^G}$, we obtain the exact Pythagorean split
\begin{equation}
  \overline{(z^H)^2}
  = \overline{(z^E - \overline{z^E})^2} + (\overline{z^G})^2
  = \overline{(z^E)^2} - (\overline{z^E})^2 + (\overline{z^G})^2.
  \label{eq:pythagorean}
\end{equation}
Equations~\eqref{eq:bf16-drift}--\eqref{eq:pythagorean} account for the coordinate multipliers in the edited layers. Full preprocessing with $L$ or $F$ also changes attention and unedited blocks, which lie outside this decomposition.

\paragraph{First-layer scaling laws and objective identity.}
Consider projected ridge regression with a hard projector and empty history at layer~4, before BF16 writeback. Let $K \in \mathbb{R}^{p \times m}$ denote the working keys, $C \succeq 0$ the background second moment and $Y \in \mathbb{R}^{d_{\mathrm{model}} \times m}$ the target residual. We use $P(u) = \mathbf{1}_{[0, u)}(C)$, $J(u) = K^\top P(u) K$ and $A(u, \lambda) = J(u)(J(u) + \lambda\Id_m)^{-1}$ from~\eqref{eq:response}. The projected increment $\Delta D^* = Y (J(\tau) + \lambda\Id_m)^{-1} K^\top P(\tau)$ gives the fitted response $\Delta D^* K = Y A(\tau, \lambda)$. For $Y \neq 0$, substituting $\Id_m - A = \lambda(J(\tau) + \lambda\Id_m)^{-1}$ yields the following identity for the regularized objective
\begin{equation}
  \frac{\nn{Y - Y A}_F^2 + \lambda \nn{\Delta D^*}_F^2}{\nn{Y}_F^2}
  = \frac{\tr\bigl(Y^\top Y [(\Id_m - A)^2 + (\Id_m - A)A]\bigr)}{\nn{Y}_F^2}
  = 1 - \frac{\tr(Y^\top Y A)}{\nn{Y}_F^2}.
  \label{eq:obj-identity}
\end{equation}
Let $a_X := a_{4, X} > 0$ denote layer~4's scalar~\eqref{eq:layer-scaled} on representation $X \in \{O, L, F\}$.
The two scaling directions act oppositely on $(\tau, \lambda)$.
\emph{(i)~Within-representation exact division ($E_X \to H_X$ on one checkpoint $X$).}
Over $\mathbb{R}$ with matched physical inputs, $B_{H_X} = a_X B_{E_X}$ gives $K_{H_X} = a_X K_{E_X}$ and scaled moment matrix $C_{H_X} = a_X^2 C_{E_X}$, so $\mathbf{1}_{[0,\tau)}(a_X^2 C_{E_X}) = \mathbf{1}_{[0, \tau/a_X^2)}(C_{E_X})$, $J_{H_X}(\tau) = a_X^2 J_{E_X}(\tau/a_X^2)$, and
\begin{equation}
  A_{H_X}(\tau, \lambda)
  = \bigl(a_X^2 J_{E_X}(\tau/a_X^2)\bigr)\bigl(a_X^2 J_{E_X}(\tau/a_X^2) + \lambda\Id_m\bigr)^{-1}
  = A_{E_X}\bigl(\tau/a_X^2,\; \lambda/a_X^2\bigr),
\end{equation}
with identical physical writebacks $\Delta D_{H_X} = \Delta D_{H_X}^*(a_X B_{E_X}) = \Delta D_{E_X, (\tau/a_X^2, \lambda/a_X^2)}^* B_{E_X}$ (specific to this empty-history pre-writeback hard-projection algebra, not multi-round soft-attenuation schedules).
\emph{(ii)~Cross-representation multiplication ($E_O \to E_X$, $X \in \{L, F\}$).}
Define $r := (a_X / a_O)^2 > 0$ from unedited layer-4 weights alone.
Under the idealized hypothesis that Layer-Scaled aligns $O$ and $X$ exactly on layer~4 ($K_{H_X} = K_{H_O}$ and identical moment matrix $C_{H_X} = C_{H_O}$, aligning both eigenvalues and eigenspaces), we have $K_{E_X} = r^{-1/2} K_{E_O}$ and $C_{E_X} = r^{-1} C_{E_O}$, hence $J_{E_X}(\tau) = r^{-1} J_{E_O}(\tau r)$ and
\begin{equation}
  A_{E_X}(\tau, \lambda)
  = \bigl(r^{-1} J_{E_O}(\tau r)\bigr)\bigl(r^{-1} J_{E_O}(\tau r) + \lambda\Id_m\bigr)^{-1}
  = A_{E_O}(\tau r, \lambda r).
\end{equation}
On the BF16 checkpoints $L$ and $F$, exact alignment can break down because of variation within each layer ($\rho_{\ell i} - \bar{\rho}_\ell$), BF16 rounding of weights and activations, upstream shifts and jumps in the spectral projector at $\tau$. We therefore test~\eqref{eq:cross-forecast} as an approximation (Appendix~\ref{app:forecast}).

\begin{proof}[Proof of Proposition~\ref{prop:inertia}]
Fix $(K, C, \tau, \lambda)$ with $C \succeq 0$ and $\tau, \lambda, r > 0$.
Both $J(\tau) = K^\top P(\tau) K$ and $J(\tau r) = K^\top P(\tau r) K$ are symmetric positive semidefinite, so $M_1 := \Id_m + \lambda^{-1} J(\tau) \succeq \Id_m \succ 0$ and $M_r := \Id_m + (\lambda r)^{-1} J(\tau r) \succeq \Id_m \succ 0$.
Since $A(\tau, \lambda) = \Id_m - M_1^{-1}$ and $A(\tau r, \lambda r) = \Id_m - M_r^{-1}$, conjugating $A(\tau r, \lambda r) - A(\tau, \lambda) = M_1^{-1} - M_r^{-1}$ by the invertible symmetric square root $M_1^{1/2} \succ 0$ and setting $Q := M_1^{-1/2} M_r M_1^{-1/2} \succ 0$ gives
\begin{equation}
  M_1^{1/2}\bigl(A(\tau r, \lambda r) - A(\tau, \lambda)\bigr)M_1^{1/2}
  = \Id_m - Q^{-1}.
\end{equation}
Under the orthogonal diagonalization $Q = W \diag(q_1, \dots, q_m) W^\top$ ($W^\top W = \Id_m$, $q_j > 0$), $\Id_m - Q^{-1}$ and $Q - \Id_m$ share eigenbasis $W$ with eigenvalues $(q_j - 1)/q_j$ and $q_j - 1$, which have identical signs ($+, -, 0$) for every $j$ because $q_j > 0$. Moreover, $Q - \Id_m = M_1^{-1/2}(M_r - M_1)M_1^{-1/2}$ is congruent to $M_r - M_1 = \frac{1}{\lambda r}\bigl(J(\tau r) - r J(\tau)\bigr)$. Each congruence by an invertible symmetric matrix preserves the $(+, -, 0)$ eigenvalue counts by Sylvester's law of inertia, and multiplying by $\lambda r > 0$ preserves every sign, yielding
\begin{equation}
  \operatorname{In}\bigl(A(\tau r, \lambda r) - A(\tau, \lambda)\bigr)
  = \operatorname{In}(\Id_m - Q^{-1})
  = \operatorname{In}(Q - \Id_m)
  = \operatorname{In}(M_r - M_1)
  = \operatorname{In}\bigl(J(\tau r) - r J(\tau)\bigr).
\end{equation}
When $r > 1$, $[0, \tau) \subseteq [0, \tau r)$ gives $P(\tau r) - P(\tau) = \mathbf{1}_{[\tau, \tau r)}(C)$ and $J(\tau r) - r J(\tau) = K^\top(P(\tau r) - P(\tau))K - (r - 1)J(\tau)$.
Thus $A(\tau r, \lambda r) \succeq A(\tau, \lambda) \iff n_-(J(\tau r) - r J(\tau)) = 0 \iff K^\top(P(\tau r) - P(\tau))K \succeq (r - 1)J(\tau)$.
\end{proof}

Proposition~\ref{prop:inertia} describes a single layer with hard projection and an empty editing history. In sequential editing, SPHERE accumulates a history, refits its targets and applies soft attenuation. These changes place the sequential run outside the proposition's assumptions.

\paragraph{Spectral discontinuity, post-hoc Weyl bound, and numerical criterion.}
At cutoff $u = 0.02$, the positive definite matrices $C = \diag(0.02 - 10^{-12},\, 0.02 + 10^{-12})$ and $\widehat{C} = \diag(0.02 + 10^{-12},\, 0.02 - 10^{-12})$ satisfy $\nn{\widehat{C} - C}_2 = 2 \times 10^{-12}$ and share both the spectrum $\{0.02 - 10^{-12},\, 0.02 + 10^{-12}\}$ and writable dimension ($1$), yet they are distinct matrices that swap writable subspaces so $\nn{\mathbf{1}_{[0, 0.02)}(\widehat{C}) - \mathbf{1}_{[0, 0.02)}(C)}_2 = 1$. For $C, \widehat{C} \succeq 0$, Weyl's inequality makes $\nn{\widehat{C} - C}_2 < \min_{\mu \in \operatorname{spec}(C)} |\mu - u|$ sufficient (though not necessary, as this example shows) to preserve writable dimension,
\[
  \dim\operatorname{range}(\mathbf{1}_{[0, u)}(\widehat{C}))
  = \dim\operatorname{range}(\mathbf{1}_{[0, u)}(C)),
\]
without guaranteeing identical subspaces, while positive semidefiniteness prevents eigenvalues from crossing $0$.

For the empirical layer-4 check on tool $X \in \{L, F\}$, let $A_O := A_{E_O}(\tau, \lambda)$, $\widehat{A}_X := A_{E_O}(\tau r, \lambda r)$, and $A_X := A_{E_X}(\tau, \lambda)$, and set $\widehat{\Delta A} := \widehat{A}_X - A_O$, $\Delta A_{\mathrm{obs}} := A_X - A_O$, and $\eta := \nn{A_X - \widehat{A}_X}_2 = \nn{\Delta A_{\mathrm{obs}} - \widehat{\Delta A}}_2$. With symmetric eigenvalues ordered as $\lambda_1 \ge \cdots \ge \lambda_m$, Weyl's inequality gives $|\lambda_j(\Delta A_{\mathrm{obs}}) - \lambda_j(\widehat{\Delta A})| \le \eta$, so forecast eigenvalues outside $[-\eta, \eta]$ retain their signs in $\Delta A_{\mathrm{obs}}$, yielding
\begin{equation}
  n_+(\Delta A_{\mathrm{obs}}) \ge \#\{j : \lambda_j(\widehat{\Delta A}) > \eta\},
  \qquad
  n_-(\Delta A_{\mathrm{obs}}) \ge \#\{j : \lambda_j(\widehat{\Delta A}) < -\eta\}.
  \label{eq:weyl-cert}
\end{equation}
The error bound in~\eqref{eq:weyl-cert} is evaluated after the experiment because $\eta$ depends on the observed operator $A_X$. In FP64 ($m = 64$, binary64 $\varepsilon_{64} = 2^{-52}$), we classify an eigenvalue as numerically zero when its magnitude is at most $\mathrm{tol}(M_a, M_b) := 1024\,\varepsilon_{64}\, m \max(1, \nn{M_a}_2, \nn{M_b}_2)$. None met this criterion across the 90 batches ($0 / 5{,}760$).
Here we set $(M_a, M_b)$ to $(\widehat{A}_X, A_O)$ for $\widehat{\Delta A}$, $(\widehat{\Delta A}, \Delta A_{\mathrm{obs}})$ for $\Delta A_{\mathrm{obs}}$, and $(J_{E_O}(\tau r), r J_{E_O}(\tau))$ for the direct Gram check (theoretically $0 \preceq A \prec \Id_m$ and $-\Id_m \prec \Delta A \prec \Id_m$). For the post-hoc empirical sign check, we add $\eta$ to the response-difference tolerance. Because eigenvectors of $\widehat{\Delta A}$ linearly combine batch requests on layer~4 before BF16 writeback and layers 5--8, exact local inertia does not determine multi-layer four-check outcomes (Section~\ref{sec:forecast}, Appendix~\ref{app:forecast}).

\subsection{How Damping Can Reverse the Ranking of Two Subspaces in One Layer}
\label{app:two-key-case}

Take the two projectors $P_N,P_M$ and a common penalty as in Section~\ref{sec:coupling-exp}. We compare how much each subspace can reduce the ridge objective within one layer.

\paragraph{One key preserves the ordering.}
With no history and a unit target, the fitted value for one key $k'$ is $a_j/(a_j+\lambda)$, where $a_j=\|P_j k'\|^2$ and $P_j$ projects onto the writable space of $j\in\{N,M\}$. As $\lambda$ varies, whichever space carries greater projected key energy always fits better.

\begin{figure}[htbp]
\centering
\includegraphics[width=0.62\linewidth]{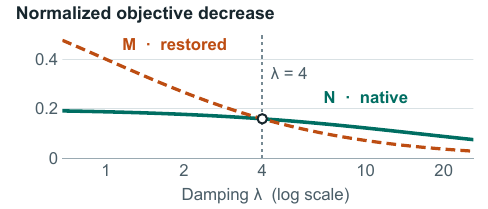}
\caption{\textbf{A reversal without interference between keys.} In~\eqref{eq:two-key}, the larger drop in the layer objective switches from $M$ to $N$ as damping increases, even though the two keys remain orthogonal throughout.}
\label{fig:crossing}
\end{figure}

\paragraph{Two orthogonal keys can reverse it.}
Take $C=\diag(2,1/2)$, $\tau=1$, and $S=\diag(2,1/2)$. Then $N$ writes on the first axis and $M$ on the second. Choose the scaled keys as the columns of $\diag(4,1)$ and targets $Y=(1,2)$. Let $d_j$ be the drop in the regularized sum of squares from zero update, divided by $\|Y\|^2$. Solving along each axis gives
\begin{equation}
 d_N-d_M=\tfrac15\!\left(\frac{16}{16+\lambda}
                   -\frac{4}{1+\lambda}\right).
 \label{eq:two-key}
\end{equation}
The larger target favors $M$, while the longer key favors $N$ because its fit decays more slowly as damping increases. Each request continues to favor the same subspace. The ranking reverses at $\lambda=4$ only when the two requests are evaluated together (Figure~\ref{fig:crossing}). Here the ranking is by the regularized objective at one layer. Section~\ref{sec:coupling-exp} compares retention after all five layers have been edited.

\subsection{Limits of Per-Layer Scalar Alignment and Row-Mixing Contraction}
\label{app:scalar-limit}

We first bound the drift from input rescaling ($T$) that remains after multiplying $E$ (mid-balance) by one scalar per layer. The bounds cover every choice of these scalars. We then examine how averaging over input coordinates reduces variance and compare the residual drift in BF16 with the observed editing outcomes.

\paragraph{Scalar optimality and minimax bound.}
On a bias-free SwiGLU+RMSNorm layer with nonempty active set $\mathcal{A}$~\eqref{eq:active-set} (all $p$ channels in layers 4--8), $\nn{u_i^\top \Gamma}_2 > 0$ implies $\nn{u_i}_2 > 0$. For positive diagonal $T = \diag(t)$ ($t \in \mathbb{R}_{>0}^{d_{\mathrm{model}}}$), set $v := (t_1^2, \dots, t_{d_{\mathrm{model}}}^2)^\top \in \mathbb{R}_{>0}^{d_{\mathrm{model}}}$. Each active row $u_i^\top$ of $U$ induces a probability column vector $p_i \in \mathbb{R}^{d_{\mathrm{model}}}$. We can therefore rewrite~\eqref{eq:mid-drift} using $\nn{u_i^\top T}_2^2 / \nn{u_i}_2^2 = p_i^\top v$ as
\begin{equation}
\begin{aligned}
  p_{ij} &:= \frac{U_{ij}^2}{\nn{u_i}_2^2},
  \qquad
  r_i := p_i^\top v = \sum_{j=1}^{d_{\mathrm{model}}} p_{ij} t_j^2, \\
  \rho_i &= \frac{1}{2}\log\frac{\nn{u_i}_2}{\nn{u_i^\top T}_2}
           = -\frac{1}{4}\log r_i,
\end{aligned}
\label{eq:row-mix-rho}
\end{equation}
where $p_{ij} \ge 0$, $\sum_j p_{ij} = 1$, and $r_i$ differs from $r$ in Section~\ref{sec:forecast}. Any per-layer scalar rule sets $b_i = c\,\bmid_i$ on $O$ and $b_i' = c'\,(\bmid_i)'$ under~\eqref{eq:ts-action}, where $c, c' > 0$ may depend on weights, gains, or $(T, S)$. With scalar log-shift $\Delta := \log(c'/c) \in \mathbb{R}$,~\eqref{eq:mid-drift} gives log frame drift
\begin{equation}
  \log\frac{b_i'}{s_i b_i} = \rho_i + \Delta
  \qquad (i \in \mathcal{A}).
  \label{eq:scalar-shift}
\end{equation}

\begin{proposition}[Per-layer scalar optimality and minimax envelope]
\label{prop:scalar-envelope}
Fix a bias-free SwiGLU+RMSNorm layer with nonempty active set $\mathcal{A}$~\eqref{eq:active-set}. For a fixed exact $(T, S)$ rescaling~\eqref{eq:ts-action}, set $\bar{\rho} := \frac{1}{|\mathcal{A}|}\sum_{i \in \mathcal{A}} \rho_i$, $r_{\min} := \min_{i \in \mathcal{A}} r_i$, $r_{\max} := \max_{i \in \mathcal{A}} r_i$, $\rho_{\min} := \min_{i \in \mathcal{A}} \rho_i$, and $\rho_{\max} := \max_{i \in \mathcal{A}} \rho_i$. Over the class of per-layer scalar rules~\eqref{eq:scalar-shift}---parameterized by log-shift $\Delta \in \mathbb{R}$, even allowing $(c, c')$ and $\Delta$ to depend on $(S, T)$---log frame drift satisfies the following three properties.
\begin{enumerate}
  \item[(a)] Mean squared log frame drift $\frac{1}{|\mathcal{A}|}\sum_{i \in \mathcal{A}} (\rho_i + \Delta)^2$ is minimized at the unique log-shift value $\Delta_{\mathrm{RMS}}^* = -\bar{\rho}$, shared by every rule with $\log(c'/c) = -\bar{\rho}$ rather than by a unique rule. Without knowing $(S, T)$, $H$ attains this optimum by averaging $\log(\bgf_i / \bmid_i)$ over $\mathcal{A}$, reducing to~\eqref{eq:layer-scaled}--\eqref{eq:ls-drift} when $|\mathcal{A}| = p$.
  \item[(b)] For fixed $T$, there exists a scalar log-shift $\Delta \in \mathbb{R}$ achieving exact active-row alignment ($\rho_i + \Delta = 0$ for all $i \in \mathcal{A}$) iff $r_i$ is constant on $\mathcal{A}$. Any given rule~\eqref{eq:scalar-shift} achieves exact alignment on $\mathcal{A}$ iff $\rho_i$ takes a constant value $\rho_0$ (equivalently, $r_i$ is constant) on $\mathcal{A}$ and its log-shift satisfies $\Delta = -\rho_0$. Across all positive diagonal $T$, exact alignment on $\mathcal{A}$ is attainable by some per-layer scalar rule (allowed to vary with $T$, with log-shift $\Delta(T)$) iff all $p_i$ ($i \in \mathcal{A}$) coincide.
  \item[(c)] The tight minimax lower bound on max absolute log frame drift is
  \begin{equation}
    \min_{\Delta \in \mathbb{R}}\, \max_{i \in \mathcal{A}} \lvert \rho_i + \Delta \rvert
    = \frac{1}{8}\log\frac{r_{\max}}{r_{\min}},
    \label{eq:scalar-minimax}
  \end{equation}
  attained at the unique log-shift value $\Delta_\infty^* = -\frac{1}{2}(\rho_{\max} + \rho_{\min}) = \frac{1}{8}\log(r_{\min} r_{\max})$ (unique as a shift value, not as a rule).
  Outside this scalar class, per-channel gain folding ($G$,~\eqref{eq:gain-folded}) achieves zero log frame drift over $\mathbb{R}$, strictly separating from all scalar rules iff $\frac{1}{8}\log(r_{\max}/r_{\min}) > 0$ (when $r_i$ is constant, any scalar rule with $\Delta = -\bar{\rho}$ also attains zero log frame drift).
\end{enumerate}
\end{proposition}

\begin{proof}
For~(a), $\sum_{i \in \mathcal{A}}(\rho_i - \bar{\rho}) = 0$ gives $\frac{1}{|\mathcal{A}|}\sum_{i \in \mathcal{A}} (\rho_i + \Delta)^2 = \frac{1}{|\mathcal{A}|}\sum_{i \in \mathcal{A}} (\rho_i - \bar{\rho})^2 + (\bar{\rho} + \Delta)^2$, which is minimized uniquely in $\Delta$ at $\Delta_{\mathrm{RMS}}^* = -\bar{\rho}$ (attained by every rule with $\log(c'/c) = -\bar{\rho}$). Averaging~\eqref{eq:ls-drift} over $\mathcal{A}$ shows that $H$ achieves this log-shift from $(D, U, \Gamma)$ alone.
For~(b), fix $T$. To prove \emph{necessity}, suppose a rule with log-shift $\Delta$ obeys $\rho_i + \Delta = 0$ for all $i \in \mathcal{A}$. Then $\rho_i$ takes the constant value $\rho_0 := -\Delta$ on $\mathcal{A}$, so $r_i = e^{-4\rho_i} = e^{4\Delta}$ is constant on $\mathcal{A}$ and $\Delta = -\rho_0$. For \emph{sufficiency}, suppose $r_i$ is constant on $\mathcal{A}$. Then $\rho_i = -\frac{1}{4}\log r_i$ takes a single value $\rho_0$, so any rule with $\Delta = -\rho_0$ yields $\rho_i + \Delta = 0$ on $\mathcal{A}$.
Now consider all positive diagonal $T$. For \emph{sufficiency}, suppose all $p_i$ ($i \in \mathcal{A}$) coincide. Then $r_i = p_i^\top v$ is constant on $\mathcal{A}$ for every $v \in \mathbb{R}_{>0}^{d_{\mathrm{model}}}$, so choosing $\Delta(T) = -\rho_0(T)$ (attained, e.g., by $H$) aligns all active rows. For \emph{necessity}, if exact alignment is attainable for every positive diagonal $T$, the fixed-$T$ result forces $(p_i - p_{i'})^\top v = 0$ for all $i, i' \in \mathcal{A}$ and all $v \in \mathbb{R}_{>0}^{d_{\mathrm{model}}}$ because $t \mapsto v$ maps $\mathbb{R}_{>0}^{d_{\mathrm{model}}}$ onto itself. Comparing $v_0 := \mathbf{1}_{d_{\mathrm{model}}}$ with $v_0 + e_j$ yields $p_{ij} = p_{i'j}$ for every $j$.
For~(c), since $r \mapsto -\frac{1}{4}\log r$ decreases strictly, we have $\rho_{\min} = -\frac{1}{4}\log r_{\max}$ and $\rho_{\max} = -\frac{1}{4}\log r_{\min}$, so for every $\Delta \in \mathbb{R}$,
\[
  \max_{i \in \mathcal{A}} \lvert \rho_i + \Delta \rvert
  \ge \max\bigl(\rho_{\max} + \Delta,\, -(\rho_{\min} + \Delta)\bigr)
  \ge \frac{\rho_{\max} - \rho_{\min}}{2}
  = \frac{1}{8}\log\frac{r_{\max}}{r_{\min}}.
\]
Equality requires $\rho_{\max} + \Delta = -(\rho_{\min} + \Delta)$, which uniquely fixes $\Delta = \Delta_\infty^*$, and $\rho_{\min} + \Delta_\infty^* \le \rho_i + \Delta_\infty^* \le \rho_{\max} + \Delta_\infty^*$ then confirms $\max_{i \in \mathcal{A}} |\rho_i + \Delta_\infty^*| = \frac{1}{2}(\rho_{\max} - \rho_{\min})$. By Lemma~\ref{lem:active-scale}, $G$ obeys $B' = BS$ over $\mathbb{R}$, giving zero log frame drift on $\mathcal{A}$ and strictly separating from all scalar rules iff $\frac{1}{8}\log(r_{\max}/r_{\min}) > 0$.
\end{proof}

Because $H$ uses $-\bar{\rho}$ rather than the oracle midpoint $\Delta_\infty^*$, skewed channel tails can push its max absolute log frame drift above~\eqref{eq:scalar-minimax}. Proposition~\ref{prop:scalar-envelope} bounds exact real-arithmetic log frame drift over per-layer scalar multiples of $E$, rather than floating-point edits, arbitrary algorithms, or post-projection accuracy.

\paragraph{Row-mixing variance contraction.}
Draw $\iota \sim \operatorname{Unif}(\mathcal{A})$ and $\kappa \in \{1, \dots, d_{\mathrm{model}}\}$ with $\mathbb{P}(\kappa = j \mid \iota = i) = p_{ij}$, and set $\xi := t_\kappa^2 > 0$.
Then $\mathbb{E}[\xi \mid \iota = i] = r_i$, and $\kappa$ has marginal column vector $\bar{p} := \frac{1}{|\mathcal{A}|}\sum_{i \in \mathcal{A}} p_i$.

\begin{proposition}[Row-mixing variance contraction]
\label{prop:row-mixing}
Let $\mathrm{sd}(r) := \bigl(\operatorname{Var}_{\iota}(r_{\iota})\bigr)^{1/2}$ and $\mathrm{RMS}_H^{\mathrm{ideal}} := \bigl(\operatorname{Var}_{\iota}(\rho_{\iota})\bigr)^{1/2}$.
\begin{enumerate}
  \item[(a)] Under $\bar{p}$, total variance splits as
  \begin{equation}
    \operatorname{Var}(\xi)
    = \operatorname{Var}_{\iota}(r_{\iota})
      + \mathbb{E}\!\bigl[\operatorname{Var}(\xi \mid \iota)\bigr].
    \label{eq:tot-var}
  \end{equation}
  When $\operatorname{Var}(\xi) = 0$, $r_i$ is constant on $\mathcal{A}$ and $\mathrm{RMS}_H^{\mathrm{ideal}} = 0$. When $\operatorname{Var}(\xi) > 0$, setting $\eta^2 := \operatorname{Var}_{\iota}(r_{\iota}) / \operatorname{Var}(\xi) \in [0, 1]$ with nonnegative square root $\eta := \sqrt{\eta^2} \in [0, 1]$ (distinct from $\eta$ in~\eqref{eq:weyl-cert}) yields $\mathrm{sd}(r) = \eta\,\mathrm{sd}(\xi)$.
  \item[(b)] Ideal $H$ RMS log frame drift satisfies
  \begin{equation}
    \frac{\mathrm{sd}(r)}{4 r_{\max}}
    \le \mathrm{RMS}_H^{\mathrm{ideal}}
    \le \frac{\mathrm{sd}(r)}{4 r_{\min}}.
    \label{eq:rms-sandwich}
  \end{equation}
\end{enumerate}
\end{proposition}

\begin{proof}
Equation~\eqref{eq:tot-var} follows from the law of total variance conditional on $\iota$ since $\mathbb{E}[\xi \mid \iota = i] = r_i$. Nonnegativity implies $0 \le \operatorname{Var}_{\iota}(r_{\iota}) \le \operatorname{Var}(\xi)$, yielding $\mathrm{RMS}_H^{\mathrm{ideal}} = 0$ when $\operatorname{Var}(\xi) = 0$ and $\mathrm{sd}(r) = \eta\,\mathrm{sd}(\xi)$ via nonnegative square roots when $\operatorname{Var}(\xi) > 0$.
For~(b), with $N := |\mathcal{A}|$, expanding $(x_i - x_{i'})^2 = ((x_i - \bar{x}) - (x_{i'} - \bar{x}))^2$ gives $\operatorname{Var}_{\iota}(x_{\iota}) = \frac{1}{2N^2}\sum_{i, i' \in \mathcal{A}}(x_i - x_{i'})^2$. Applying the mean value theorem to $g(u) := -\frac{1}{4}\log u$ on $[r_{\min}, r_{\max}]$, where $|g'(u)| = (4u)^{-1}$, gives $|r_i - r_{i'}| / (4 r_{\max}) \le |\rho_i - \rho_{i'}| \le |r_i - r_{i'}| / (4 r_{\min})$. Squaring, averaging over $\mathcal{A}^2$, dividing by $2$, and taking square roots yields~\eqref{eq:rms-sandwich}.
\end{proof}

The $30$ comparisons cover three models, two tools (LMDeploy-SQ and MIT-AWQ) and layers 4--8. Comparisons on the same checkpoint are paired and cannot be treated as independent trials. From the stored $(U, T)$ we obtain values of $\eta^2$ between $0.84\%$ and $5.48\%$ (median $1.93\%$, Table~\ref{tab:scalar-limit}). Thus over $94.5\%$ of $\operatorname{Var}(\xi)$ lies within rows.
Row density alone cannot tell us how much variance averaging removes. The ratio also cannot bound log drift or margins across layers on its own, since~\eqref{eq:rms-sandwich} also depends on $\mathrm{sd}(\xi) / (4 r_{\min})$. The distinction between variation within a layer and variation across layers matters here. Section~\ref{sec:tools-layer-scaled} reports the share ($99.917\%$--$99.981\%$) of the total uncentered squared log drift under $E$ explained by the means of five layers. Here $\eta^2$ compares the between-row variance of $r_i$ in a single layer with $\operatorname{Var}(\xi)$ before taking logarithms.

\begin{table}[t]
\centering
\caption{Coordinate bounds across 30 paired model--layer--tool comparisons (3 models $\times$ 2 tools $\times$ layers 4--8, not independent trials) and reset outcomes across 18 paired model--group--tool cells (3 models $\times$ 3 groups $\times$ 2 tools, distinct from Section~\ref{sec:forecast}'s 18/18 first-layer $E$ forecasts in Table~\ref{tab:app-forecast-18}). Offsets $z_i^m = \log(\widehat{b}_i^m / (s_i b_i^m))$ follow~\eqref{eq:bf16-drift}, post-hoc scalar floors optimize constant shifts of realized $z^E$, layer-4 shift denotes own-$A_O$-normalized pooled shift (Table~\ref{tab:app-observed-shift}), and flips count requests out of 320 where any probe verdict differs between $O$ and $X \in \{L, F\}$. The final column counts cases where $G$ is lower than, tied with, or higher than the row benchmark.}
\label{tab:scalar-limit}
\vspace{4pt}
\footnotesize
\setlength{\tabcolsep}{4.2pt}
\begin{tabular}{@{}lrrrr@{}}
\toprule
Metric & Min & Median & Max & $G$ (low, tie, high) \\
\midrule
\multicolumn{5}{@{}l}{\textit{Pre-edit coordinates (30 paired model--layer--tool comparisons)}} \\
Ideal row-mixing $\eta^2$ (\%) & 0.84135 & 1.93192 & 5.47765 & --- \\
BF16 max $|z_i|$: Gain-Folded & 0.000465 & 0.001791 & 0.002171 & --- \\
BF16 max $|z_i|$: post-hoc scalar floor & 0.026229 & 0.084101 & 0.212800 & 30 / 0 / 0 \\
BF16 max $|z_i|$: Layer-Scaled & 0.050003 & 0.157207 & 0.411394 & 30 / 0 / 0 \\
BF16 RMS $z$: Gain-Folded & 0.000070 & 0.000136 & 0.000354 & --- \\
BF16 RMS $z$: post-hoc scalar floor & 0.003028 & 0.007234 & 0.013304 & 30 / 0 / 0 \\
BF16 RMS $z$: Layer-Scaled & 0.003048 & 0.007234 & 0.013306 & 30 / 0 / 0 \\
\midrule
\multicolumn{5}{@{}l}{\textit{Downstream reset outcomes (18 paired model--group--tool cells)}} \\
Layer-4 shift (own $A_O$): Gain-Folded & 0.000469 & 0.000673 & 0.001855 & --- \\
Layer-4 shift (own $A_O$): Layer-Scaled & 0.000496 & 0.000824 & 0.002035 & 16 / 0 / 2 \\
Any-probe flips (/320): Gain-Folded & 0 & 5 & 10 & --- \\
Any-probe flips (/320): Layer-Scaled & 1 & 5 & 9 & 4 / 4 / 10 \\
\bottomrule
\end{tabular}
\end{table}

\paragraph{BF16 coordinates and downstream outcomes.}
On the BF16 checkpoints we fit a constant log shift to the observed $z^E$ in~\eqref{eq:bf16-drift} after preprocessing. The smallest possible maximum absolute log drift is $\frac{1}{2}(\max_i z_i^E - \min_i z_i^E)$, and the smallest possible RMS log drift is $\mathrm{sd}(z^E)$. Proposition~\ref{prop:scalar-envelope} gives its guarantee in exact arithmetic. In the measured runs, $G$ stayed below both fitted minima in all 30 model--layer--tool comparisons (Table~\ref{tab:scalar-limit}). The median of the maximum $|z_i|$ was $0.001791$, compared with $0.084101$ for the best scalar shift and $0.157207$ for $H$. The largest RMS log drift was $0.000354$. Even the smallest RMS drift attainable by a scalar was more than $8.5\times$ as large ($0.003028$). As~\eqref{eq:pythagorean} predicts, $H$ tracked the latter bound up to small BF16 rounding errors.

With batch resets, we compare $G$ and $H$ across 18 combinations of model, request group and tool. We ask whether a smaller response shift coincides with fewer flips. Section~\ref{sec:forecast} tests a separate prediction for the first layer under $E$ (18/18). Relative to each rule's own $A_O$, $G$ gave a smaller layer-4 response shift in 16 of 18 comparisons (medians $0.000673$ and $0.000824$). The exceptions were Qwen2.5-7B Group~1 on $L, F$. The number of requests with a flip was lower than under $H$ in 4 of 18 comparisons, equal in $4$ and higher in $10$. Both medians were $5/320$.
The exact bounds concern coordinates, whereas BF16 decisions depend on the margins after editing. Once $H$ reduces the RMS log drift to $\sim 10^{-2}$ and the layer-4 shift to $\sim 10^{-3}$, we cannot tell how much of the remaining disagreement comes from BF16 rounding, attention rescaling, interactions across layers or margins crossing zero. Under Theorem~\ref{thm:wrap}, channelwise gain folding ($G$) guarantees equivariance over $\mathbb{R}$ for any row mixing. A higher editing success rate in floating point does not follow from this guarantee.

\paragraph{Exact two-dimensional counterexample.}
Unlike Appendix~\ref{app:two-channel}, where frames already differ on $O$, we set $d_{\mathrm{model}} = p = 2$ and $U = D = \Gamma = \Id_2$ so that $B_E = B_H = B_G = \Id_2$ on $O$. Under RMSNorm with stabilizer $\epsilon > 0$ (denominator $\sqrt{\frac{1}{2}\nn{h}_2^2 + \epsilon}$), inputs $h^{(i)} = \sqrt{2\epsilon}\, e_i$ ($i \in \{1, 2\}$) have denominator $\sqrt{2\epsilon}$ and normalized output $z^{(i)} = e_i$, whereas $h^{(0)} = 0$ has denominator $\sqrt{\epsilon}$ and $z^{(0)} = 0$.
Taking $\Wgate = \beta \Id_2$ with the unique $\beta > 0$ solving $\SiLU(\beta) = 1$ gives $k(z^{(i)}) = e_i$ and $k(z^{(0)}) = 0$. A 100-sample background containing one $h^{(1)}$, one $h^{(2)}$, and $98$ copies of $h^{(0)}$ yields $C = 0.01\,\Id_2$. At $\tau = 0.02$ and $\lambda = 10$ for $k = e_2$, all three frames have $C_{22}^* = 0.01 < 0.02$ and response $1/11$ on $O$. Applying pure upstream scaling $S = \Id_2$ and $T = \diag(4, 1/4)$ via~\eqref{eq:ts-action} ($\Wgate' = \Wgate T$, $U' = UT$, $\Gamma' = T^{-1}$) preserves keys and leaves $C' = 0.01\,\Id_2$.
With zero mixing ($\eta^2 = 1$), we obtain $r = (16, 1/16)$ and $\bar{\rho} = 0$, which shifts $H$ to $B_H' = \diag(1/2, 2)$ and matches the minimax log-drift bound $\log 2$. Consequently, $(B_H' C' B_H')_{22} = 0.04 \ge 0.02$ protects axis~2 and drops $H$'s response on $k = e_2$ from $1/11$ to $0$, whereas $G$ preserves $B_G' = \Id_2$ and response $1/11$. This non-mixing construction isolates the algebraic boundary of scalar alignment and does not represent pretrained checkpoints under real tools, where $\eta^2 \le 5.48\%$.

\section{Reproducibility Protocol and Implementation Details}
\label{app:protocol}

In Tables~\ref{tab:intervene} and~\ref{tab:main_tools}, \emph{Reset} uses fixed settings and shares targets fitted on the original model across all copies. Three further comparisons vary these choices. Appendix~\ref{app:scale-arms} repeats the interventions with scales extracted from the tools in place of synthetic scales. Appendix~\ref{app:transfer} varies the settings at fixed targets. The main comparison in Appendix~\ref{app:independent} retains the reset solver but fits targets separately on each copy.

We follow the notation of Sections~\ref{sec:setup}--\ref{sec:frame-forecast}. Appendix~\ref{app:legacy} describes the separate controlled comparison of four editors \citep{fang2025alphaedit,ikram2026crispedit,liu2026sphere,qian2026adape}.

\subsection{Checkpoints, Requests, and Paired Evaluation}
\label{app:protocol-data}

\paragraph{Models and architectural scope.}
We run three instruction-tuned BF16 checkpoints in \texttt{eval} mode with dropout disabled. They are Qwen2.5-1.5B-Instruct, Qwen2.5-7B-Instruct \citep{qwen2024qwen25} and Llama-3.1-8B-Instruct \citep{grattafiori2024llama3} (Table~\ref{tab:protocol-models}). We update the MLP down projections $D$ in decoder layers $\ell \in \{4, 5, 6, 7, 8\}$, numbered from 0. All three models have bias-free MLP projections ($\Wgate, U, D$) in these layers. Qwen2.5 retains biases in the query, key and value projections of attention. The Qwen2.5 checkpoints share a tokenizer. Llama-3.1-8B uses its own. The tokenizer entry counts in Table~\ref{tab:protocol-models} differ from the output-head widths.

\suppressfloats[t]
\begin{table}[!htbp]
\centering
\caption{Evaluated BF16 checkpoints (abbreviated revision hashes), edited-layer dimensions ($d_{\mathrm{model}}$ / $p$), parameter tensor counts, tokenizer entry counts, WikiText-103 retained training lines covering the $400 \times 512$ ($204{,}800$-token) background and its first-$8$-block ($8 \times 512 = 4{,}096$-token) tool-calibration slice, and per-tool scaling operations (GQA $V \to O$ skipped in every layer).}
\label{tab:protocol-models}
\vspace{4pt}
\small
\setlength{\tabcolsep}{5pt}
\begin{tabular}{@{}lcccccc@{}}
\toprule
Checkpoint (HF revision) & Layers & Hidden $d_{\mathrm{model}}$ / & Tensors & Tokenizer & WT103 lines & Tool ops \\
                         &        & MLP $p$                       &         & entries   & (bg / cal)  & (GQA skip) \\
\midrule
Qwen2.5-1.5B-Instruct (\texttt{989aa798}) & 28 & 1,536 / 8,960  & 338 & 151,665 & 1,263 / 21 & 84 (28) \\
Qwen2.5-7B-Instruct (\texttt{a09a3545})   & 28 & 3,584 / 18,944 & 339 & 151,665 & 1,263 / 21 & 84 (28) \\
Llama-3.1-8B-Instruct (\texttt{0e9e39f2}) & 32 & 4,096 / 14,336 & 291 & 128,256 & 1,292 / 21 & 96 (32) \\
\bottomrule
\end{tabular}
\end{table}

\paragraph{Cohort selection, deduplication, and coverage.}
From the 21,919 records in CounterFact \citep{meng2022rome}, we selected three disjoint cohorts of 320 requests each (Groups~1--3). Each contains five ordered batches of 64 requests, for 960 requests in total. For Group~1, we sorted by the SHA-256 hash of a fixed prefix concatenated with the decimal \texttt{case\_id}. We excluded a previous set of 480 requests together with their subjects and prompts, enforced uniqueness greedily across five blocks of 80 and retained the first 64 requests in each block.
For Groups~2 and~3 we took the 0-indexed slices $[768, 1088)$ and $[1088, 1408)$ of a separate sequence deduplicated greedily with seed \texttt{12232027}. We checked that each record had distinct, nonempty old and new answers and five distinct prompts (the rewrite, two paraphrases and two neighborhood prompts). Each cohort contained 320 unique subjects and 1,600 unique prompts. Groups~1--3 were pairwise disjoint and did not overlap the audited development sets under either of two normalizations, case folding with whitespace collapse or restriction to ASCII letters and digits.
The reset experiments with full preprocessing use Groups~1--3 (960 requests per model). Sequential SPHERE and its order control use Group~1 (320 per model). The controlled $S$-only and weak-damping ($\lambda = 1$) experiments use Groups~1--2 (640 per model). To isolate $S/T/ST$ locally, we edit Qwen2.5-1.5B on Group~3 (320 requests). We also check coordinates at layer~4 on all three models and at layers 4--8 on Qwen2.5-1.5B and Llama-3.1-8B. All three models receive the same requests in the same batch order. This pairs the 2,880 observations across models. Requests with different wording may still express the same fact or relation. We had seen some results from each cohort before conducting the follow-up analyses.

\paragraph{Tokenization, scoring, denominators, and sensitivity checks.}
For prompt $x$ and candidate completion $y = (y_1, \dots, y_{n_y})$, we evaluate batches of 64 and compute the mean teacher-forced log probability
\begin{equation}
\label{eq:protocol-score}
\ell(y \mid x) = \frac{1}{n_y}\sum_{j=1}^{n_y} \log p_\theta(y_j \mid x, y_{<j}).
\end{equation}
For each request we score the original prompt, the first nonempty paraphrase and the first two nonempty neighborhood prompts. We omit the second paraphrase. We replace any leading spaces in each candidate with a single space, tokenize the prompt and candidate separately with \texttt{add\_special\_tokens=False} and concatenate the tokens. We add no BOS token or chat template, including on Llama-3.1-8B. We pad batches on the right and average over all candidate tokens in~\eqref{eq:protocol-score}.
We define the margin $\mu$ as $\ell(y_{\text{new}} \mid x) - \ell(y_{\text{old}} \mid x)$ on the rewrite and paraphrase and $\ell(y_{\text{old}} \mid x) - \ell(y_{\text{new}} \mid x)$ on the two neighborhood prompts. A request passes on a given version exactly when all four margins satisfy $\mu > 0$. Ties fail. Joint success requires all $3 \times 4 = 12$ checks to pass across the three versions.
We count a \emph{joint-outcome flip} when a request passes all four checks on one version and fails on another. An \emph{any-probe flip} requires only that the versions disagree on at least one prompt. If all three versions fail a request but fail on different prompts, only the second measure registers a flip. If all three fail on the same prompts, neither does. We report joint success alongside both measures to distinguish consistent failure from consistent success.

We use four reference sets for paired comparisons. (i) For joint success, the denominator is the number of requests evaluated. With full preprocessing this is $960$ for reset and $320$ for sequential editing, and we count successes in $O_m \cap L_m \cap F_m$. The controls use $640$ requests, with $O_m \cap C_m \cap A_m$ for \emph{OCA} and $O_m \cap D_m \cap A_m$ for \emph{ODA}. (ii) For retention we fix the native editor's successes $O_N$ on the original within each protocol. (iii) To compare two methods $A, B$ from a common starting set, we use $O_A \cap O_B$. The intersection for all four methods is $O_4$. (iv) For the comparison of $\lambda = 10$ and $\lambda = 1$, we fix $O_N(10) \cap O_N(1)$ across both damping levels. Each level in isolation has its own $O_N(\lambda)$.
To check sensitivity to pre-edit differences, we recompute net gains post hoc on requests for which the versions agreed before editing ($935, 948, 950 / 960$ for reset and $313, 315, 317 / 320$ for sequential editing). We also omit one batch at a time. For sequential editing, we group the final scores of the 320 requests by their original batch and omit each batch from the tally only. The edit history stays intact. Finally, we vary the margin threshold $\varepsilon$ over $\{0, 0.01, 0.05, 0.1\}$ and every exact breakpoint in $[0, 0.1]$. These checks measure forced-choice preferences and retention on two neighborhood prompts. They do not measure free generation or general capability.

\subsection{Pre-Quantization Floating-Point Pipelines and Pre-Edit Verification}
\label{app:protocol-tools}

\paragraph{Background corpus packing and out-of-calibration drift probe.}
We estimate background moments from the official \texttt{wikitext-103-raw-v1} training split (revision \texttt{b08601e04326}, \citealp{merity2017pointer}). We read lines in order, strip surrounding whitespace and keep lines of length $\ge 80$ characters. We tokenize each line without special tokens, concatenate the results without separators and take the first $204{,}800$ tokens ($400 \times 512$ blocks). Both Qwen2.5 models produce identical token streams. Llama-3.1-8B uses its own tokenizer (Table~\ref{tab:protocol-models}).
Both tools calibrate on the first 8 blocks (\texttt{block[0..7]}, $4{,}096$ tokens, 21 lines) of the same 400-block background used for editing. We measure pre-edit BF16 drift from $O$ (Table~\ref{tab:protocol-preedit}) at 64 positions ($7, 15, \dots, 511$) in \texttt{block[8]} and on the 320 CounterFact requests in Group~1. The block lies outside the 8 calibration blocks but within the 400 blocks used for editing.

\paragraph{LMDeploy-SQ ($L$), MIT-AWQ ($F$), replay, and digest audit.}
We stop both pipelines before integer packing and retain the weights in BF16. For \textbf{LMDeploy-SQ ($L$)}, we use the floating-point smoothing routines \texttt{CalibrationContext} and \texttt{smooth\_layers} in InternLM LMDeploy v0.18.0 (\texttt{e0cdcec94187}, \citealp{internlm2023lmdeploy}). This implementation differs from the original SmoothQuant reference code \citep{xiao2023smoothquant}. On the first 8 WT103 blocks (\texttt{block[0..7]}), we calibrate seven linear input sites per layer in batches of $1 \times 512$, with migration exponent $0.5$ and group size $-1$. We perform no scale search.
For \textbf{MIT-AWQ ($F$)}, we run the floating-point scale search \texttt{run\_awq} from MIT HAN Lab's \texttt{llm-awq} (\texttt{d6e797a42b9e}, \citealp{mithanlab2024llmawq,lin2024awq}). We substitute the same 8 blocks of WT103 for Pile. The search evaluates 20 candidates per group by simulating 4-bit quantization with a group size of 128 and a zero point. We disable clipping, omit packing and retain the within-layer evaluation order and dynamic cache handling of Transformers~4.46.0. For the intermediate channels in layers 4--8, the selected exponents are $(0.45, 0.35, 0.35, 0.35, 0.25)$ on Qwen2.5-1.5B, $(0.65, 0.25, 0.35, 0.35, 0.35)$ on Qwen2.5-7B and $(0.3, 0.3, 0.3, 0.2, 0.2)$ on Llama-3.1-8B.

Both pipelines rescale three groups of weights in the same order at every layer (Table~\ref{tab:protocol-models}). For the attention input $Q$, group~(1) divides the pre-attention RMSNorm gain by $q$ and multiplies the input columns of $W_Q, W_K, W_V$ by $q$. Both pipelines skip GQA $V \to O$. For the MLP input $T$, group~(2) divides the post-attention RMSNorm gain $\gamma$ by $t$ and multiplies the input columns of $\Wgate, U$ by $t$. For the intermediate MLP channels $S$, group~(3) divides the rows of $U$ by $s$ and multiplies the input columns of $D$ by $s$. To reproduce BF16 rounding on $U$ exactly, we multiply by $T$, cast to BF16, divide by $S$ and cast to BF16 again. Between representations we restore the saved original BF16 weights to avoid rounding again when undoing the scaling.
For five of the six model--tool pairs in Table~\ref{tab:protocol-preedit}, we could compare every tensor digest with the upstream record. All matched. On Llama-3.1-8B $F$, 240 of 256 tensors change. Grid search selects exponent $0$ (the identity) for attention $Q$ at layers 3, 4, 25 and 28 using 0-based indexing, leaving $4 \times 4 = 16$ tensors unchanged. For Qwen2.5-7B $L$ the upstream record covers 84 of 339 tensors, namely $U$, $D$ and the post-attention RMSNorm gain $\gamma$ in all 28 layers. BF16 replay matches all 84 digests. No digests were available for the remaining 255 tensors.

\begin{table}[t]
\centering
\caption{Pre-quantization tool digest verification and pre-edit BF16 numerical drift relative to $O$, measured prior to the first sequential edit on 64 out-of-calibration positions ($7, 15, \dots, 511$ of WT103 \texttt{block[8]}, reporting top-1 flips, mean $\mathrm{KL}(O \,\|\, X)$, and relative logit Frobenius error) and on Group-1 CounterFact requests (reporting any-probe flips, joint four-probe flips, and mean $|\Delta\mu|$).}
\label{tab:protocol-preedit}
\vspace{4pt}
\small
\setlength{\tabcolsep}{4pt}
\begin{tabular}{@{}llcccccccc@{}}
\toprule
Model & Tool & Digests & Changed & Top-1 & Mean KL & Logit & Any & Joint & Mean $|\Delta\mu|$ \\
      &      & (match/tot) & tensors & (/64) & $(O\,\|\,X)$ & rel.\ err. & (/320) & (/320) & (Grp.\ 1) \\
\midrule
Qwen2.5-1.5B & LMDeploy-SQ ($L$) & 338 / 338 & 224 & 2 & 0.00121 & 0.0169 & 5 & 1 & 0.0592 \\
Qwen2.5-1.5B & MIT-AWQ ($F$)     & 338 / 338 & 224 & 2 & 0.00126 & 0.0167 & 4 & 1 & 0.0611 \\
Qwen2.5-7B   & LMDeploy-SQ ($L$) &  84 / 339 & 224 & 1 & 0.00112 & 0.0174 & 1 & 0 & 0.0500 \\
Qwen2.5-7B   & MIT-AWQ ($F$)     & 339 / 339 & 224 & 1 & 0.00099 & 0.0184 & 4 & 0 & 0.0518 \\
Llama-3.1-8B & LMDeploy-SQ ($L$) & 291 / 291 & 256 & 2 & 0.00108 & 0.0477 & 3 & 0 & 0.0466 \\
Llama-3.1-8B & MIT-AWQ ($F$)     & 291 / 291 & 240 & 1 & 0.00104 & 0.0198 & 3 & 0 & 0.0472 \\
\bottomrule
\end{tabular}
\end{table}

\subsection{Controlled Intermediate-Channel Scales and Causal Interventions}
\label{app:protocol-controlled}

\paragraph{Controlled scales (Cont-SQ, Pow2-SQ, Ctrl-AWQ).}
Our controlled experiments isolate the intermediate scaling $S$ from the upstream scaling $T$, attention scaling $Q$ and changes to unedited blocks. We apply only $(D, U) \mapsto (DS, S^{-1}U)$ in layers 4--8, keeping $\Wgate$, all RMSNorm gains, attention and the remaining blocks fixed. We calibrate the scales on the same 24 RACE passages in the same order \citep{lai2017race}. We format each passage with the model's prompt or chat template and truncate it to at most 256 tokens. Both Qwen2.5 models receive identical token sequences. Llama-3.1-8B uses its own template and tokenizer.
For channel $i$, let $k_i^{\max} = \max_t |k_{i,t}|$ and $\bar{k}_i = \operatorname{mean}_t |k_{i,t}|$ denote the peak and mean absolute activations entering $D$. The largest absolute weight in the corresponding column of $D$ is $w_i^{\max} = \max_j |D_{j,i}|$. We write $\operatorname{GM}(\bar{k})$ for the geometric mean of $\bar{k}_i$ across channels in the layer. We floor each quantity at $10^{-6}$ and use $\operatorname{clip}_{[1/16,16]}(\cdot)$ to clamp the scales. The three families are
\begin{equation}
\label{eq:protocol-controlled-scales}
s_i^{\mathrm{CSQ}} = \operatorname{clip}_{[1/16,16]}\!\left(\frac{\sqrt{k_i^{\max}}}{\sqrt{w_i^{\max}}}\right),
\qquad
s_i^{\mathrm{Pow2}} = 2^{\operatorname{round}_{\text{even}}(\mathrm{fl}_{32}(\log_2 s_i^{\mathrm{CSQ}}))},
\qquad
s_i^{\mathrm{CAWQ}} = \operatorname{clip}_{[1/16,16]}\!\left(\sqrt{\frac{\bar{k}_i}{\operatorname{GM}(\bar{k})}}\right),
\end{equation}
where Cont-SQ computes the two square roots separately before dividing them. For Pow2-SQ, we take the base-two logarithm of the stored continuous scale in FP32, round to the nearest integer with ties to even, then raise two to that power. Intermediate precision matters near half-integers. All models sum activations within a passage in FP32. Across passages we accumulate in FP32 on Qwen2.5-1.5B and in FP64 on Qwen2.5-7B and Llama-3.1-8B, casting the latter sums back to FP32.
For each model we fix one set of scales for all paired comparisons in the controlled experiments. In particular, every matched mechanism experiment on Qwen2.5-7B uses the same Pow2-SQ scales $D$. We calibrate these scales on 24 RACE passages and the full pipelines $L, F$ on WT103. We analyze the earlier four-editor comparison separately, without pooling individual requests. In that comparison, the upstream CrispEdit implementation edits layers 15--19 instead of 4--8 (Appendix~\ref{app:legacy}).

\paragraph{Two moment paths on Qwen2.5-1.5B.}
Both procedures use 204,800 tokens. The controlled runs compute symmetric products on the CPU in FP64 with $8\times512$ tokens per batch. The reset runs with full preprocessing use $16\times512$ tokens per batch and compute products on the GPU in FP32 with FP64 accumulation. At layers 4 and 8, the protected ranks on the original model are $(3682,2828)$ in the controlled runs (Table~\ref{tab:cost-lower-bound}) and $(3683,2827)$ with full preprocessing.

\paragraph{Four-cell interventions, scalar controls, weak damping, and local $S/T/ST$ isolation.}
For the controlled $2 \times 2$ experiment (Groups~1--2, 640 requests), we obtain the background second moments on $C, D, A$ by transporting those on $O$ analytically in FP64 ($C' = S^{-1} C S^{-1}$). All four conditions start from the same rescaled BF16 checkpoint, transported moments $C'$ and fixed layer-8 targets $Z$. They therefore share the same physical keys $k'$ and residuals at the first edited layer ($\ell = 4$). At this layer, Table~\ref{tab:intervention-quad} in Appendix~\ref{app:proof-ridge} holds exactly in real arithmetic before BF16 writeback. At later layers $\ell \in \{5, \dots, 8\}$, the preceding updates can change both the keys and the residuals across conditions.
We use the physical protected bases $U_O$ and $U_{\mathrm{sc}}$ at $\tau = 0.02$ on $O$ and the scaled checkpoint, respectively. At each layer we transform the physical keys $k'$ according to the intervention. Both-Restored ($R$) uses $S k'$, excludes $U_O$, and right-multiplies updates by $S$. Subspace-Shift ($V$) uses $S k'$, excludes $\operatorname{orth}(S U_{\mathrm{sc}})$, and right-multiplies by $S$. Cost-Shift ($M$) uses $k'$, excludes $\operatorname{orth}(S^{-1} U_O)$, and writes back unchanged. Both-Shifted ($N$) uses $k'$, excludes $U_{\mathrm{sc}}$, and writes back unchanged.
The Pow2-SQ multipliers $D$ we tested shift exponents within the normal BF16 range. We observed no loss of mantissa bits, overflow or underflow. This lets us use $R$ as a positive control for the round trip. It reproduced the candidate scores on $O$ (drift $0.0$) and, after inverse scaling, the weights written back at the edited layers (Appendix~\ref{app:controlled}). Two more controls use a single scalar per layer with the same physical moments. Oracle-Layer ($K$) sets $c_\ell^{K} = \operatorname{GM}(S_\ell)$, which recovers native $N$ on $O$ since $S_\ell = \Id$. Blind-Layer ($J$) computes $c_\ell^{J} = \operatorname{GM}(\bmid_\ell)$ from the current weights. Both rules are algebraically equivalent to the rescaling $(\tau, \lambda) \mapsto (\tau / c_\ell^2, \lambda / c_\ell^2)$.
The diagnostic rules $R, V, M, K$ require the scale factors $S$, and $R, M$ also require the original protected basis $U_O$. In contrast, $N$, $E$ and $J$ choose their coordinates or layer scalars from the current weights alone, without $S$ or a reference checkpoint. This distinction applies to coordinate selection. To isolate intermediate scaling in the controlled reset experiment, we still supply every rule with the same targets $Z$ fixed on $O$ and the same analytically transported moments $C' = S^{-1} C S^{-1}$.
For the full preprocessing pipelines, we recompute WT103 background moments on each copy. Reset shares targets fitted on $O$, and Sequential reoptimizes targets in each round on the current checkpoint of each trajectory (Appendix~\ref{app:protocol-editors}). In the weak-damping check, we lower $\lambda$ from $10$ to $1$ for native editing on $O$ ($N$) and for all five rules on Cont-SQ ($R, V, M, N, E$). We keep $\tau = 0.02$, targets, moments and projectors fixed. To isolate $S/T/ST$, we apply the stored $L$ and $F$ factors $(T, S)$ only to layers 4--8, preserving the BF16 order of operations ($T$ then $S$ on $U$). Attention and all other layers remain unchanged.

\subsection{Working-Frame Parameterization and Editing Pipelines}
\label{app:protocol-editors}

\paragraph{Working-frame multipliers and first-layer scaling ratios.}
All measured channels in layers 4--8 of the three models are active ($\nn{d_i}_2 > 0$ and $\nn{u_i^\top \Gamma}_2 > 0$ in~\eqref{eq:swiglu}). For each representation $X \in \{O, L, F\}$ and edited layer $\ell \in \{4, \dots, 8\}$, we compute the multipliers $B$ once in FP64 from the local pre-edit BF16 weights and current $\gamma$. This requires neither the historical scales $(S, T)$ nor a reference checkpoint. Mid-Balance uses $\bmid_{\ell i} = \sqrt{\nn{d_{\ell i}}_2 / \nn{u_{\ell i}}_2}$ and Gain-Folded uses $\bgf_{\ell i}$ from~\eqref{eq:gain-folded}. Layer-Scaled uses $\bls_{\ell i} = a_{\ell, X} \bmid_{\ell i}$, where the scalar for layer $\ell$ is $a_{\ell, X}$ from~\eqref{eq:layer-scaled}.
We use the same multiplier construction under both editing protocols. For the full preprocessing pipelines, we recompute WT103 moments on each copy. Reset shares targets $Z$ fitted on $O$ across copies and frames. Sequential fits new targets in each round on the current checkpoint of each trajectory. The solver changes coordinates internally ($D^* = D B^{-1}$, $K^* = B K$, $C^* = B C B$) and maps the update back as $\Delta D = \Delta D^* B$. Only the physical BF16 weights $D$ change. The model architecture stays fixed.
Consider a single hard-projection layer over $\mathbb{R}$ with empty history and matched physical inputs before writeback. On representation $X$ at layer $\ell$, replacing $E_X$ with $H_X$ has the same effect as dividing $(\tau, \lambda)$ by $a_{\ell, X}^2$. The equivalence holds for both the local linear response and the resulting physical writeback (Appendix~\ref{app:proof-inertia}). The derivation does not cover sequential editing with accumulated keys, refitted targets and soft attenuation after the solve.
We evaluate the linear response under Reset at layer~4 ($\ell = 4$) and write $a_X := a_{4, X}$. Two different factors enter this analysis. Changing frames within a copy ($E_X \to H_X$) introduces a factor of $a_X^{-2}$. Predicting the response on one copy from another ($E_O \to E_X$, $X \in \{L, F\}$) instead uses the pre-edit ratio $r := (a_X / a_O)^2$ in~\eqref{eq:cross-forecast}.

\paragraph{Protocol controls and numerical reproducibility.}
We fix the request order by the SHA-256 hash for Group~1 and by seed \texttt{12232027} for Groups~2--3. All forward passes and edits use \texttt{eval} mode with dropout disabled. We keep corpus packing fixed, generate prefixes greedily without sampling and initialize Adam at $\delta = 0$ for target optimization. We restore the exact pre-edit BF16 snapshot for each representation and frame.
Under Sequential, each trajectory starts a round by refitting the targets on its current checkpoint (Table~\ref{tab:main_tools}). Under Reset, all copies use the targets fitted on $O$. Even with identical numerical settings, hardware and the order of reductions in BF16/FP32/FP64 kernels can affect the last bits. We therefore read the same stored targets $Z$ in every Reset run.
\paragraph{Reset hard-projection engine (adapted AlphaEdit).}
We run the same five-layer hard-projection adaptation of AlphaEdit \citep{fang2025alphaedit} on all three models in Groups~1--3 (Table~\ref{tab:protocol-hparams}). After each batch of 64 requests we restore the exact pre-edit BF16 snapshot and retain no edit cache. For each representation we estimate WT103 moments from $25$ batches of $16 \times 512$ tokens ($400 \times 512 = 204{,}800$ tokens in total). We use BF16 forward passes with TF32 disabled, compute outer products on the GPU in FP32 and accumulate them in FP64. We apply \texttt{eigh} to the symmetric matrix in FP64 and keep only directions with eigenvalues strictly below $\tau = 0.02$. Rule $H$ reuses the eigendecomposition from $E$ with cutoff $0.02 / a_{\ell, X}^2$.
We use two fixed groups of context templates per model, distinct from the three CounterFact cohorts (Groups~1--3). The first contains only the literal prompt. For the second, we use the unedited model $O$ to generate five 9-token continuations by greedy decoding from ``\texttt{The}'', ``\texttt{Therefore}'', ``\texttt{Because}'', ``\texttt{I}'' and ``\texttt{You}''. We average key columns within each group, then give the groups equal weight. The literal prompt thus receives weight $1/2$ and each generated prefix $1/10$. A uniform average over templates would give each weight $1/6$.
For each model and batch we optimize targets $Z$ once on unedited $O$ at layer~8 (\texttt{subject\_last}) in chunks of 4. We store the targets in FP64 and share them across $O, L, F$ and all frames within that batch, never across models. We initialize Adam at $\delta = 0$ for $z = h_8 + \delta$. The loss is the sum of the mean negative log likelihood of the new target tokens across context prompts, $\texttt{kl\_factor} \cdot \mathrm{KL}(p_{\text{perturbed}} \,\|\, p_{\text{init}})$ at \texttt{subject\_last} of ``\texttt{\{\} is a}'' and $\texttt{v\_weight\_decay} \cdot \nn{\delta}_2 / \nn{h_8}_2^2$. We clamp $\nn{\delta}_2 / \nn{h_8}_2$ after every step. Optimization stops when the loss falls below $0.05$ or after 25 loss evaluations, allowing at most 24 Adam updates.
At each layer $\ell = 4, \dots, 8$, the solver recomputes the keys and current layer-8 activations. It divides the remaining residual by $8 - \ell + 1$, solves the projected ridge problem and computes $D + \Delta D$ in FP64, then casts the sum to BF16 once. We process prefixes in batches of 128. For Qwen2.5-7B in Groups~1--2, we reused the scores on $O$ for $N$ and $E$ and reconstructed layer-4 diagnostics from the archived solver inputs. Our records for those runs contain all request scores but lack the low-rank factors needed to compute 40 angles between updates on different representations.

\paragraph{Sequential soft-projection engine (SPHERE AlphaEdit path).}
For Sequential we use the AlphaEdit implementation in \texttt{PlusLabNLP/SPHERE} (\texttt{0c28c000a148}, \citealp{liu2026sphere}). We accumulate updates over the five batches of 64 requests in Group~1 and reevaluate all 320 requests after round~5 (Table~\ref{tab:protocol-hparams}). The repository provides a matching configuration for Qwen2.5-7B. For Qwen2.5-1.5B we adapt its 7B configuration to the smaller model, and for Llama-3.1-8B we adapt the \texttt{Llama3-8B} configuration to the newer model version.
On Qwen2.5-7B we reused eleven archived trajectories ($N, E, G$ on $O, L, F$ and the $N, E$ order swap on $F$). For the three additional $H$ runs we verified the input and projector fingerprints. All sequential runs use the same templates across representations and frames. Two of the five generated prefixes differ from those used in the Qwen2.5-7B reset runs.
Before round~1 we compute the multipliers $B$, WT103 moments and hard projectors for each representation and hold them fixed for all five batches. We estimate the moments from $50$ batches of $8 \times 512$ tokens, using the same $400 \times 512 = 204{,}800$ tokens of WT103 as before. The first 8 blocks (\texttt{block[0..7]}, $4{,}096$ tokens) also serve to calibrate the tools. We compute and accumulate outer products in FP64. We construct the hard projectors with the upstream full-matrix SVD in FP32 at cutoff $0.02$.
We apply each of the 180 projectors ($3 \times 3 \times 4 \times 5$) to four probe vectors. Relative to an FP64 reconstruction from the retained columns, the largest relative error in the projected vector is $4.209 \times 10^{-6}$. The maximum symmetry and idempotence residuals are $2.633 \times 10^{-7}$ and $0.005675$. We normalize each quantity by the probe norm. The maxima describe the four probes and do not bound the full matrix norms.

In round $t$, SPHERE refits targets $Z$ on each method's current checkpoint. Its limit of 25 iterations allows fewer than 25 parameter updates. The wrapped rules compute $K^* = B K$ in FP64 and cast the result to FP32, both for the solve and for the fresh keys extracted after writeback. We store the history matrix in FP32.
The FP32 solver computes the hard-projected ridge update $\Delta D^*_{\mathrm{hard}}$ ($\lambda = 10$) using the history $\sum_{s < t} K_s^{*} (K_s^{*})^\top$ accumulated from the working keys recomputed after each writeback ($K_s^{*} = B K_s$). SPHERE then applies soft directional attenuation ($\alpha = \beta = 0.5$, \citealp{liu2026sphere}). It rescales each row $j$ of the pre-update matrix $D^* \in \mathbb{R}^{d_{\mathrm{model}} \times p}$ as $\widehat{D}^*_{j,:} = D^*_{j,:} / (\nn{D^*_{j,:}}_2 + 10^{-8})$. In exact arithmetic the stabilizer $+10^{-8}$ keeps the row norm strictly below one. FP32 rounding can remove this strict inequality.
We eigendecompose the normalized input second moment $\frac{1}{d_{\mathrm{model}}}(\widehat{D}^*)^\top \widehat{D}^* \in \mathbb{R}^{p \times p}$, ordering the eigenvalues as $\nu_1 \ge \cdots \ge \nu_p \ge 0$ with orthonormal eigenvectors $v_1, \dots, v_p$. Over $\mathbb{R}$, division by $d_{\mathrm{model}}$ preserves the eigenspaces and the cumulative energy ratios. Repeated eigenvalues still admit several choices of eigenvectors.
We choose the smallest $r$ for which the cumulative energy ratio strictly exceeds $\beta$ ($\sum_{m=1}^{r} \nu_m / \sum_{m=1}^{p} \nu_m > \beta$) and form $Q_{\mathrm{sp}} = [v_1, \dots, v_r] \in \mathbb{R}^{p \times r}$. Subtracting $\alpha$ times the projection onto $\operatorname{range}(Q_{\mathrm{sp}})$ gives
\begin{equation}
  \Delta D^*_{\mathrm{soft}}
  = \Delta D^*_{\mathrm{hard}}\bigl(\Id_p - \alpha Q_{\mathrm{sp}} Q_{\mathrm{sp}}^\top\bigr)
  = \Delta D^*_{\mathrm{hard}} - \alpha\, \Delta D^*_{\mathrm{hard}} Q_{\mathrm{sp}} Q_{\mathrm{sp}}^\top.
  \label{eq:protocol-sphere-soft}
\end{equation}
We apply no further hard projection after~\eqref{eq:protocol-sphere-soft}. Since $\Id_p - \alpha Q_{\mathrm{sp}} Q_{\mathrm{sp}}^\top$ need not commute with the hard null-space projector, $\Delta D^*_{\mathrm{soft}}$ can leave the writable subspace. At writeback we promote the FP32 update $\Delta D^*_{\mathrm{soft}}$ to FP64, multiply it on the right by the FP64 matrix $B$ and add it to the physical weight $D$, all in FP64. We cast the sum $D + \Delta D^*_{\mathrm{soft}} B$ to BF16 once, without rounding the increment to BF16 before addition. We then recompute the physical keys and update the history matrix in working coordinates. We compare the two batch orders (\texttt{5-1-2-3-4} vs.\ \texttt{1-2-3-4-5}) only on $F$ for $N$ and $E$. Both orders start with the same projector and an empty history.

\begin{table}[t]
\centering
\caption{Hyperparameters and provenance distinguishing the Reset (adapted five-layer AlphaEdit hard-projection code) and Sequential (upstream SPHERE repository AlphaEdit soft-projection path) pipelines. Both fixed-configuration protocols edit layers 4--8 targeting layer~8 (\texttt{subject\_last}), with final-layer loss (\texttt{v\_loss\_layer}), \texttt{kl\_factor} $= 0.0625$, $\tau = 0.02$, default $\lambda = 10$ (plus $\lambda = 1$ on the original-$O$ native baseline $N$ and Cont-SQ arms $R, V, M, N, E$), and a 25-iteration target-loop cap (Reset runs $\le 25$ loss evaluations and $\le 24$ Adam updates, whereas Sequential does not guarantee 25 updates). Both moment pipelines aggregate the same $400 \times 512 = 204{,}800$-token WT103 background ($25$ batches of $16 \times 512$ under Reset and $50$ batches of $8 \times 512$ under Sequential), whose first 8 blocks (\texttt{block[0..7]}, $4{,}096$ tokens) also serve as the tool-calibration slice for $L$ and $F$ (the synthetic controls use 24 RACE passages, while $L_S,F_S$ use the actual tool scales). In Sequential, the wrapped rules scale keys in FP64 and cast them to FP32 for the solve and history update. At writeback they compute $D + \Delta D^*_{\mathrm{soft}} B$ in FP64 and cast the sum to BF16.}
\label{tab:protocol-hparams}
\vspace{4pt}
\small
\setlength{\tabcolsep}{3.5pt}
\begin{tabular}{@{}llll@{}}
\toprule
Setting & Reset (all 3 models) & Seq.\ (Qwen2.5 7B/1.5B) & Seq.\ (Llama-3.1-8B) \\
\midrule
Implementation      & Adapted AlphaEdit (hard) & SPHERE (\texttt{0c28c000}) & SPHERE (\texttt{0c28c000}) \\
Config provenance   & Shared 5-layer code      & 7B upstream; 1.5B adapt. & Adapt.\ (\texttt{Llama3-8B}) \\
Cohorts / requests  & Grp.\ 1--3 ($15{\times}64{=}960$) & Grp.\ 1 ($5{\times}64{=}320$) & Grp.\ 1 ($5{\times}64{=}320$) \\
Loss layer          & 27 (Qwen), 31 (Llama)    & 27 & 31 \\
Target vector $Z$   & Locked on unedited $O$   & Re-optimized each round & Re-optimized each round \\
Target chunk / stop & Chunk 4; $\le 25$ evals ($<0.05$) & Upstream loop (cap 25) & Upstream loop (cap 25) \\
Target LR / decay   & 0.1 / 0.5                & 0.5 / 0.001             & 0.1 / 0.5 \\
Norm clamp          & 0.75                     & 4                       & 0.75 \\
Soft attenuation    & None                     & Post-solve ($\alpha{=}\beta{=}0.5$) & Post-solve ($\alpha{=}\beta{=}0.5$) \\
WT103 moments       & $25{\times}(16{\times}512)$, FP32$\to$FP64 & $50{\times}(8{\times}512)$, FP64 mul/acc & $50{\times}(8{\times}512)$, FP64 mul/acc \\
Projector / solve   & FP64 \texttt{eigh} ($<0.02$), FP64 & FP32 SVD ($0.02$), FP32 & FP32 SVD ($0.02$), FP32 \\
History / frame     & Reset to BF16 snapshot   & Frozen frame; $K^*$ cache & Frozen frame; $K^*$ cache \\
\bottomrule
\end{tabular}
\end{table}

Our corpora, editing schedules and generation metrics differ from those of the original AlphaEdit and SPHERE benchmarks. Within our study, switching from Reset to Sequential changes the hyperparameters for fitting targets, whether the editor reuses targets, whether it applies soft attenuation and the number of requests. Differences between the two protocols therefore reflect these choices together with the effect of editing history.

\section{Controlled Intermediate-Channel Interventions and Scalar Baselines}
\label{app:controlled}

To isolate intermediate-channel rescaling ($S$) in Section~\ref{sec:coupling-exp}, we apply $S$ only through $(D, U) \mapsto (DS, S^{-1}U)$ and only at the edited layers $\ell \in \{4, \dots, 8\}$. For each model we use the 640 CounterFact requests in Groups~1--2 and reset after each of ten batches of 64. Appendix~\ref{app:protocol-controlled} describes calibration and analytic transport of the moments. We report the local $S/T/ST$ tests in Appendix~\ref{app:local-st} and the earlier four-editor comparison in Appendix~\ref{app:legacy} separately.
We compute the working coordinates and layer scalars in FP64 from the stored BF16 weights or the known scales $S$. Four diagnostics use $S$ (\emph{Both-Restored} $R$, \emph{Subspace-Shift} $V$, \emph{Cost-Shift} $M$ and \emph{Oracle-Layer} $K$). Three rules use only the current weights (\emph{Native} $N$, \emph{Mid-Balance} $E$ and \emph{Blind-Layer} $J$). We distinguish these editing rules from the two preprocessing tools, LMDeploy-SQ ($L$) and MIT-AWQ ($F$).

\begin{table}[htbp]
\caption{Controlled $S$-only scaling on layers 4--8 (640 reset requests/model, $\tau{=}0.02$, $\lambda{=}10$, separate from real tools). The top panel reports losses ($\downarrow$) inside native $O$ passes ($\mathrm{ON}{=}|O_N|$) for restored ($R$), subspace ($V$), cost ($M$), both/Native ($N$), and Mid-Balance ($E$), along with $M{-}V$, $I{=}L_N{-}L_V{-}L_M{+}L_R$, and the layer-4 unfitted ratio $\nn{Y{-}\Delta D' K'}_F/\nn{Y}_F$. The bottom panel reports OCA ($O\cap C\cap A$) joint passes ($\uparrow$) for $N, E, K, J$, where $R, V, M, K$ use known $S$ and $E, J$ rules use current weights.}
\label{tab:controlled}
\begin{center}
\small
\setlength{\tabcolsep}{4.8pt}
\begin{tabular}{@{}llrrrrrrrrrrr@{}}
\toprule
 & & & \multicolumn{5}{c}{Edits lost from orig.\ native ON ($\downarrow$)} & \multicolumn{2}{c}{2$\times$2 contrast} & \multicolumn{3}{c}{Unfitted ratio} \\
\cmidrule(lr){4-8}\cmidrule(lr){9-10}\cmidrule(lr){11-13}
 & & Denom. & Restored & Sub. & Cost & Both & Bal. & Cost$-$Sub. & Inter. & Sub. & Cost & Both \\
Model & Scaling & ON & $R$ & $V$ & $M$ & $N$ & $E$ & $M{-}V$ & $I$ & $V$ & $M$ & $N$ \\
\midrule
\multirow{3}{*}{Qwen2.5-1.5B}
 & Cont-SQ  & 384 & 2 & 13 &  79 &  19 & 3 &  $+66$ & $-71$ & 0.025 & 0.470 & 0.292 \\
 & Pow2-SQ  & 384 & 0 & 13 &  76 &  18 & 1 &  $+63$ & $-71$ & 0.025 & 0.461 & 0.276 \\
 & Ctrl-AWQ & 384 & 3 &  2 &   2 &   3 & 1 &   $0$  &  $+2$ & 0.059 & 0.054 & 0.057 \\
\midrule
\multirow{3}{*}{Qwen2.5-7B}
 & Cont-SQ  & 438 & 0 &  4 &  32 &  13 & 0 &  $+28$ & $-23$ & 0.062 & 0.431 & 0.372 \\
 & Pow2-SQ  & 438 & 0 &  7 &  31 &  10 & 0 &  $+24$ & $-28$ & 0.062 & 0.426 & 0.364 \\
 & Ctrl-AWQ & 438 & 1 &  3 &   2 &   3 & 1 &  $-1$  &  $-1$ & 0.083 & 0.083 & 0.083 \\
\midrule
\multirow{3}{*}{Llama-3.1-8B}
 & Cont-SQ  & 286 & 1 &  4 & 199 & 194 & 1 & $+195$ &  $-8$ & 0.513 & 0.805 & 0.801 \\
 & Pow2-SQ  & 286 & 0 &  4 & 194 & 187 & 1 & $+190$ & $-11$ & 0.514 & 0.807 & 0.803 \\
 & Ctrl-AWQ & 286 & 1 &  2 &   8 &   6 & 1 &   $+6$ &  $-3$ & 0.515 & 0.522 & 0.521 \\
\midrule
\multicolumn{13}{@{}l}{\textit{Controlled OCA ($O\cap C\cap A$) joint success ($\uparrow$, $\lambda{=}10$, 640 requests; Native / Mid-Balance / Oracle-Layer / Blind-Layer):}} \\
\multicolumn{13}{@{}l}{\quad Qwen2.5-1.5B: 364 / \textbf{383} / 376 / 375 \qquad Qwen2.5-7B: 424 / \textbf{439} / 431 / 433 \qquad Llama-3.1-8B: 91 / \textbf{285} / 278 / 277} \\
\bottomrule
\end{tabular}
\end{center}
\end{table}

\subsection{Scale Anatomy: Controlled $S$-Only vs.\ Real Pre-Quantization Tools}

Table~\ref{tab:app-scale-anatomy} compares intermediate-channel scales in layers 4--8 for the controlled experiments ($C, D, A$) and the full pipelines ($L, F$). Two features stand out.

\begin{table}[htbp]
\centering
\caption{Intermediate-channel scaling $S$ on layers 4--8 for controlled $S$-only checkpoints ($C, D, A$) and full tools ($L, F$). Dispersion is the pooled RMS of layer-centered $\log_2 S$ in octaves, and pooled $\mathrm{GM}(S^2)$ serves only as an unprojected scale diagnostic. Unlike $C, D, A$, tools $L$ and $F$ also apply upstream $T$ and attention $Q$ across all layers (Appendix~\ref{app:protocol-tools}).}
\label{tab:app-scale-anatomy}
\vspace{4pt}
\footnotesize
\setlength{\tabcolsep}{4.2pt}
\begin{tabular}{@{}llcccc@{}}
\toprule
Model & Cond. & Layer GMs of $S$ & Pooled & $\mathrm{RMS}(\log_2 S)$ & Pooled \\
      &       & (L4 / L5 / L6 / L7 / L8) & GM($S$) & (octaves) & GM($S^2$) \\
\midrule
\multirow{5}{*}{Qwen2.5-1.5B}
 & $C$ (Cont-SQ)  & 5.010 / 4.406 / 4.577 / 4.441 / 4.417 & 4.564 & 0.565 & 20.835 \\
 & $D$ (Pow2-SQ)  & 4.977 / 4.398 / 4.530 / 4.385 / 4.338 & 4.520 & 0.646 & 20.428 \\
 & $A$ (Ctrl-AWQ) & 1.000 / 1.000 / 1.000 / 1.000 / 1.000 & 1.000 & 0.195 &  1.000 \\
 & $L$ (LMDeploy) & 0.353 / 0.305 / 0.780 / 0.769 / 0.776 & 0.549 & 0.559 &  0.302 \\
 & $F$ (MIT-AWQ)  & 0.832 / 0.797 / 0.827 / 0.818 / 0.901 & 0.834 & 0.154 &  0.696 \\
\midrule
\multirow{5}{*}{Qwen2.5-7B}
 & $C$ (Cont-SQ)  & 4.043 / 3.614 / 5.207 / 5.483 / 5.825 & 4.755 & 0.592 & 22.607 \\
 & $D$ (Pow2-SQ)  & 4.169 / 3.777 / 5.201 / 5.487 / 5.866 & 4.833 & 0.673 & 23.355 \\
 & $A$ (Ctrl-AWQ) & 1.000 / 1.000 / 1.000 / 1.000 / 1.000 & 1.000 & 0.303 &  1.000 \\
 & $L$ (LMDeploy) & 0.242 / 0.457 / 0.592 / 0.536 / 0.573 & 0.458 & 0.568 &  0.210 \\
 & $F$ (MIT-AWQ)  & 0.651 / 0.800 / 0.875 / 0.810 / 0.711 & 0.765 & 0.267 &  0.586 \\
\midrule
\multirow{5}{*}{Llama-3.1-8B}
 & $C$ (Cont-SQ)  & 2.343 / 2.552 / 2.628 / 2.588 / 2.660 & 2.552 & 0.471 &  6.511 \\
 & $D$ (Pow2-SQ)  & 2.396 / 2.577 / 2.614 / 2.576 / 2.642 & 2.560 & 0.547 &  6.551 \\
 & $A$ (Ctrl-AWQ) & 1.000 / 1.000 / 1.000 / 1.000 / 1.000 & 1.000 & 0.183 &  1.000 \\
 & $L$ (LMDeploy) & 0.695 / 0.670 / 0.784 / 0.803 / 0.758 & 0.740 & 0.436 &  0.548 \\
 & $F$ (MIT-AWQ)  & 0.772 / 0.682 / 0.703 / 0.808 / 0.861 & 0.762 & 0.103 &  0.581 \\
\bottomrule
\end{tabular}
\end{table}

First, the pooled geometric mean of $S$ lies well above one under $C$ and $D$ ($\approx 2.55$--$4.83$). Under $L$ and $F$, even the individual layer means fall below one ($\approx 0.24$--$0.90$, pooled $\approx 0.46$--$0.83$). The averages mask variation across channels and imply neither $S \succeq \Id$ nor $S \preceq \Id$. Some channel scales fall below $1$ under $C$ (as low as $\approx 0.623$ on Llama-3.1-8B) and $D$ (exactly $0.5$ on Llama-3.1-8B). Others exceed $1$ under $L$ and $F$, reaching $11.5$ and $6.78125$ on Qwen2.5-7B under $L$ and $F$, respectively.
The pooled values $\mathrm{GM}(S)$ and $\mathrm{GM}(S^2)$ describe the overall scale before projection. Neither determines whether every column expands or the second moment decreases in the Loewner order. Second, $A$ normalizes the \emph{geometric} mean of each layer to $\approx 1.000$. FP32 arithmetic and clipping to $[1/16, 16]$ leave deviations of order $10^{-7}$ (Appendix~\ref{app:protocol-controlled}). Its scales also vary less ($\approx 0.18$--$0.30$ octaves) and depend on ratios of mean activations instead of ratios of peak activations to peak weights.
The scale families $C, D, A$ differ in both magnitude and dispersion. Neither statistic determines which edits survive. Even substantial variation within a layer can leave $PS^2P$ scalar on the writable subspace (Proposition~\ref{prop:ridge}). We also test $L$ and $F$ directly, since both tools rescale the MLP inputs ($T$) and attention ($Q$) throughout the network.

\subsection{Dyadic Rounding and Exact Round-Trip Control}

We compare continuous scaling $C$ with its channelwise rounding to powers of two, $D$ ($s_i^D = 2^{\operatorname{round}_{\mathrm{even}}(\log_2 s_i^C)}$), to test how rounding the scales and rounding the BF16 mantissas affect native editing failures. For the multipliers tested on $D$, scaling changes only the BF16 exponents and leaves the mantissas intact. We observe $0$ pre-edit flips on $D$ across all 640 requests, compared with $1$--$11$ on $C$ and $2$--$7$ on $A$.
Under oracle \emph{Both-Restored} ($R$) on $D$, all $5{,}120/5{,}120$ candidate log-probability scores ($640 \times 8$) per model match \emph{Original/Native} with $0.0$ maximum drift. All $50/50$ layer writebacks per model (ten batches $\times$ five layers) match as well, verified by inverse-unscaled SHA-256 weight digests on Qwen2.5-7B and Llama-3.1-8B and by archived inverse-equality flags recorded during the run on Qwen2.5-1.5B.
This round trip checks the solver implementation under scales we can invert exactly using the known factors $S$. With the non-dyadic scales $C$ and $A$, the numbers of edits from $O_N$ lost under $R$ range from $0$ to $2$ and from $1$ to $3$, respectively (Tables~\ref{tab:app-rounding} and~\ref{tab:app-failure-sites}).

\begin{table}[htbp]
\centering
\caption{Paired comparison of continuous $C$ and dyadic $D$ at $\lambda = 10$ (Groups~1--2, 640 requests/model). Loss counts condition on fixed original native successes $O_N$ ($384, 438, 286$). The final column counts requests out of 640 (not probe evaluations) on which at least one of the four probe decisions differs between $C$ and $D$.}
\label{tab:app-rounding}
\vspace{4pt}
\footnotesize
\setlength{\tabcolsep}{4.8pt}
\begin{tabular}{@{}llccccc@{}}
\toprule
Model ($O_N$) & Method & Lost on $C$ & Lost on $D$ & Shared lost & $C$-only / $D$-only & Diff.\ reqs (/640) \\
\midrule
\multirow{3}{*}{Qwen2.5-1.5B (384)}
 & $N$ (Native)        &  19 &  18 &  17 & 2 / 1 & 14 \\
 & $E$ (Mid-Balance)   &   3 &   1 &   1 & 2 / 0 &  9 \\
 & $R$ (Both-Restored) &   2 &   0 &   0 & 2 / 0 &  2 \\
\midrule
\multirow{3}{*}{Qwen2.5-7B (438)}
 & $N$ (Native)        &  13 &  10 &   9 & 4 / 1 &  8 \\
 & $E$ (Mid-Balance)   &   0 &   0 &   0 & 0 / 0 &  5 \\
 & $R$ (Both-Restored) &   0 &   0 &   0 & 0 / 0 &  3 \\
\midrule
\multirow{3}{*}{Llama-3.1-8B (286)}
 & $N$ (Native)        & 194 & 187 & 187 & 7 / 0 & 22 \\
 & $E$ (Mid-Balance)   &   1 &   1 &   1 & 0 / 0 &  7 \\
 & $R$ (Both-Restored) &   1 &   0 &   0 & 1 / 0 &  6 \\
\bottomrule
\end{tabular}
\end{table}

Native editing loses nearly the same requests under $C$ and $D$ (Table~\ref{tab:app-rounding}). In model order, the numbers lost under both scalings are $17$, $9$ and $187$, compared with separate counts of $19/18$, $13/10$ and $194/187$. Failures thus occur even without rounding the scales to powers of two. For the few failures specific to $C$ or $D$, we cannot separate the effect of the scale change from that of BF16 rounding. Using only current weights, \emph{Mid-Balance} ($E$) limits losses from $O_N$ to at most $3$ under $C$ and $1$ under $D$ across all three models (Table~\ref{tab:app-rounding}).
The pattern persists when we change the reference set. Among the edits that $E$ makes successfully on the original model, $O_E$ ($386, 440, 287$ requests), $E$ loses at most $3$ under any of $C, D, A$ and exactly $0$ under $D$ on each model. Restricting the comparison to the requests both methods originally passed, $O_N \cap O_E$ ($383, 438, 285$ requests), $E$ loses at most $2$ in any condition. Under $C/D$, native editing loses $19/18$ on Qwen2.5-1.5B, $13/10$ on Qwen2.5-7B and $194/187$ on Llama-3.1-8B. Under $A$ it loses $2$--$5$.

\subsection{Subspace--Cost Coupling, Damping Scope, and Failure Sites}

Proposition~\ref{prop:ridge} gives two conditions for equivariance under $S$ alone, $\mathcal{V}' = S\mathcal{V}$ and $\lambda' P S^2 P = \lambda P$. We isolate the subspace change by restoring the penalty ($V$) and the penalty change by restoring the subspace ($M$). On Qwen2.5-7B we initially expected the subspace change to cause more losses ($L_V > L_M$). In the $2 \times 2$ experiment on three models at $\lambda \in \{10, 1\}$, the ordering depended on damping.
Of the three synthetic controls, we tested only Cont-SQ ($C$) at weak damping ($\lambda=1$). We reran the native editor on the original at the same damping to obtain $O_N(1)$. Comparing the two levels reveals changes in ordering but does not locate the transition. Appendix~\ref{app:scale-arms} reports a separate comparison at both levels for $L_S,F_S$.

\begin{figure}[htbp]
\centering
\input{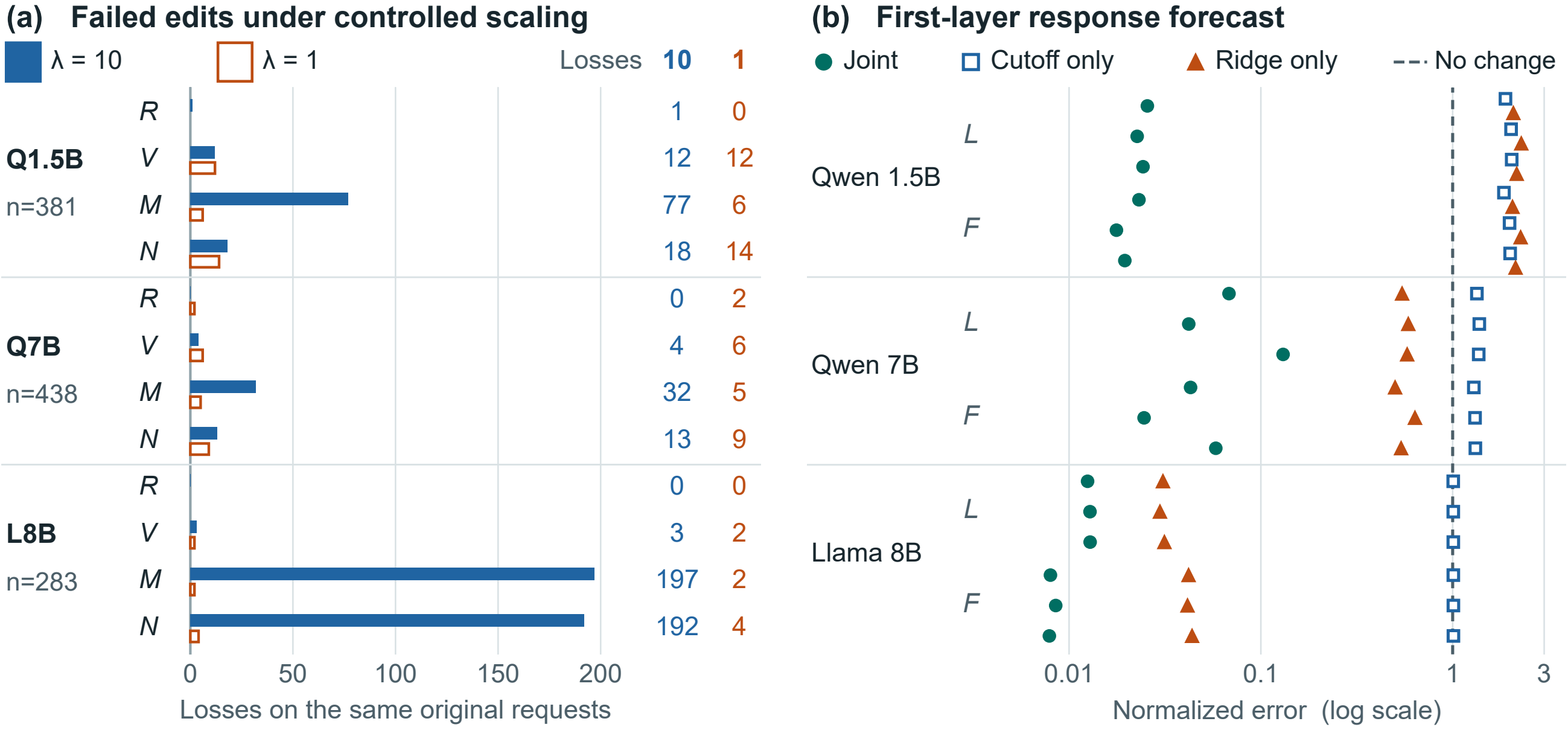}
\caption{\textbf{Decisions after editing and predictions before writeback.} (a) Under the continuous control $\mathrm C$, each model is evaluated on original passes shared by both damping levels. $N$ is native, $M$ restores the space, $V$ restores the penalty, and $R$ restores both. Counts beside the bars give losses at $\lambda=10$ and $1$. (b) Normalized response error of the three forecasts of $A_{E_X}$ on full copies. Each model--tool row shows one value for each of the three request groups, offset vertically for legibility. The dashed line marks the error of predicting no change, and the joint forecast achieves the lowest error in all 18 comparisons.}
\label{fig:mechanism}
\end{figure}

\paragraph{Cross-damping shared starts vs.\ regime-specific native starts.}
Lowering $\lambda$ from $10$ to $1$ changes which edits succeed on the original model. The number of native successes changes little on the two Qwen2.5 models ($384 \to 382$, $438 \to 441$) but rises sharply on Llama-3.1-8B ($286 \to 356$). To compare damping levels on the same requests, we use the \emph{shared} set $O_N(10) \cap O_N(1)$ ($n = 381, 438, 283$, Table~\ref{tab:app-damping-shared} and Figure~\ref{fig:mechanism}a). To measure losses among all native successes at a given damping level, we use the \emph{level-specific} set $O_N(\lambda)$. Table~\ref{tab:controlled} reports the results at $\lambda = 10$ and Table~\ref{tab:app-failure-sites} covers both $\lambda = 10$ and $\lambda = 1$.
We report two net differences in loss counts, $M - V = L_M - L_V$ and $M - N = L_M - L_N$. The interaction between subspace and penalty changes is $I = L_N - L_V - L_M + L_R$. For $M \to N$ we also count individual edits saved and newly lost, in that order, so $M - N = \text{saved} - \text{dropped}$.

\begin{table}[htbp]
\centering
\caption{Cross-damping comparison on Cont-SQ ($C$) over the fixed shared original-success set $O_N(10) \cap O_N(1)$, distinct from the regime-specific native-start counts $O_N(\lambda)$ in Table~\ref{tab:controlled} and Table~\ref{tab:app-failure-sites}. Columns report shared-set loss counts, net differences $M{-}V$ and $M{-}N$, interaction $I = L_N - L_V - L_M + L_R$, and request-level $M{\to}N$ transitions (saved / dropped). Arms $R, V, M$ use known $S$, and among the synthetic controls only $C$ was run at $\lambda=1$ (without $O_E$).}
\label{tab:app-damping-shared}
\vspace{4pt}
\footnotesize
\setlength{\tabcolsep}{4.0pt}
\begin{tabular}{@{}llcccccc@{}}
\toprule
Model & Scope (shared $n$) & $\lambda$ & Lost: $R\,/\,V\,/\,M\,/\,N\,/\,E$ & $M{-}V$ & $M{-}N$ & $I$ & $M{\to}N$ (saved / dropped) \\
\midrule
\multirow{6}{*}{Qwen2.5-1.5B}
 & Pooled (381)   & 10 & 1 / 12 / 77 / 18 / 2 & $+65$ & $+59$ & $-70$ & 69 / 10 \\
 & Pooled (381)   &  1 & 0 / 12 /  6 / 14 / 2 &  $-6$ &  $-8$ &  $-4$ &  3 / 11 \\
 & Group 1 (193)  & 10 & 0 /  9 / 40 / 10 / 2 & $+31$ & $+30$ & $-39$ & 36 /  6 \\
 & Group 1 (193)  &  1 & 0 /  9 /  1 /  8 / 2 &  $-8$ &  $-7$ &  $-2$ &  0 /  7 \\
 & Group 2 (188)  & 10 & 1 /  3 / 37 /  8 / 0 & $+34$ & $+29$ & $-31$ & 33 /  4 \\
 & Group 2 (188)  &  1 & 0 /  3 /  5 /  6 / 0 &  $+2$ &  $-1$ &  $-2$ &  3 /  4 \\
\midrule
\multirow{6}{*}{Qwen2.5-7B}
 & Pooled (438)   & 10 & 0 /  4 / 32 / 13 / 0 & $+28$ & $+19$ & $-23$ & 23 /  4 \\
 & Pooled (438)   &  1 & 2 /  6 /  5 /  9 / 0 &  $-1$ &  $-4$ &   $0$ &  2 /  6 \\
 & Group 1 (216)  & 10 & 0 /  2 / 10 /  5 / 0 &  $+8$ &  $+5$ &  $-7$ &  7 /  2 \\
 & Group 1 (216)  &  1 & 1 /  4 /  1 /  4 / 0 &  $-3$ &  $-3$ &   $0$ &  0 /  3 \\
 & Group 2 (222)  & 10 & 0 /  2 / 22 /  8 / 0 & $+20$ & $+14$ & $-16$ & 16 /  2 \\
 & Group 2 (222)  &  1 & 1 /  2 /  4 /  5 / 0 &  $+2$ &  $-1$ &   $0$ &  2 /  3 \\
\midrule
\multirow{6}{*}{Llama-3.1-8B}
 & Pooled (283)   & 10 & 0 /  3 / 197 / 192 / 0 & $+194$ &  $+5$ &  $-8$ &  5 /  0 \\
 & Pooled (283)   &  1 & 0 /  2 /   2 /   4 / 0 &    $0$ &  $-2$ &   $0$ &  0 /  2 \\
 & Group 1 (152)  & 10 & 0 /  0 /  97 /  96 / 0 &  $+97$ &  $+1$ &  $-1$ &  1 /  0 \\
 & Group 1 (152)  &  1 & 0 /  1 /   1 /   3 / 0 &    $0$ &  $-2$ &  $+1$ &  0 /  2 \\
 & Group 2 (131)  & 10 & 0 /  3 / 100 /  96 / 0 &  $+97$ &  $+4$ &  $-7$ &  4 /  0 \\
 & Group 2 (131)  &  1 & 0 /  1 /   1 /   1 / 0 &    $0$ &   $0$ &  $-1$ &  0 /  0 \\
\bottomrule
\end{tabular}
\end{table}

On the shared set ($n = 381, 438, 283$) at $\lambda = 10$, $M - V$ is positive in both cohorts on all three models (pooled values $+65, +28, +194$). Allowing the subspace to change with the scales ($M \to N$) recovers a net $M - N = +59, +19, +5$ edits. The corresponding interactions are $I = -70, -23, -8$. The change in subspace offsets much more of the penalty effect on Qwen2.5 than on Llama-3.1-8B (Table~\ref{tab:app-damping-shared}).
One feature of Llama-3.1-8B is consistent with this weaker effect. The background spectrum protects only $22$ of the $14{,}336$ dimensions in layer~4 and $22$--$66$ dimensions per layer across layers 4--8 (Appendix~\ref{app:angles}). These dimensions span an eigenspace. They need not correspond to individual channels, and their number alone does not determine accuracy. At $\lambda = 1$, losses under $M$ on the shared set fall to $2$--$6$. The pooled differences $M - V$ become $-6, -1, 0$, and $M \to N$ now produces a net loss on all three models.
At $\lambda = 1$, a small negative interaction persists. On the shared set, Qwen2.5-1.5B gives $I = -4$. On $O_N(1)$, the values across the three models are $I = -3, -1, -4$. For each Qwen model, the sign of $M - V$ varies between cohorts (Table~\ref{tab:app-damping-shared}). Using the native success set $O_N(\lambda)$ at each damping level, we find $M - V = +66, +28, +195$ at $\lambda = 10$ (positive in $10/10$ batches per model, Table~\ref{tab:controlled}) and $-7, 0, +29$ at $\lambda = 1$ (Table~\ref{tab:app-failure-sites}). The additional requests that enter $O_N$ as it expands from $286$ to $356$ account for the entire $+29$ difference on Llama. Among the 283 shared requests, $M - V = 0$ in both cohorts.

\paragraph{Failure-site asymmetry.}
For each damping level, Table~\ref{tab:app-failure-sites} groups losses from $O_N(\lambda)$ by which checks fail. An edit can fail only on the target or its paraphrase (\emph{w}), only on the neighborhood prompts (\emph{n}), or on both types of prompt (\emph{b}). At $\lambda = 10$, the failure patterns for $V$ and $M$ are almost disjoint under both $C$ and $D$. All losses under $V$ involve only neighborhood prompts. Most losses under $M$ involve only the target or its paraphrase.
Switching from $M$ to $N$ sharply reduces write-only failures on Qwen ($75 \to 6$ on 1.5B and $28 \to 5$ on 7B under $C$), with a smaller increase in neighborhood-only failures. Equal counts in two conditions need not refer to the same requests. On Llama, almost all losses still involve only the write. At $\lambda = 1$, the remaining native losses on Qwen all involve only neighborhood prompts, while write-only failures still dominate on Llama's expanded set $O_N(1)$.

\begin{table}[htbp]
\centering
\caption{Failure-site decomposition of lost requests inside each regime's native original-success set $O_N(\lambda)$ ($C, D, A$ at $\lambda = 10$, plus $C$ at $\lambda = 1$). Each triplet reports write-only / neighborhood-only / both-failed counts, where $\lambda = 10$ sums match Table~\ref{tab:controlled} and $\lambda = 1$ rows condition on $O_N(1)$ without appearing in Table~\ref{tab:controlled}. The last two columns report request-level $M{\to}N$ and $N{\to}E$ transitions (saved / newly dropped) inside $O_N(\lambda)$.}
\label{tab:app-failure-sites}
\vspace{4pt}
\footnotesize
\setlength{\tabcolsep}{3.6pt}
\begin{tabular}{@{}llccccccc@{}}
\toprule
Model & Cond.\ ($\lambda$) & $O_N$ & $R$ (w/n/b) & $V$ (w/n/b) & $M$ (w/n/b) & $N$ (w/n/b) & $M{\to}N$ & $N{\to}E$ \\
\midrule
\multirow{4}{*}{Qwen2.5-1.5B}
 & $C$ (10) & 384 & 0 / 2 / 0 & 0 / 13 / 0 &  75 / 4 / 0 &   6 / 13 / 0 & 70 / 10 &  18 / 2 \\
 & $D$ (10) & 384 & 0 / 0 / 0 & 0 / 13 / 0 &  73 / 3 / 0 &   4 / 14 / 0 & 70 / 12 &  18 / 1 \\
 & $A$ (10) & 384 & 0 / 3 / 0 & 0 /  2 / 0 &   0 / 2 / 0 &   0 /  3 / 0 &  1 /  2 &   2 / 0 \\
 & $C$ (1)  & 382 & 0 / 1 / 0 & 0 / 13 / 0 &   3 / 3 / 0 &   0 / 15 / 0 &  3 / 12 &  14 / 1 \\
\midrule
\multirow{4}{*}{Qwen2.5-7B}
 & $C$ (10) & 438 & 0 / 0 / 0 & 0 /  4 / 0 &  28 / 4 / 0 &   5 /  7 / 1 & 23 /  4 &  13 / 0 \\
 & $D$ (10) & 438 & 0 / 0 / 0 & 0 /  7 / 0 &  27 / 4 / 0 &   4 /  5 / 1 & 23 /  2 &  10 / 0 \\
 & $A$ (10) & 438 & 0 / 1 / 0 & 2 /  1 / 0 &   1 / 1 / 0 &   2 /  1 / 0 &  0 /  1 &   3 / 1 \\
 & $C$ (1)  & 441 & 0 / 2 / 0 & 1 /  5 / 0 &   2 / 3 / 1 &   0 /  9 / 0 &  3 /  6 &   9 / 1 \\
\midrule
\multirow{4}{*}{Llama-3.1-8B}
 & $C$ (10) & 286 & 0 / 1 / 0 & 0 /  4 / 0 & 198 / 0 / 1 & 194 /  0 / 0 &  5 /  0 & 194 / 1 \\
 & $D$ (10) & 286 & 0 / 0 / 0 & 0 /  4 / 0 & 194 / 0 / 0 & 187 /  0 / 0 &  7 /  0 & 187 / 1 \\
 & $A$ (10) & 286 & 1 / 0 / 0 & 1 /  1 / 0 &   7 / 1 / 0 &   5 /  1 / 0 &  3 /  1 &   5 / 0 \\
 & $C$ (1)  & 356 & 1 / 0 / 0 & 0 /  4 / 0 &  30 / 3 / 0 &  26 /  6 / 0 &  4 /  3 &  31 / 1 \\
\bottomrule
\end{tabular}
\end{table}

\subsection{Strong Layer-Scalar Baselines ($K, J$) and Compressed-Spectrum Bounds}

To assess the benefit of balancing individual channels, we compare \emph{Mid-Balance} ($E$) with two methods that use one scalar per layer. Table~\ref{tab:app-scalar-baselines} reports results for the same 640 requests on all three models. At $\lambda = 10$ we count requests in the intersections \emph{OCA} ($O \cap C \cap A$) and \emph{ODA} ($O \cap D \cap A$). \emph{Oracle-Layer} ($K$) uses the geometric mean of the \emph{known} scales in each edited layer, $c_\ell^K = \operatorname{GM}(S_\ell)$, as a uniform multiplier. It reduces to $N$ on $O$.
\emph{Blind-Layer} ($J$) computes one scalar per layer from the \emph{current weights} alone, $c_\ell^J = \operatorname{GM}(\bmid_\ell)$. It uses neither channelwise balancing nor the RMSNorm gain $\gamma$. Both $K$ and $J$ differ from the \emph{Layer-Scaled} baseline used with full preprocessing ($H$, Section~\ref{sec:frame-align}). That baseline combines channelwise balancing ($E$) with a layer scalar derived from the current gain $\gamma$.

\begin{table}[htbp]
\centering
\caption{Layer-scalar baselines \emph{Oracle-Layer} ($K$) and \emph{Blind-Layer} ($J$) vs.\ \emph{Native} ($N$) and per-channel \emph{Mid-Balance} ($E$) on \emph{OCA} ($O \cap C \cap A$) and \emph{ODA} ($O \cap D \cap A$) at $\lambda = 10$ (shared 640 requests/model). Panel~A lists all-640 joint / fixed-$O_N$ retained successes. Panel~B lists paired transitions ($K{\to}E$, $J{\to}E$) on all 640 requests, the leave-one-batch-out (LOBO) all-640 net range across ten batches, fixed-$O_N$ net change, and pairwise shared-$O$ starts ($O_K \cap O_E$ or $O_J \cap O_E$).}
\label{tab:app-scalar-baselines}
\vspace{4pt}
\footnotesize
\setlength{\tabcolsep}{3.8pt}
\begin{tabular}{@{}llccccc@{}}
\toprule
\multicolumn{7}{@{}l}{\textit{Panel A: Three-representation joint / fixed-$O_N$ retained successes (640 requests/model)}} \\
\midrule
Model & Scope & $O_N$ & $N$ & $E$ & $K$ (oracle scalar) & $J$ (blind scalar) \\
\midrule
Qwen2.5-1.5B & OCA & 384 & 364 / 364 & \textbf{383} / \textbf{381} & 376 / 376 & 375 / 374 \\
Qwen2.5-1.5B & ODA & 384 & 365 / 365 & \textbf{385} / \textbf{383} & 374 / 374 & 374 / 374 \\
Qwen2.5-7B   & OCA & 438 & 424 / 424 & \textbf{439} / \textbf{437} & 431 / 431 & 433 / 432 \\
Qwen2.5-7B   & ODA & 438 & 426 / 426 & \textbf{439} / \textbf{437} & 432 / 432 & 434 / 433 \\
Llama-3.1-8B & OCA & 286 &  91 /  91 & \textbf{285} / \textbf{285} & 278 / 278 & 277 / 277 \\
Llama-3.1-8B & ODA & 286 &  98 /  98 & \textbf{287} / \textbf{285} & 278 / 278 & 277 / 277 \\
\midrule
\multicolumn{7}{@{}l}{\textit{Panel B: Paired transitions from layer scalars ($K, J$) to per-channel Mid-Balance ($E$)}} \\
\midrule
Model & Scope & All-640 & LOBO & Fixed-$O_N$ & Shared-$O$ & Shared-$O$ \\
      & (pair) & saved/lost (net) & net range & net & $n$ & saved/lost (net) \\
\midrule
\multirow{4}{*}{Qwen2.5-1.5B}
 & OCA ($K{\to}E$) &  9 / 2 ($+7$)  & $[+5, +7]$  & $+5$ & 383 & 7 / 1 ($+6$) \\
 & OCA ($J{\to}E$) &  8 / 0 ($+8$)  & $[+6, +8]$  & $+7$ & 382 & 6 / 0 ($+6$) \\
 & ODA ($K{\to}E$) & 11 / 0 ($+11$) & $[+9, +11]$ & $+9$ & 383 & 9 / 0 ($+9$) \\
 & ODA ($J{\to}E$) & 11 / 0 ($+11$) & $[+8, +11]$ & $+9$ & 382 & 8 / 0 ($+8$) \\
\midrule
\multirow{4}{*}{Qwen2.5-7B}
 & OCA ($K{\to}E$) &  8 / 0 ($+8$)  & $[+6, +8]$  & $+6$ & 438 & 6 / 0 ($+6$) \\
 & OCA ($J{\to}E$) &  6 / 0 ($+6$)  & $[+4, +6]$  & $+5$ & 438 & 5 / 0 ($+5$) \\
 & ODA ($K{\to}E$) &  7 / 0 ($+7$)  & $[+5, +7]$  & $+5$ & 438 & 5 / 0 ($+5$) \\
 & ODA ($J{\to}E$) &  5 / 0 ($+5$)  & $[+3, +5]$  & $+4$ & 438 & 4 / 0 ($+4$) \\
\midrule
\multirow{4}{*}{Llama-3.1-8B}
 & OCA ($K{\to}E$) &  7 / 0 ($+7$)  & $[+4, +7]$  & $+7$ & 285 & 7 / 0 ($+7$) \\
 & OCA ($J{\to}E$) &  8 / 0 ($+8$)  & $[+4, +8]$  & $+8$ & 285 & 8 / 0 ($+8$) \\
 & ODA ($K{\to}E$) &  9 / 0 ($+9$)  & $[+7, +9]$  & $+7$ & 285 & 7 / 0 ($+7$) \\
 & ODA ($J{\to}E$) & 10 / 0 ($+10$) & $[+7, +10]$ & $+8$ & 285 & 8 / 0 ($+8$) \\
\bottomrule
\end{tabular}
\end{table}

On Llama-3.1-8B, a single scalar per layer recovers most of the gain from balancing each channel. The within-layer dispersion of $S$ is $\approx 0.47$--$0.55$ octaves (Table~\ref{tab:app-scale-anatomy}). Across OCA and ODA, joint successes rise from $91/98$ with $N$ to $285/287$ with $E$. Yet $K$ and $J$ already achieve $278/277$ joint successes, respectively, in each comparison (Table~\ref{tab:app-scalar-baselines}). This accounts for about $95\%$ of the $E - N$ gain. Replacing $K$ or $J$ with $E$ still increases joint successes by $+4$ to $+9$ among requests that both methods originally passed. Across all 640 requests the net gain is $+5$ to $+11$. In every row the gain stays positive when we omit any one batch, and at most one shared original success regresses.

We ask whether $PS^2P$ acts as a scalar on the original writable subspace $\mathcal{V}$. The writable and protected dimensions are $w = p - q$ and $q$, respectively, and $P$ is the orthogonal projector onto the writable subspace. Dispersion before projection cannot settle the question. Lemma~\ref{lem:cost-lower-bound} (Appendix~\ref{app:cost-lower-bound}) bounds the spectrum on that subspace using the sorted diagonal entries of $S^2$, denoted by $s_{(1)}^2 \le \dots \le s_{(p)}^2$. This gives the lower bound on the condition number $\kappa_{\mathrm{lower}} = s_{(p-q)}^2 / s_{(q+1)}^2$ and the minimax mismatch bounds in Table~\ref{tab:cost-lower-bound}.
Under $C$, $\kappa_{\mathrm{lower}}$ ranges across layers 4--8 from roughly $1.46$ to $3.24$ on Qwen2.5-1.5B, $1.79$ to $13.21$ on Qwen2.5-7B and $30.61$ to $68.01$ on Llama-3.1-8B. These bounds rule out restoring the penalty exactly in all writable directions with one scalar under $C$. The same holds under $D$ for Qwen2.5-7B and Llama-3.1-8B, where $\kappa_{\mathrm{lower}} \in [4.0, 16.0]$ and $= 64.0$, respectively. On Qwen2.5-1.5B under $D$, every layer has $s_{(q+1)}^2 = s_{(p-q)}^2 = 16$, giving $\kappa_{\mathrm{lower}} = 1.0$ and a minimax bound of $0$. In this case the bound leaves scalar recovery undecided. It depends only on dimension and ignores both the request directions and changes in the subspace, so it cannot predict how many edits fail.

\section{First-Layer Forecasting, Local Factor Isolation, and Update Geometry}
\label{app:forecast}

We test the prediction in Section~\ref{sec:frame-forecast} for the first edited layer separately for each model, request group and tool ($L, F$). We then isolate the two rescalings by comparing $S/T/ST$ (\S\ref{app:local-st}) and examine how far the updates rotate across all five edited layers (\S\ref{app:angles}). Appendices~\ref{app:protocol-tools}--\ref{app:protocol-editors} give implementation details.

\subsection{First-Layer Verification, 18-Cell Forecast, and Outcome Decoupling}

We measure the first-layer response in the five-layer \emph{reset hard-projection} experiment, at the first edited layer ($\ell = 4$) before BF16 writeback. We treat sequential editing with soft attenuation separately. Each of the three models and both tools $L, F$ use the same three disjoint groups of 320 requests. With five batches of 64 per group we obtain 90 model--tool--batch combinations. As in Section~\ref{sec:forecast} and Appendix~\ref{app:proof-inertia}, $B$ denotes the diagonal matrix of working coordinates. We compute this matrix, the layer-4 scalar $a_X := a_{4, X}$ and the ratio $r = (a_X/a_O)^2$ in FP64 from the stored BF16 weights.
In each batch of 64 requests ($m = 64$), the layer-4 target residual matrix $Y \in \mathbb{R}^{d_{\mathrm{model}} \times m}$ is one-fifth of the remaining layer-8 target residual. Let $K \in \mathbb{R}^{p \times m}$ denote the working keys and $P(u) = \mathbf{1}_{[0, u)}(C)$ the hard projector. We set $J(u) = K^\top P(u) K$ and $A(u, \lambda) = J(u)(J(u) + \lambda\Id_m)^{-1}$. For Qwen2.5-7B in Groups~1--2, we deterministically reconstructed the layer-4 matrices for $N$ and $E$ on the original model from archived solver inputs. All behavioral scores come from the archived editing runs (Appendix~\ref{app:protocol-editors}).

\paragraph{Within-representation algebraic identities vs.\ cross-representation approximation.}
Within each representation $X \in \{O, L, F\}$, \emph{Layer-Scaled} ($H_X$) multiplies the keys of \emph{Mid-Balance} ($E_X$) by a common factor $a_X$. Before BF16 writeback, this is equivalent to using $E_X$ at $(\tau/a_X^2, \lambda/a_X^2)$ (Appendix~\ref{app:proof-inertia}). The identity is exact over $\mathbb{R}$. We checked it in FP64 on 45 cases per model (3 groups $\times$ 3 representations $\times$ 5 batches). The maximum Gram errors were $\approx 5.71 \times 10^{-14}$ on Qwen2.5-1.5B, $\approx 1.49 \times 10^{-13}$ on Qwen2.5-7B and $\approx 9.37 \times 10^{-16}$ on Llama-3.1-8B. The maximum response errors were $\approx 2.60 \times 10^{-13}$, $\approx 3.06 \times 10^{-12}$ and $\approx 9.36 \times 10^{-16}$, respectively (all $< 3.1 \times 10^{-12}$).
For each model we checked all $3 \times 4 \times 15 = 180$ layer-4 solves across versions, methods and batches. For Qwen2.5-1.5B we used the original run records throughout. For Qwen2.5-7B we used $160$ such records and reconstructed $20$ deterministically from the stored solver inputs. For Llama-3.1-8B we used the expanded layer-4 run records. In this model order, the maximum FP64 discrepancies between the two sides of the regularized objective identity $(\nn{Y - YA}_F^2 + \lambda\nn{\Delta D^*}_F^2)/\nn{Y}_F^2 = 1 - \tr(Y^\top Y A)/\nn{Y}_F^2$~\eqref{eq:obj-identity} were $\approx 1.91 \times 10^{-14}$, $\approx 5.22 \times 10^{-13}$ and $\approx 3.33 \times 10^{-16}$ (all $< 5.3 \times 10^{-13}$).
The identities hold within a single copy. They do not imply that $H$ and $G$ are equivalent. Using the original model to predict the response on a rescaled copy ($O \to X \in \{L, F\}$) introduces an approximation whose error we measure next.

\paragraph{18-cell cross-representation forecast.}
We predict $A_{E_X}(\tau, \lambda)$ on a preprocessed copy using only the keys from $E_O$, the background second moment from $E_O$ and the pre-edit ratio $r = (a_X/a_O)^2$. The second moment supplies the eigenvalues and spectral projectors or eigenvectors needed to construct $P$. We compare four predictions. The baseline keeps both parameters fixed ($A(\tau, \lambda)$). Two alternatives change $\tau$ alone ($A(\tau r, \lambda)$) or $\lambda$ alone ($A(\tau, \lambda r)$). The joint prediction changes both ($A(\tau r, \lambda r)$). For each model, group and tool, we pool the batches $b = 1, \dots, 5$ and normalize by the discrepancy $A_{X,b} - A_{O,b}$ of the unchanged baseline, where $A_{O,b} = A_{E_O,b}(\tau, \lambda)$. The relative errors are
\begin{equation}
\label{eq:app-forecast-err}
\mathcal{E}_{\mathrm{mat}}(M)
= \sqrt{\frac{\sum_{b=1}^{5} \nn{A_{X,b} - M_b}_F^2}{\sum_{b=1}^{5} \nn{A_{X,b} - A_{O,b}}_F^2}},
\qquad
\mathcal{E}_{\mathrm{wt}}(M)
= \sqrt{\frac{\sum_{b=1}^{5} \nn{Y_{X,b}(A_{X,b} - M_b)}_F^2}{\sum_{b=1}^{5} \nn{Y_{X,b}(A_{X,b} - A_{O,b})}_F^2}}.
\end{equation}
The unchanged baseline $M_b = A_{O,b}$ has error $1.0$ by definition under both measures. To score $\mathcal{E}_{\mathrm{wt}}$, we weight the numerator and denominator by the same observed residual $Y_{X,b}$ from the preprocessed copy. We use that residual only for scoring. The predictor $M_b$ uses $E_O$ and the pre-edit ratio $r$. For the 18 pooled comparisons and the 90 individual batches, we normalize errors by the baseline discrepancy. Table~\ref{tab:app-observed-shift} instead measures the observed shift relative to $A_{O,b}$. Table~\ref{tab:app-inertia-outcome} reports the target-weighted response $\mathrm{resp}_i = \tr(Y_i^\top Y_i A_i)/\nn{Y_i}_F^2$ using each copy's own residual across the 90 batches.

\begin{table}[htbp]
\centering
\caption{Complete 18-cell layer-4 forecast from $E_O$ to $E_X$ ($X \in \{L, F\}$) using only $E_O$ keys, the $E_O$ background second moment (eigenvalues and spectral projectors/eigenvectors), and pre-edit $r = (a_X/a_O)^2$. Entries report five-batch pooled relative errors from~\eqref{eq:app-forecast-err} (unchanged $= 1.0$). Joint $A(\tau r, \lambda r)$ achieves the lowest error in all 18/18 cells under both criteria, and in 90/90 individual batches as a supporting check.}
\label{tab:app-forecast-18}
\vspace{4pt}
\footnotesize
\setlength{\tabcolsep}{4.5pt}
\begin{tabular}{@{}llccccccc@{}}
\toprule
& & & \multicolumn{3}{c}{Matrix Frobenius error $\mathcal{E}_{\mathrm{mat}}$} & \multicolumn{3}{c}{Target-weighted error $\mathcal{E}_{\mathrm{wt}}$} \\
\cmidrule(lr){4-6}\cmidrule(lr){7-9}
Model & Grp.\ / Tool & $r$ & $\tau$-only & $\lambda$-only & Joint & $\tau$-only & $\lambda$-only & Joint \\
\midrule
\multirow{6}{*}{Qwen2.5-1.5B}
 & 1 / $L$ & 2.4472 & 1.8852 & 2.0724 & \textbf{0.0256} & 1.8861 & 2.1217 & \textbf{0.0244} \\
 & 1 / $F$ & 2.5447 & 1.8509 & 2.0511 & \textbf{0.0231} & 1.8520 & 2.1021 & \textbf{0.0222} \\
 & 2 / $L$ & 2.4472 & 2.0164 & 2.2791 & \textbf{0.0227} & 2.0319 & 2.3334 & \textbf{0.0230} \\
 & 2 / $F$ & 2.5447 & 1.9800 & 2.2617 & \textbf{0.0177} & 1.9950 & 2.3155 & \textbf{0.0180} \\
 & 3 / $L$ & 2.4472 & 2.0313 & 2.1577 & \textbf{0.0243} & 2.0684 & 2.0767 & \textbf{0.0218} \\
 & 3 / $F$ & 2.5447 & 1.9939 & 2.1281 & \textbf{0.0195} & 1.9004 & 1.7992 & \textbf{0.0168} \\
\midrule
\multirow{6}{*}{Qwen2.5-7B}
 & 1 / $L$ & 1.3165 & 1.3377 & 0.5449 & \textbf{0.0682} & 1.3552 & 0.6106 & \textbf{0.1857} \\
 & 1 / $F$ & 1.5775 & 1.2892 & 0.5011 & \textbf{0.0430} & 1.3078 & 0.5299 & \textbf{0.1138} \\
 & 2 / $L$ & 1.3165 & 1.3772 & 0.5870 & \textbf{0.0421} & 1.3797 & 0.5730 & \textbf{0.0451} \\
 & 2 / $F$ & 1.5775 & 1.3083 & 0.6359 & \textbf{0.0246} & 1.3183 & 0.6030 & \textbf{0.0260} \\
 & 3 / $L$ & 1.3165 & 1.3672 & 0.5792 & \textbf{0.1306} & 1.3873 & 0.5426 & \textbf{0.2153} \\
 & 3 / $F$ & 1.5775 & 1.3133 & 0.5386 & \textbf{0.0582} & 1.2948 & 0.4872 & \textbf{0.1026} \\
\midrule
\multirow{6}{*}{Llama-3.1-8B}
 & 1 / $L$ & 2.1430 & 1.0069 & 0.0309 & \textbf{0.0125} & 1.0155 & 0.0550 & \textbf{0.0192} \\
 & 1 / $F$ & 1.6812 & 1.0080 & 0.0420 & \textbf{0.0080} & 1.0172 & 0.0760 & \textbf{0.0103} \\
 & 2 / $L$ & 2.1430 & 1.0076 & 0.0298 & \textbf{0.0129} & 1.0155 & 0.0508 & \textbf{0.0193} \\
 & 2 / $F$ & 1.6812 & 1.0088 & 0.0415 & \textbf{0.0085} & 1.0174 & 0.0721 & \textbf{0.0106} \\
 & 3 / $L$ & 2.1430 & 1.0079 & 0.0314 & \textbf{0.0129} & 1.0170 & 0.0560 & \textbf{0.0199} \\
 & 3 / $F$ & 1.6812 & 1.0092 & 0.0438 & \textbf{0.0079} & 1.0190 & 0.0789 & \textbf{0.0105} \\
\bottomrule
\end{tabular}
\end{table}

The effect of changing one parameter at a time varies across models, as does the increase in the writable \emph{subspace dimension} at layer~4 under $E_X$ (Table~\ref{tab:app-forecast-18}). This dimension counts the eigenvalues of $C$ below the cutoff and can differ from the number of active channels. On Qwen2.5-1.5B, the observed dimension rises from $5{,}279$ on $O$ to $7{,}517$ on $L$ and $7{,}581$ on $F$. The predictions are $7{,}512$ and $7{,}582$, respectively. Changing either $\tau$ or $\lambda$ alone raises relative error to roughly $1.80$--$2.33\times$ the baseline with both parameters fixed ($1.0$), under both $\mathcal{E}_{\mathrm{mat}}$ and $\mathcal{E}_{\mathrm{wt}}$.
On Qwen2.5-7B, the observed dimension grows more moderately, from $16{,}849$ on $O$ to $17{,}413$ on $L$ and $17{,}722$ on $F$, with predictions of $17{,}415$ and $17{,}722$. Changing $\lambda$ alone reduces the error to $\approx 0.49$--$0.64\times$ the baseline. With only $\tau$ adjusted, relative error remains above $1.0$. On Llama-3.1-8B, the subspace grows by just $14$--$16$ dimensions ($14{,}314 \to 14{,}330$ on $L$ and $14{,}328$ on $F$), exactly as predicted. Changing $\lambda$ alone reduces the error to $\approx 0.03$--$0.08\times$ the baseline, while adjusting $\tau$ alone leaves relative error slightly above $1.0$. The joint prediction $A(\tau r, \lambda r)$ gives lower error than the fixed baseline and either single-parameter prediction in all 18 pooled comparisons and all 90 individual batches.

\paragraph{Spectral inertia, writable dimension, and decoupling from task outcomes.}
Table~\ref{tab:app-inertia-outcome} reports the layer-4 spectrum and final edit outcomes separately for 90 batch--tool pairs. The count per row is 15 batches $\times$ 64 eigenvalues per batch $= 960$. We classify the eigenvalues of $A_{E_X} - A_{E_O}$ as positive, negative or zero using the FP64 tolerance $\mathrm{tol}(M_a, M_b) = 1024\,\varepsilon_{64}\,m \max(1, \nn{M_a}_2, \nn{M_b}_2)$ ($m = 64$, Appendix~\ref{app:proof-inertia}). We also eigendecompose the Gram difference $J(\tau r) - r J(\tau)$ independently (Proposition~\ref{prop:inertia}). The resulting counts $(+, -, 0)$ agree with the joint forecast in every batch ($90/90$).
(i)~Matching inertia means that the counts of positive, negative and zero eigenvalues $(+, -, 0)$ agree. The counts alone say nothing about how individual eigenvectors or request directions align.
(ii)~The predicted writable dimension matches the observed dimension for $3/6$ model--tool pairs ($45/90$ batch--tool pairs). The other three model--tool pairs differ by $1$--$5$ dimensions. Even an exact count does not identify the writable subspace (Appendix~\ref{app:proof-ridge}). (iii)~Predicting all negative eigenvalues would match $59/90$ batches, including all $30/30$ Llama batches. The other 31 batches, all on Qwen, contain 48 positive eigenvalues in total. The joint prediction matches the full $(+, -, 0)$ triplet in each of these 31 batches. It does not identify individual eigendirections.
Using the measured operator error, Weyl's bound~\eqref{eq:weyl-cert} certifies the signs of at least $5{,}387/5{,}760$ ordered eigenvalues. This check requires the observed $A_{E_X}$, so we can apply it only after measuring the response. The bound gives no guarantee that the eigenvectors coincide.

\begin{table}[htbp]
\centering
\caption{Layer-4 writable subspace dimension, 64-eigenvalue inertia of $A_{E_X} - A_{E_O}$ (per-batch $(+, -, 0)$ sign-count triplet matches vs.\ the all-negative baseline out of 15 batches, without implying eigenvector alignment), observed own-residual target-weighted response shift $\Delta\mathrm{resp} = \tr(Y_X^\top Y_X A_X)/\nn{Y_X}_F^2 - \tr(Y_O^\top Y_O A_O)/\nn{Y_O}_F^2$, and single-tool four-check outcomes for \emph{Mid-Balance} ($E$) across 90 batch--tool pairs (15 batches $= 960$ eigenvalues per row). Post-hoc Weyl certification bounds ordered-eigenvalue signs from realized operator discrepancy, neither acting as an ex-ante predictor nor proving eigenvector equality.}
\label{tab:app-inertia-outcome}
\vspace{4pt}
\footnotesize
\setlength{\tabcolsep}{2.8pt}
\begin{tabular}{@{}lccccccc@{}}
\toprule
Model/ & Writable dim. & Obs.\ $(+/-/0)$ & Inertia / Neg. & Weyl cert. & Own-$Y$ $\Delta\mathrm{resp}$ & \multicolumn{2}{c}{Single-tool $E_X$ vs.\ $E_O$} \\
\cmidrule(lr){7-8}
Tool & ($O$ / $X$ / Pred) & (/960 eigs) & (/15 batches) & (/960) & range ($X{-}O$) & Gain/Loss (net) & Batch ($+/0/-$) \\
\midrule
Q1.5B/$L$ &  5,279/7,517/7,512  &  8/952/0 & 15 /  9 & 953 & $[-0.0338,-0.0111]$ & 16/10 ($+6$)  & 6/6/3 \\
Q1.5B/$F$ &  5,279/7,581/7,582  &  8/952/0 & 15 /  9 & 957 & $[-0.0426,-0.0196]$ & 15/11 ($+4$)  & 6/6/3 \\
Q7B/$L$   & 16,849/17,413/17,415 & 20/940/0 & 15 /  4 & 714 & $[-0.0459,-0.0040]$ &  9/7 ($+2$)   & 5/8/2 \\
Q7B/$F$   & 16,849/17,722/17,722 & 12/948/0 & 15 /  7 & 843 & $[-0.0576,-0.0178]$ & 10/5 ($+5$)   & 5/9/1 \\
L8B/$L$   & 14,314/14,330/14,330 &  0/960/0 & 15 / 15 & 960 & $[-0.1737,-0.1712]$ &  2/71 ($-69$) & 0/0/15 \\
L8B/$F$   & 14,314/14,328/14,328 &  0/960/0 & 15 / 15 & 960 & $[-0.1209,-0.1187]$ &  2/62 ($-60$) & 0/0/15 \\
\bottomrule
\end{tabular}
\end{table}

A weaker response at the first edited layer can accompany either a gain or a loss in final successes. For \emph{Mid-Balance}, the layer-4 response $\mathrm{resp}_i = \tr(Y_i^\top Y_i A_i)/\nn{Y_i}_F^2$, weighted by each copy's own target residual ($i \in \{O, X\}$), falls ($\Delta\mathrm{resp} < 0$) in $90/90$ batch--tool comparisons (Table~\ref{tab:app-inertia-outcome}). The final number of successes rises on both Qwen models ($+6/+4$ on 1.5B and $+2/+5$ on 7B, in SQ/AWQ order), with gains in some batches and losses in others. On Llama, the count falls in $30/30$ batches ($-69/-60$). Table~\ref{tab:app-observed-shift} compares the four methods ($N, E, H, G$). For each method, we pool the layer-4 shift over five batches and normalize it by the method's own $A_O$. We report this shift alongside the number of original successes in $O_m$ lost on each copy.
Across all 18 comparisons, $H$ and $G$ reduce the pooled layer-4 shift to about $0.0005$--$0.0020$ (maximum $\approx 0.00204$). On Qwen2.5-7B, $G$ produces slightly smaller layer-4 shifts than $H$ in Groups~2--3, with a near tie in Group~1 ($0.0011$--$0.0012$). The ordering can reverse for the number of original successes lost. The respective counts are $2$ and $0$ for Group~2 on $F$, $5$ and $2$ for Group~3 on $L$, and $5$ and $4$ for Group~3 on $F$. We can measure and predict the first-layer shift directly. Its size alone cannot determine the final outcome of a multilayer edit or establish that the coordinates align at every layer.

\begin{table}[htbp]
\centering
\caption{Observed five-batch pooled layer-4 response shift $\bigl(\sum_{b=1}^{5}\nn{A_{X,b}-A_{O,b}}_F^2 / \sum_{b=1}^{5}\nn{A_{O,b}}_F^2\bigr)^{1/2}$ (normalized by each method's own $A_O$, distinct from~\eqref{eq:app-forecast-err}), paired with single-tool losses from each method's original passing set $O_m$ and ordered $N/E/H/G$ across all 18 model--group--tool cells (five 64-request batches/cell).}
\label{tab:app-observed-shift}
\vspace{4pt}
\footnotesize
\setlength{\tabcolsep}{3.2pt}
\begin{tabular}{@{}lccccc@{}}
\toprule
& & \multicolumn{2}{c}{LMDeploy-SQ ($L$)} & \multicolumn{2}{c}{MIT-AWQ ($F$)} \\
\cmidrule(lr){3-4}\cmidrule(lr){5-6}
Model & Grp. & Layer-4 shift ($N/E/H/G$) & Lost ($N/E/H/G$) & Layer-4 shift ($N/E/H/G$) & Lost ($N/E/H/G$) \\
\midrule
\multirow{3}{*}{Qwen2.5-1.5B}
 & 1 & 0.2471/0.0237/0.0006/0.0005 &  9/3/1/0 & 0.0061/0.0252/0.0005/0.0005 & 1/3/2/1 \\
 & 2 & 0.2831/0.0240/0.0005/0.0005 &  9/4/0/2 & 0.0068/0.0255/0.0005/0.0005 & 2/4/2/2 \\
 & 3 & 0.2889/0.0270/0.0006/0.0006 & 17/3/2/2 & 0.0077/0.0287/0.0006/0.0006 & 6/4/3/3 \\
\midrule
\multirow{3}{*}{Qwen2.5-7B}
 & 1 & 0.0605/0.0160/0.0011/0.0011 &  0/1/2/2 & 0.0381/0.0285/0.0012/0.0012 & 1/0/0/0 \\
 & 2 & 0.0612/0.0162/0.0006/0.0005 &  9/1/2/2 & 0.0391/0.0288/0.0006/0.0005 & 5/0/0/2 \\
 & 3 & 0.0649/0.0165/0.0020/0.0019 &  9/5/2/5 & 0.0399/0.0292/0.0016/0.0014 & 6/5/4/5 \\
\midrule
\multirow{3}{*}{Llama-3.1-8B}
 & 1 & 0.4389/0.3624/0.0014/0.0007 &  2/26/1/1 & 0.2480/0.2539/0.0008/0.0007 & 1/23/0/1 \\
 & 2 & 0.4298/0.3584/0.0015/0.0008 &  4/22/2/2 & 0.2421/0.2507/0.0009/0.0007 & 2/18/4/1 \\
 & 3 & 0.4338/0.3615/0.0016/0.0007 &  3/23/0/2 & 0.2461/0.2530/0.0008/0.0007 & 3/21/0/0 \\
\bottomrule
\end{tabular}
\end{table}

\subsection{Local $S/T/ST$ Factor Isolation and Scope Boundary}
\label{app:local-st}

Equation~\eqref{eq:mid-drift} predicts that the two rescalings affect different editors in exact arithmetic. Upstream scaling $T$ leaves native keys unchanged but shifts the working keys of \emph{Mid-Balance} by a factor of $e^{\rho_i}$. Intermediate scaling $S$ changes native keys while $E, H, G$ remain equivariant. To test this prediction without changing attention ($Q$) or unedited layers, we take the fixed multipliers $(T, S)$ from $F$ and $L$ and apply them only in layers 4--8. We follow the same BF16 writeback order as the tools, applying $T$ before $S$ to $U$ (Appendix~\ref{app:protocol-controlled}).
The local $S/T/ST$ experiments apply only selected factors from the full pipelines $L$ and $F$. We ran the edits on Qwen2.5-1.5B (Group~3, 320 requests with fixed targets shared from $O$). On Qwen2.5-7B and Llama-3.1-8B we checked the coordinates before editing.

\begin{table}[htbp]
\centering
\caption{Local layers 4--8 factor isolation on Qwen2.5-1.5B (Group~3, 320 requests, reset hard projection). Multipliers from $F$ and $L$ are applied as $S$-only, $T$-only, or $ST$ in exact BF16 order. Entries follow $N/E/H/G$ relative to each method's original passing set $O_m$ ($183/182/182/181$). Pre-ok lost counts losses among each method's original passes whose four pre-edit binary labels match $O$ (among the $320 - \text{Pre-chg}$ unchanged requests). Layer-4 unfitted reports the five-batch mean of pre-writeback $\nn{Y - YA}_F / \nn{Y}_F$ on layer~4's evenly split target residual $Y$ (original $O$: $0.0906/0.0909/0.0896/0.0897$).}
\label{tab:app-local-q15}
\vspace{4pt}
\footnotesize
\setlength{\tabcolsep}{2.6pt}
\begin{tabular}{@{}lccccccc@{}}
\toprule
Local & Pre- & Post & Lost & Gained & Any-flip & Pre-ok lost & Layer-4 unfitted \\
cond. & chg  & ($N/E/H/G$) & ($N/E/H/G$) & ($N/E/H/G$) & ($N/E/H/G$) & ($N/E/H/G$) & ($N/E/H/G$) \\
\midrule
$F_S$   & 4 & 179/181/181/181 &  6/1/1/0 & 2/0/0/0 & 11/3/2/0  &  6/1/1/0 & 0.0866/0.0909/0.0896/0.0897 \\
$F_T$   & 2 & 183/184/182/181 &  2/4/1/0 & 2/6/1/0 &  5/15/5/1 &  2/4/1/0 & 0.0887/0.1155/0.0878/0.0879 \\
$F_{ST}$& 4 & 182/186/184/182 &  5/3/0/1 & 4/7/2/2 & 11/14/4/4 &  5/3/0/1 & 0.0849/0.1155/0.0878/0.0879 \\
$L_S$   & 5 & 174/183/182/180 & 15/0/1/1 & 6/1/1/0 & 32/1/3/3  & 14/0/1/1 & 0.3583/0.0909/0.0896/0.0897 \\
$L_T$   & 2 & 184/183/183/182 &  2/5/1/0 & 3/6/2/1 &  6/18/3/2 &  2/5/1/0 & 0.0897/0.1149/0.0888/0.0889 \\
$L_{ST}$& 4 & 176/184/182/182 & 13/5/1/1 & 6/7/1/2 & 30/18/5/4 & 12/4/1/1 & 0.3558/0.1137/0.0878/0.0879 \\
\bottomrule
\end{tabular}
\end{table}

The two effects switch places on Qwen2.5-1.5B as predicted, up to small discrepancies in BF16 (Table~\ref{tab:app-local-q15}). With $S$ alone ($F_S, L_S$), $N$ loses $6$ and $15$ original successes and produces $11$ and $32$ flips. On $L_S$ the layer-4 unfitted residual reaches $0.3583$. With $E, H, G$ the loss counts fall to $0$--$1$ and the flip counts to $0$--$3$. The residual is unchanged to four decimal places.
With $T$ alone ($F_T, L_T$), $N$ loses $2$ edits and produces $5$--$6$ flips. For $E$ the unfitted residual rises from $0.0909$ to $0.1155/0.1149$. The total number of successes on each copy rises by $1$--$2$ even as $4$--$5$ original successes fail and $15$--$18$ requests flip. Both gain-aware rules reduce this sensitivity to $T$. For $H$ we count $1$ loss and $3$--$5$ flips. For $G$ we count $0$ losses but still $1$--$2$ flips in BF16, illustrating how individual decisions can change even when every original success survives. When we apply $ST$, the pattern for $N$ resembles that under $S$ alone, and the pattern for $E$ resembles that under $T$ alone. The two gain-aware rules $H, G$ lose $0$--$1$ edits with $4$--$5$ flips.

\begin{table}[htbp]
\centering
\caption{Static pre-edit coordinate drift under isolated $T$-only replay (RMS of $\log(b_i^{T}/b_i^{O})$, BF16 rounding included). The left panel reports layer~4 across all three models together with the analytic unrounded layer-mean energy share of $E$'s squared log-drift (distinct from the five-layer full-tool mean energy share $99.917\%$--$99.981\%$). The right panel reports the pooled five-layer (layers 4--8) isolated-$T$ RMS drift and the between-layer variance share of total squared log-drift, with the remainder comprising the global-mean share plus $<0.09\%$ within-layer variance. On Qwen2.5-7B, isolated $T$ is recorded only on layer~4.}
\label{tab:app-local-static}
\vspace{4pt}
\footnotesize
\setlength{\tabcolsep}{2.8pt}
\begin{tabular}{@{}llccccccccc@{}}
\toprule
& & \multicolumn{4}{c}{Layer 4 isolated $T$-only} & \multicolumn{5}{c}{Layers 4--8 pooled isolated $T$-only} \\
\cmidrule(lr){3-6}\cmidrule(lr){7-11}
Model & Tool & $E$ RMS & $H$ RMS & $G$ RMS & Mean & $E$ RMS & $H$ RMS & $G$ RMS & Between- & Sign \\
      &      &         &         &         & energy &       &         &         & layer    & flip \\
\midrule
Qwen2.5-1.5B & $F$ & 0.46700 & 0.00604 & 0.000066 & 99.983\% & 0.34348 & 0.00478 & 0.000056 &  7.2\% & No  \\
Qwen2.5-1.5B & $L$ & 0.44753 & 0.00866 & 0.000058 & 99.963\% & 0.39830 & 0.00928 & 0.000059 &  7.7\% & No  \\
Qwen2.5-7B   & $F$ & 0.22802 & 0.00689 & 0.000037 & 99.909\% & ---     & ---     & ---      &  ---   & --- \\
Qwen2.5-7B   & $L$ & 0.13782 & 0.00993 & 0.000048 & 99.481\% & ---     & ---     & ---      &  ---   & --- \\
Llama-3.1-8B & $F$ & 0.25975 & 0.00391 & 0.000053 & 99.977\% & 0.28141 & 0.00431 & 0.000162 & 39.9\% & Yes \\
Llama-3.1-8B & $L$ & 0.38150 & 0.01331 & 0.000159 & 99.878\% & 0.40869 & 0.01176 & 0.000085 & 51.4\% & Yes \\
\bottomrule
\end{tabular}
\end{table}

Table~\ref{tab:app-local-static} checks the coordinate changes on all three models by computing them in FP64 from the stored BF16 weights. At layer~4, $T$ alone shifts $E$ by $\approx 0.138$--$0.467$ in root mean square log units. Under $G$, drift stays at the scale of BF16 rounding ($< 1.6 \times 10^{-4}$, ranging from $\approx 3.7 \times 10^{-5}$ to $1.59 \times 10^{-4}$). When we apply both $T$ and $S$ at layer~4, all coordinate statistics and forecast ratios $r$ agree with the layer~4 results from full preprocessing to within $\approx 3.69 \times 10^{-13}$ ($< 3.7 \times 10^{-13}$).
Most of the drift is common to channels within a layer, although the mean drift varies across layers. The analytic layer mean accounts for $\approx 99.481\%$--$99.983\%$ of the squared log drift of $E$ at layer~4. Extending the calculation from layer~4 to all five edited layers of the fully preprocessed copies $L, F$ gives a share of $99.917\%$--$99.981\%$. This explains why a layerwise correction $H$ reduces the root mean square coordinate drift to $\approx 0.004$--$0.013$.
A single mean across layers 4--8 explains different shares of the squared log drift on the two models. On Qwen2.5-1.5B every layer mean is negative. The global mean accounts for $\approx 92.2\%$--$92.8\%$ of the total and differences between layers account for $\approx 7.2\%$--$7.7\%$. On Llama-3.1-8B the layer means change sign, ranging from $\approx -0.353$ to $+0.132$ on $F$ and from $\approx -0.597$ to $+0.270$ on $L$. Differences between layers account for $\approx 39.9\%$--$51.4\%$, the global mean for $\approx 48.5\%$--$60.1\%$ and variation within layers for $< 0.09\%$.
On Llama-3.1-8B we measured how applying $T$ alone changes the coordinates before editing. An editing run with $T$ alone would be needed to isolate the effect of $T$ on the final task outcome.

\subsection{Update Directions, Protected Dimensions, and BF16 Writeback Rounding}
\label{app:angles}

We measure four quantities for layers 4--8. (1)~The \emph{protected dimension} of a layer counts eigenvalues of the background second moment satisfying $\ge \tau = 0.02$. Subtracting this count from the layer width $p$ gives the writable dimension. (2)~To measure the \emph{angle between updates across representations}, we first map each tool's update back to the original coordinates before rounding, using $\Delta D_\ell^X S_\ell^{-1}$. We concatenate the updates for layers 4--8 and compute the Frobenius angle in degrees to the corresponding concatenation of $\Delta D_\ell^O$.
(3)~The \emph{BF16 rounding angle} measures the change in the direction of an update when it is rounded on the same checkpoint. We recover the angle in degrees from the norms of the exact update, the update actually written in BF16 and their difference. We average over 5 batches $\times$ 5 layers $= 25$ angles. (4)~We record the final edit outcomes separately. Two protected subspaces of equal dimension can differ in orientation. The angle between updates depends on the keys, targets, projector and ridge penalty, so it cannot be interpreted as a principal angle between subspaces. The rounding angle cannot be subtracted from the angle across representations or used to infer whether the edit succeeds.

\begin{table}[htbp]
\centering
\caption{Five-layer update geometry under $L$ and $F$ on Group~3 (320 requests, 5 batches, complete across all models and methods). The left block reports the five-batch mean concatenated pre-rounding pullback angle (deg), the middle block reports $\sum_{\ell=4}^{8} |\Delta\text{prot.\ dim}|$ relative to $O$, and the right block reports the 25-pair mean within-representation BF16 writeback rounding angle (deg, non-subtractive). On Qwen2.5-7B Groups~1--2, archived $N$ and $E$ runs omit low-rank factors, leaving 40 cross-representation angles uncomputed.}
\label{tab:app-angles-summary}
\vspace{4pt}
\footnotesize
\setlength{\tabcolsep}{2.8pt}
\begin{tabular}{@{}llcccccccccccc@{}}
\toprule
& & \multicolumn{4}{c}{Cross-rep pullback angle (deg)} & \multicolumn{4}{c}{$\sum_{\ell=4}^{8} |\Delta\text{prot.\ dim}|$} & \multicolumn{4}{c}{Within-rep BF16 angle (deg)} \\
\cmidrule(lr){3-6}\cmidrule(lr){7-10}\cmidrule(lr){11-14}
Model & Tool & $N$ & $E$ & $H$ & $G$ & $N$ & $E$ & $H$ & $G$ & $N$ & $E$ & $H$ & $G$ \\
\midrule
Qwen2.5-1.5B & $L$ & 64.50 & 42.76 & 20.23 & 19.93 & 14,482 &  8,096 & 18 & 22 & 0.675 & 1.648 & 1.301 & 1.298 \\
Qwen2.5-1.5B & $F$ & 35.24 & 38.97 & 17.03 & 17.10 &  5,061 &  7,296 & 20 & 25 & 1.109 & 1.619 & 1.243 & 1.241 \\
Qwen2.5-7B   & $L$ & 63.87 & 42.13 & 26.71 & 27.42 & 35,887 & 11,912 & 11 & 19 & 1.189 & 1.705 & 1.541 & 1.523 \\
Qwen2.5-7B   & $F$ & 51.36 & 44.02 & 32.63 & 33.43 & 11,602 &  8,689 & 15 & 15 & 1.397 & 1.637 & 1.444 & 1.449 \\
Llama-3.1-8B & $L$ & 30.88 & 22.10 &  2.72 &  1.73 &    349 &    178 & 13 &  1 & 3.457 & 5.604 & 2.566 & 2.555 \\
Llama-3.1-8B & $F$ & 14.46 & 15.71 &  1.97 &  1.67 &    215 &    132 &  4 &  0 & 3.150 & 4.832 & 2.561 & 2.554 \\
\bottomrule
\end{tabular}
\end{table}

Table~\ref{tab:app-angles-summary} covers Group~3, the only cohort with archived low-rank factors for every model and method. All 40 missing angles between representations concern $N$ and $E$ on Qwen2.5-7B in Groups~1--2. On both Qwen models, $H$ and $G$ reduce the drift in protected dimension across five layers by two to three orders of magnitude. It falls from $5{,}061$--$35{,}887$ under $N$ and $7{,}296$--$11{,}912$ under $E$ to $11$--$25$. Llama-3.1-8B starts with smaller drift ($132$--$349$). Rule $H$ reduces it to $13$ on $L$ (a factor of $\approx 14\times$--$27\times$) and $4$ on $F$. Under $G$ the drift is $1$ on $L$ and exactly $0$ on $F$.

To see how closely the five-layer updates agree within a batch, we examine all 15 batches of Groups~1--3 for both tools. On Llama-3.1-8B the pullback angles are small in every batch, ranging from $\approx 1.85^\circ$ to $2.83^\circ$ for $H$ and from $\approx 1.57^\circ$ to $1.85^\circ$ for $G$. The BF16 writeback angles within each copy, averaged over the 25 batch--layer pairs in a group, have a similar magnitude ($\approx 2.54^\circ$--$2.58^\circ$). The two angles compare different quantities, so their similar size does not establish that rounding caused the rotation.
On Qwen2.5-1.5B and Qwen2.5-7B, most batches also fall between roughly $2.13^\circ$ and $3.83^\circ$. Across the two tools this accounts for $12/15$ batches on Qwen2.5-1.5B and $11/15$ on Qwen2.5-7B. The remaining batches show much larger rotations. On Qwen2.5-1.5B, all three are in Group~3 and the largest angle is $\approx 41.8^\circ$. Of the four on Qwen2.5-7B, one is in Group~1 ($\approx 40.7^\circ$) and three are in Group~3 (up to $\approx 68.6^\circ$).
Even in groups with these rotations, the layer-4 response shift pooled over five batches can be as small as $0.0005$--$0.0020$ (maximum $\approx 0.00204$, Table~\ref{tab:app-observed-shift}), and the absolute changes in protected dimension summed over layers, $\sum_{\ell=4}^{8} |\Delta\text{prot.\ dim}_\ell|$, need not exceed $25$ (Table~\ref{tab:app-protected-dims}). Both summaries can therefore conceal large rotations in individual batches. We evaluate the model's answer preferences directly to determine which edits succeed.

\begin{table}[htbp]
\centering
\caption{Per-layer protected dimension counts (background eigenvalues $\ge \tau = 0.02$) on layers 4--8 across $O$, $L$, and $F$, ordered $N/E/H/G$. Writable dimension equals layer width $p$ minus protected dimension. The $\sum|\Delta|$ row reports $\sum_{\ell=4}^{8} |\text{dim}_\ell(X) - \text{dim}_\ell(O)|$ per method. Equal counts do not guarantee identical subspaces.}
\label{tab:app-protected-dims}
\vspace{4pt}
\footnotesize
\setlength{\tabcolsep}{4.2pt}
\begin{tabular}{@{}llccc@{}}
\toprule
Model ($p$) & Layer & Original $O$ ($N/E/H/G$) & LMDeploy-SQ $L$ ($N/E/H/G$) & MIT-AWQ $F$ ($N/E/H/G$) \\
\midrule
\multirow{6}{*}{\shortstack[l]{Qwen2.5-1.5B\\($p{=}8{,}960$)}}
 & L4 & 3683/3681/4259/4261 & 8688/1443/4253/4253 & 4826/1379/4264/4265 \\
 & L5 & 2856/2793/2405/2411 & 8397/1941/2399/2404 & 3749/1812/2406/2411 \\
 & L6 & 3094/3044/3743/3752 & 4332/1231/3743/3753 & 4261/1538/3746/3759 \\
 & L7 & 2846/2795/3470/3486 & 4288/1517/3466/3484 & 4084/1848/3475/3492 \\
 & L8 & 2827/2764/3251/3265 & 4083/849/3253/3269  & 3447/1204/3257/3273 \\
 & $\sum|\Delta|$ & --- & 14482/8096/18/22 & 5061/7296/20/25 \\
\midrule
\multirow{6}{*}{\shortstack[l]{Qwen2.5-7B\\($p{=}18{,}944$)}}
 & L4 & 2083/2095/1985/1991 & 12601/1531/1988/1986 &  4166/1222/1986/1987 \\
 & L5 & 1634/1621/1277/1274 &  5833/3898/1276/1278 &  2339/2793/1278/1278 \\
 & L6 & 4383/4299/6183/6191 & 10343/1602/6185/6193 &  5700/2585/6179/6190 \\
 & L7 & 5400/5391/7860/7874 & 13042/2190/7860/7879 &  7943/2827/7856/7874 \\
 & L8 & 6056/5985/8254/8264 & 13624/2812/8249/8261 & 11010/3619/8259/8270 \\
 & $\sum|\Delta|$ & --- & 35887/11912/11/19 & 11602/8689/15/15 \\
\midrule
\multirow{6}{*}{\shortstack[l]{Llama-3.1-8B\\($p{=}14{,}336$)}}
 & L4 &  22/22/150/152 &   63/6/149/152   &  40/8/149/152  \\
 & L5 &  35/35/247/249 &  119/5/244/249   &  99/12/247/249 \\
 & L6 &  49/49/305/308 & 109/14/302/307   & 120/19/304/308 \\
 & L7 &  49/49/315/316 & 108/106/311/316  &  85/74/313/316 \\
 & L8 &  66/66/380/381 & 171/26/378/381   &  92/26/380/381 \\
 & $\sum|\Delta|$ & --- & 349/178/13/1 & 215/132/4/0 \\
\bottomrule
\end{tabular}
\end{table}

Table~\ref{tab:app-protected-dims} gives the protected dimension of every layer. On Llama-3.1-8B, $N$ and $E$ protect $22$--$66$ directions per layer on $O$. That count falls to $5$--$14$ under $E$ in layers 4--6 of $L$. In comparison, $H$ and $G$ protect $150$--$381$ directions on $O$. Thus the choice of working coordinates changes the effective spectrum even on the original checkpoint. Across the five layers, the total absolute change $\sum_{\ell=4}^{8}|\Delta\text{prot.\ dim}_\ell|$ is at most $13$ for $H$ ($4$ on $F$) and $1$ for $G$ (exactly $0$ on $F$).

\section{Pre-Quantization Breakdowns, Sensitivity Checks, and Order Dependence}
\label{app:robustness}

\subsection{Single-Representation Totals, Flips, and Probe-Level Failure Sites}
\label{app:robustness-reps}

Table~\ref{tab:ev-reps} counts successful edits on the original model ($O$), the LMDeploy SmoothQuant copy (SQ, $L$) and the MIT AWQ copy ($F$), both separately and in each possible intersection. To measure retention, we fix either the requests the native editor passed on the original ($O_N$) or those all four rules passed on the original ($O_4=O_N\cap O_E\cap O_H\cap O_G$). A request on either list counts as retained if it passes on all three versions. Ties count as failures, and individual decisions can flip even when the request fails everywhere. We use the same requests across models. Reset and sequential editing differ in editor, targets, history and sample size (Appendix~\ref{app:protocol-data}).

Subtracting the joint count $O\cap L\cap F$ from the count on $O$ gives the number of original successes each rule loses after rescaling. In sequential editing on Qwen2.5-1.5B ($n = 320$), $G$ passes fewer requests on $O$ than $N$ ($183$ versus $191$). Across the two copies $(L, F)$, the former loses only $14$ of its original successes, compared with $57$ for $N$. Joint successes ($O\cap L\cap F$) thus rise from $134$ to $169$. On the fixed list $O_N$, the number retained rises from $134$ to $168$ out of $191$. Among the $170$ requests in $O_4$, it rises from $128$ to $163$. Reset on Llama-3.1-8B ($n = 960$) illustrates a different pattern.
Native editing loses $10$ of its $414$ original successes across $(L, F)$. Why, then, do $126$ requests flip on at least one prompt? Alongside the $10$ losses from $O_N$, another $58$ requests fail on $O$ but pass on $L$ or $F$. Together these account for $68$ changes in overall outcome. The other $58$ requests fail on all three versions, but the prompts they fail differ. Gain-Folded passes more requests on $O$ ($488$) and loses $6$ of them. It produces $19$ flips. Retention falls slightly on $O_N$ ($404 \to 402$ out of $414$) and rises slightly on $O_4$ ($400 \to 402$ out of $403$).

\paragraph{Is the original rechecked?}
The retention count $|O_N\cap J_m|$ in Tables~\ref{tab:main_tools} and~\ref{tab:ev-reps} requires retesting the original. If we keep the native edits on $O$ and apply $G$ only to the preprocessed copies, the relevant count becomes $|O_N\cap L_G\cap F_G|$. In the model order of Table~\ref{tab:main_tools}, omitting the original recheck changes the Reset counts from $560,624,402$ to $562,626,402$ and the sequential counts from $168,191,173$ to $172,193,173$. On $O_4$, the two criteria agree by construction.

\paragraph{Comparing protocols on one common list.}
Which requests does native editing pass on the original in both protocols? In Group~1 there are 162 on Qwen 1.5B, 188 on Qwen 7B and 132 on Llama 8B. Of these, $8,0,1$ fail on at least one preprocessed copy under Reset, compared with $41,18,2$ under sequential editing. On 7B, all 188 requests have identical pre-edit decisions on every prompt across both protocols and all three versions. All 18 sequential losses involve only neighborhood prompts. Twelve fail on $L$, nine on $F$ and three on both. These 18 are the subset of the 26 losses in the introduction that also passed on the original under Reset. The two protocols differ in the editor, arithmetic, targets and history, so this comparison cannot isolate the effect of accumulating edits.

\paragraph{What the totals hide on 7B.}
We trace the 211 requests that passed on the original after five batches of native sequential editing (Figure~\ref{fig:match}a). Of these, 185 pass on both rescaled copies, 11 fail only on SQ, eight fail only on AWQ and seven fail on both. Each copy gains 18 passes outside the original set, nine of them in common. These gains offset all losses on SQ and exceed the losses on AWQ by three, even though 26 of the original successes fail on one or both copies.

We checked the pre-edit decisions retrospectively. The original and SQ agreed on all four prompts for 319 of 320 requests, including all 36 that differed in pass status after editing. The original and AWQ agreed on 316 requests, including 32 of the 33 whose status differed. Identical pre-edit binary decisions still leave room for differences in margins and fitted targets.

Most changes in pass status involve the neighborhood prompts. Of the 18 requests lost on SQ, 17 still pass both write checks and fail only on neighboring facts. Thirteen of those 17 passed both neighborhood checks on both copies before editing. On AWQ, the corresponding counts are 13 of 15 and ten of 13. The same pattern holds for new successes. The original fails only neighborhood checks on 17 of 18 requests gained on SQ and 16 of 18 gained on AWQ. Of these, 13 and ten, respectively, passed both neighborhood checks on both copies before editing.

\paragraph{Following the same 211 requests under a new rule.}
We now fix the original list of successes under $N$ and retest it with $G$. Requiring success on $O$ and SQ recovers 12 edits and loses six others ($193\to199$). Requiring $O$ and AWQ recovers eight and loses ten ($196\to194$). Across all three versions we recover 15 and lose nine ($185\to191$). Of the 15 recoveries, eight were among the 11 SQ-only losses, six among the eight AWQ-only losses and one among the seven losses on both. Of the 194 joint successes under $G$, three fall outside this fixed list. Table~\ref{tab:ev-probes} compares the two rules on all 320 requests.

\paragraph{A neighboring fact in record 18434.}
The example in \S\ref{sec:tools-main} comes from the fourth batch. The request replaces Chicago with Mumbai as the location of the \emph{United States Soccer Federation}'s headquarters. The first neighborhood prompt asks where \emph{The A.V. Club} is based. On this prompt, the difference in mean log probability per token between Chicago and Mumbai is positive when the model favors Chicago. In the order $O$, SQ and AWQ, the margins are $(+10.75,+10.73,+10.71)$ before editing. After batch five they are $(+10.42,-2.34,+7.55)$ under $N$ and $(+10.36,+9.51,+10.28)$ under $G$. Thus gain folding restores the preference for Chicago on SQ and widens Chicago's lead by $2.73$ on AWQ. Comparing each copy with the original edited under the same rule, the absolute gap before rounding falls from $12.77$ to $0.85$ on SQ and from $2.88$ to $0.08$ on AWQ. Each of $E,H,G$ passes all twelve checks.

\begin{table}[t]
\centering
\caption{\textbf{Which requests pass on the original, SQ, and AWQ?} Pass counts on the original ($O$), SmoothQuant ($L$), and AWQ ($F$), together with all three pairwise intersections and the three-way intersection ($J$). The next two columns restrict $J$ to the native and four-method original pass lists, with list sizes given by model. Flips count changes in overall pass status and in any individual decision, respectively.}
\label{tab:ev-reps}
\vspace{4pt}
\footnotesize
\setlength{\tabcolsep}{3.7pt}
\begin{tabular}{@{}lcrrrrrrrrrr@{}}
\toprule
Model ($|O_N|, |O_4|$) & Rule & $O$ & SQ & AWQ & $O{\cap}L$ & $O{\cap}F$ & $L{\cap}F$ & $J$ & In $O_N$ & In $O_4$ & Flips \\
\midrule
\multicolumn{12}{@{}l}{\textit{Per-batch reset (Groups 1--3, $n = 960$ requests per model)}} \\
\multirow{4}{*}{\shortstack[l]{Qwen2.5-1.5B\\(568, 559)}}
 & $N$ & 568 & 548 & 569 & 533 & 559 & 534 & 529 & 529 & 525 & 59 / 86 \\
 & $E$ & 564 & 570 & 568 & 554 & 553 & 564 & 552 & 551 & 549 & 31 / 49 \\
 & $H$ & 568 & 570 & 564 & 565 & 561 & 562 & 561 & 559 & 557 & 14 / 27 \\
 & $G$ & 570 & 570 & 567 & 566 & 564 & 565 & 563 & 560 & 558 & 12 / 21 \\
\midrule
\multirow{4}{*}{\shortstack[l]{Qwen2.5-7B\\(639, 633)}}
 & $N$ & 639 & 632 & 635 & 621 & 627 & 621 & 616 & 616 & 614 & 37 / 47 \\
 & $E$ & 640 & 642 & 645 & 633 & 635 & 639 & 632 & 630 & 627 & 20 / 26 \\
 & $H$ & 638 & 638 & 638 & 632 & 634 & 632 & 630 & 628 & 627 & 16 / 19 \\
 & $G$ & 639 & 637 & 636 & 630 & 632 & 631 & 627 & 624 & 624 & 19 / 26 \\
\midrule
\multirow{4}{*}{\shortstack[l]{Llama-3.1-8B\\(414, 403)}}
 & $N$ & 414 & 463 & 450 & 405 & 408 & 446 & 404 & 404 & 400 & 68 / 126 \\
 & $E$ & 412 & 343 & 352 & 341 & 350 & 340 & 339 & 338 & 332 & 76 / 140 \\
 & $H$ & 488 & 488 & 486 & 485 & 484 & 483 & 482 & 403 & 402 & 10 / 19 \\
 & $G$ & 488 & 488 & 489 & 483 & 486 & 484 & 482 & 402 & 402 & 12 / 19 \\
\midrule
\multicolumn{12}{@{}l}{\textit{Five-batch sequential (Group 1, $n = 320$ requests per model)}} \\
\multirow{4}{*}{\shortstack[l]{Qwen2.5-1.5B\\(191, 170)}}
 & $N$ & 191 & 163 & 181 & 144 & 172 & 136 & 134 & 134 & 128 & 83 / 127 \\
 & $E$ & 190 & 189 & 185 & 173 & 171 & 173 & 165 & 161 & 155 & 47 / 69 \\
 & $H$ & 193 & 195 & 181 & 182 & 172 & 173 & 168 & 167 & 161 & 42 / 55 \\
 & $G$ & 183 & 194 & 181 & 176 & 172 & 175 & 169 & 168 & 163 & 35 / 52 \\
\midrule
\multirow{4}{*}{\shortstack[l]{Qwen2.5-7B\\(211, 194)}}
 & $N$ & 211 & 211 & 214 & 193 & 196 & 194 & 185 & 185 & 177 & 53 / 77 \\
 & $E$ & 209 & 211 & 204 & 195 & 185 & 186 & 178 & 178 & 174 & 58 / 75 \\
 & $H$ & 212 & 217 & 213 & 205 & 197 & 200 & 192 & 187 & 184 & 40 / 57 \\
 & $G$ & 216 & 215 & 211 & 204 & 199 & 199 & 194 & 191 & 188 & 40 / 56 \\
\midrule
\multirow{4}{*}{\shortstack[l]{Llama-3.1-8B\\(177, 167)}}
 & $N$ & 177 & 187 & 187 & 171 & 172 & 178 & 168 & 168 & 163 & 30 / 47 \\
 & $E$ & 175 & 153 & 161 & 150 & 158 & 147 & 146 & 146 & 144 & 34 / 51 \\
 & $H$ & 192 & 192 & 196 & 188 & 189 & 188 & 186 & 173 & 167 & 15 / 25 \\
 & $G$ & 194 & 192 & 197 & 190 & 191 & 189 & 188 & 173 & 166 & 13 / 24 \\
\bottomrule
\end{tabular}
\end{table}

\paragraph{Cross-copy differences in answer margins.}
Let $s_{m,X,i,j}$ denote the signed post-edit margin for rule $m$, copy $X$, request $i$, and prompt $j$, oriented as in Section~\ref{sec:setup-metrics}. For a request set $I$ and a tool copy $X\in\{L,F\}$, we report
\[
  \delta_m(X;I)=\frac{1}{4|I|}\sum_{i\in I}\sum_{j=1}^{4}
  \left|s_{m,X,i,j}-s_{m,O,i,j}\right|.
\]
Each rule uses its own edited original as the reference. A zero gap means the two copies assign the exact same margin to every candidate pair, regardless of whether they favor the correct answer. Table~\ref{tab:margin-gap} reports the gap over all requests on the left. On the right, we check post hoc whether the gap persists on a shared subset with no decision flips. We retain request $i$ if, for each of $N$ and $G$, all four binary decisions on $X$ match that rule's decisions on $O$. The two rules may still disagree with one another.

\begin{table}[htbp]
\caption{\textbf{An unchanged choice can conceal a margin shift.} Mean absolute margin gap from each rule's own edited original, in log probability per token, for the default runs in Table~\ref{tab:main_tools}. Lower values indicate closer cross-copy agreement. The last three columns restrict each row to a common subset of $n$ requests.}
\label{tab:margin-gap}
\centering\small\setlength{\tabcolsep}{3pt}
\begin{tabular*}{\linewidth}{@{\extracolsep{\fill}}llrrrrrrr@{}}
\toprule
&&\multicolumn{4}{c}{All requests}&\multicolumn{3}{c}{No flips under either $N$ or $G$}\\
\cmidrule(lr){3-6}\cmidrule(l){7-9}
Model & Copy & $N$ & $E$ & $H$ & $G$ & $n$ & $N$ & $G$ \\
\midrule
\multicolumn{9}{@{}l}{\textit{Reset, 960 requests per model}} \\
Qwen 1.5B & SQ & 0.514 & 0.286 & 0.139 & 0.137 & 880 & 0.495 & 0.130 \\
 & AWQ & 0.211 & 0.255 & 0.130 & 0.132 & 926 & 0.207 & 0.128 \\
Qwen 7B & SQ & 0.332 & 0.161 & 0.116 & 0.116 & 919 & 0.307 & 0.106 \\
 & AWQ & 0.201 & 0.165 & 0.141 & 0.141 & 925 & 0.185 & 0.128 \\
Llama 8B & SQ & 0.665 & 0.752 & 0.078 & 0.078 & 829 & 0.619 & 0.076 \\
 & AWQ & 0.442 & 0.686 & 0.075 & 0.076 & 858 & 0.425 & 0.075 \\
\midrule
\multicolumn{9}{@{}l}{\textit{Sequential, 320 requests per model}} \\
Qwen 1.5B & SQ & 2.927 & 1.534 & 1.201 & 1.194 & 196 & 2.812 & 1.154 \\
 & AWQ & 1.583 & 1.509 & 1.283 & 1.231 & 257 & 1.519 & 1.199 \\
Qwen 7B & SQ & 1.830 & 1.307 & 1.180 & 1.199 & 249 & 1.683 & 1.113 \\
 & AWQ & 1.614 & 1.679 & 1.334 & 1.329 & 252 & 1.480 & 1.225 \\
Llama 8B & SQ & 0.868 & 0.846 & 0.436 & 0.422 & 277 & 0.843 & 0.394 \\
 & AWQ & 0.674 & 0.710 & 0.429 & 0.423 & 275 & 0.628 & 0.404 \\
\bottomrule
\end{tabular*}

\end{table}

Both $H$ and $G$ reduce the full-sample margin gap relative to $N$ in all twelve comparisons, and the reduction from $N$ to $G$ persists on every common subset. Two additional full-sample checks preserve the ordering between $N$ and $G$ in every row. The first takes the median of per-request mean absolute gaps, and the second replaces each post-edit margin with its shift from the pre-edit margin to account for differences already present before editing.

Prompt totals alone cannot show why a request changes status. A single edit can fail both a write and a neighborhood check, and gains on one request can offset losses on another. For each $N \to G$ transition, Table~\ref{tab:ev-probes} classifies the failing outcome as write only (the original prompt or its first paraphrase), neighborhood only (either neighborhood prompt), or both. For $O\cap L\cap F$, a group of checks fails if any of $O, L, F$ fails a check in that group.
In every row for $O\cap L\cap F$, most newly lost edits fail only on neighborhood prompts. The share is $2/3$ on Qwen2.5-7B under Reset and $7/9$ on Qwen2.5-7B under sequential editing. On Llama-3.1-8B under Reset and Qwen2.5-1.5B under sequential editing, all $4/4$ losses are of this kind, as are $1/1$ on Llama-3.1-8B under sequential editing. The same majority holds for $L$ and $F$ individually, including $18/18$ losses on $F$ for sequential editing on Qwen2.5-7B. On Llama-3.1-8B under sequential editing, the losses on $F$ include $1$ write-only, $2$ neighborhood-only and $0$ mixed failures.
Which checks account for the gains? On Llama-3.1-8B, most gains in all three columns ($O\cap L\cap F$, $L$ and $F$) come from edits for which $N$ failed only the write checks. Under Reset, $78$ of the $82$ gains in $O\cap L\cap F$ previously failed only the write checks and $4$ only the neighborhood checks. This breakdown locates the failed prompts. The $+1/+77$ decomposition in Table~\ref{tab:ev-paired} instead groups requests by which methods succeeded on the original model.
On both Qwen models, most gains under sequential editing come from neighborhood-only failures in all three columns. Under Reset the split is closer, with more neighborhood-only cases on $F$. The sequential run on Qwen2.5-7B shows how the count on a single copy can fall while joint success rises. On $F$, $G$ gains $15$ requests ($2$ write-only, $12$ neighborhood-only and $1$ mixed) and loses $18$, all on neighborhood prompts. The total falls ($214 \to 211$). Across all three versions, joint success rises ($185 \to 194$) with $18$ gains and $9$ losses.

\begin{table}[t]
\centering
\caption{Request-level failure-site classification of $N \to G$ transitions on three-representation joint success ($O\cap L\cap F$) and standalone $L$ and $F$. Each triplet reports mutually exclusive counts of write-only / neighborhood-only / both-failed requests summing to total gains or losses. Gained requests are classified by their failing side(s) under $N$ and lost requests by their failing side(s) under $G$. Under $O\cap L\cap F$, a side counts as failed if any of $O, L, F$ fails that probe group.}
\label{tab:ev-probes}
\vspace{4pt}
\footnotesize
\setlength{\tabcolsep}{4.0pt}
\begin{tabular}{@{}lcccccc@{}}
\toprule
 & \multicolumn{2}{c}{Joint $O{\cap}L{\cap}F$} & \multicolumn{2}{c}{Standalone $L$} & \multicolumn{2}{c}{Standalone $F$} \\
\cmidrule(lr){2-3}\cmidrule(lr){4-5}\cmidrule(lr){6-7}
Model & Gain (w/n/b) & Loss (w/n/b) & Gain (w/n/b) & Loss (w/n/b) & Gain (w/n/b) & Loss (w/n/b) \\
\midrule
\multicolumn{7}{@{}l}{\textit{Per-batch reset ($n = 960$)}} \\
Qwen2.5-1.5B & 22 / 13 / 1 & 0 / 2 / 0 & 23 / 10 / 1 & 2 / 10 / 0 &  2 /  3 / 0 & 1 /  6 / 0 \\
Qwen2.5-7B   &  8 /  6 / 0 & 1 / 2 / 0 &  7 /  5 / 0 & 0 /  7 / 0 &  2 /  5 / 0 & 1 /  5 / 0 \\
Llama-3.1-8B & 78 /  4 / 0 & 0 / 4 / 0 & 28 /  2 / 0 & 1 /  4 / 0 & 42 /  3 / 0 & 0 /  6 / 0 \\
\midrule
\multicolumn{7}{@{}l}{\textit{Five-batch sequential ($n = 320$)}} \\
Qwen2.5-1.5B &  4 / 34 / 1 & 0 / 4 / 0 &  7 / 38 / 2 & 0 / 16 / 0 &  0 / 12 / 0 & 1 / 11 / 0 \\
Qwen2.5-7B   &  3 / 15 / 0 & 2 / 7 / 0 &  1 / 20 / 0 & 1 / 15 / 1 &  2 / 12 / 1 & 0 / 18 / 0 \\
Llama-3.1-8B & 18 /  3 / 0 & 0 / 1 / 0 &  7 /  2 / 0 & 1 /  3 / 0 & 10 /  3 / 0 & 1 /  2 / 0 \\
\bottomrule
\end{tabular}
\end{table}

\subsection{Pairwise Start Decomposition and Bidirectional Swaps}
\label{app:robustness-paired}

A change of coordinates can affect which requests pass on the original as well as which successes survive on the copies. To separate these effects, let $A$ and $B$ denote two choices of working coordinates. Write $O_A, O_B$ for their success sets on the original and $J_A \subseteq O_A$ and $J_B \subseteq O_B$ for their joint successes. They agree on the original successes in $C_{AB} = O_A \cap O_B$, a set that can differ from either $O_N$ or $O_4$. The difference in joint success counts satisfies
\begin{equation}
\label{eq:ev-decomp}
|J_B| - |J_A|
= \bigl(|(J_B \setminus J_A) \cap C_{AB}| - |(J_A \setminus J_B) \cap C_{AB}|\bigr)
  + \bigl(|J_B \setminus O_A| - |J_A \setminus O_B|\bigr).
\end{equation}
Table~\ref{tab:ev-paired} applies~\eqref{eq:ev-decomp} to $N \to G$ and $H \to G$. It also reports the net change on $O_N$ and gains and losses on $F$ alone. Consider $N \to G$ under Reset on Llama-3.1-8B. Among the $|C_{NG}| = 404$ shared original successes, $2$ recoveries and $1$ loss give a net change of $+1$. The original success sets differ on the remaining transitions. Here $80$ gains outside $O_N$ and $3$ losses in $O_N \setminus O_G$ contribute $+77$. Together these terms explain how joint success can increase by $+78$ while retention on $O_N$ falls by two ($-2$, or $404 \to 402$ out of $414$).
For both Qwen models, most edits recovered by $N \to G$ among shared original successes had failed only on $L$. Under Reset the fractions are $30/33$ and $8/11$, with $0$ losses specific to $L$. Under sequential editing they are $31/38$ and $8/15$, with $0$ and $2$ such losses. The comparison $E \to G$ depends on the model. On Qwen2.5-7B under Reset, $E$ leads $G$. The switch adds $3$ joint successes and loses $8$ overall. The net change is $-4$ among the $636$ requests that both rules passed on the original. On Llama-3.1-8B under Reset, $G$ outperforms $E$ by $150$ gains against $7$ losses. The net changes are $+71$ among $405$ shared original successes and $+72$ elsewhere. Even when the net difference for $H \to G$ is close to zero, the requests that pass can change.
Both rules use the current RMSNorm gain $\gamma$ (Appendix~\ref{app:protocol-editors}). Under sequential editing the numbers of joint successes gained and lost are $7/6$, $12/10$ and $4/2$ for the three models, respectively. On $F$ alone they are $11/11$, $8/10$ and $4/3$. Our strict margin rule counts ties as failures. To see how often this matters for $N \to G$, we count gains and losses where the failing rule's minimum margin is exactly $0$. The counts are $10/2$, $2/1$ and $10/2$ under Reset and $4/0$, $1/1$ and $2/0$ under sequential editing. These numbers identify ties without explaining what caused them.

\begin{table}[t]
\centering
\caption{Pairwise bidirectional transitions (gained / lost, with net change in parentheses) on $O\cap L\cap F$ for the core contrasts $N\to G$ and $H\to G$, decomposed via~\eqref{eq:ev-decomp} on each pair's shared original-success set $C_{AB} = O_A \cap O_B$, alongside net change inside fixed $O_N$ and standalone-$F$ bidirectional swaps across all requests.}
\label{tab:ev-paired}
\vspace{4pt}
\footnotesize
\setlength{\tabcolsep}{4.0pt}
\begin{tabular}{@{}llrr@{\hspace{7pt}}rr@{\hspace{7pt}}rr@{}}
\toprule
Model & Pair & All G/L (net) & $|C_{AB}|$ & Shared-$O$ G/L (net) & Diff-start G/L (net) & Fix $O_N$ & $F$ G/L \\
\midrule
\multicolumn{8}{@{}l}{\textit{Per-batch reset ($n = 960$)}} \\
\multirow{2}{*}{Qwen2.5-1.5B}
 & $N{\to}G$ & 36 / 2 ($+34$) & 563 & 33 / 1 ($+32$) &  3 / 1 ($+2$)  & $+31$ &  5 / 7 \\
 & $H{\to}G$ &  2 / 0 ($+2$)  & 565 &  1 / 0 ($+1$)  &  1 / 0 ($+1$)  & $+1$  &  5 / 2 \\
\multirow{2}{*}{Qwen2.5-7B}
 & $N{\to}G$ & 14 / 3 ($+11$) & 635 & 11 / 1 ($+10$) &  3 / 2 ($+1$)  & $+8$  &  7 / 6 \\
 & $H{\to}G$ &  1 / 4 ($-3$)  & 637 &  1 / 3 ($-2$)  &  0 / 1 ($-1$)  & $-4$  &  1 / 3 \\
\multirow{2}{*}{Llama-3.1-8B}
 & $N{\to}G$ & 82 / 4 ($+78$) & 404 &  2 / 1 ($+1$)  & 80 / 3 ($+77$) & $-2$  & 45 / 6 \\
 & $H{\to}G$ &  1 / 1 ($0$)   & 486 &  1 / 1 ($0$)   &  0 / 0 ($0$)   & $-1$  &  5 / 2 \\
\midrule
\multicolumn{8}{@{}l}{\textit{Five-batch sequential ($n = 320$)}} \\
\multirow{2}{*}{Qwen2.5-1.5B}
 & $N{\to}G$ & 39 / 4 ($+35$) & 176 & 38 / 0 ($+38$) &  1 / 4 ($-3$)  & $+34$ & 12 / 12 \\
 & $H{\to}G$ &  7 / 6 ($+1$)  & 178 &  5 / 3 ($+2$)  &  2 / 3 ($-1$)  & $+1$  & 11 / 11 \\
\multirow{2}{*}{Qwen2.5-7B}
 & $N{\to}G$ & 18 / 9 ($+9$)  & 203 & 15 / 5 ($+10$) &  3 / 4 ($-1$)  & $+6$  & 15 / 18 \\
 & $H{\to}G$ & 12 / 10 ($+2$) & 208 &  9 / 8 ($+1$)  &  3 / 2 ($+1$)  & $+4$  &  8 / 10 \\
\multirow{2}{*}{Llama-3.1-8B}
 & $N{\to}G$ & 21 / 1 ($+20$) & 174 &  6 / 0 ($+6$)  & 15 / 1 ($+14$) & $+5$  & 13 / 3 \\
 & $H{\to}G$ &  4 / 2 ($+2$)  & 191 &  3 / 2 ($+1$)  &  1 / 0 ($+1$)  & $0$   &  4 / 3 \\
\bottomrule
\end{tabular}
\end{table}

\subsection{Cohort Consistency and Post-Hoc Margin Sensitivity}
\label{app:robustness-sens}

To see how the gains under Reset vary across requests, we report results for the $960$ requests by cohort (Groups~1--3, $320$ disjoint requests each, Table~\ref{tab:ev-groups}). On Qwen2.5-1.5B, retention among shared original successes increases in every group ($+9$, $+8$ and $+15$). On Qwen2.5-7B, native editing already retains nearly all of $O_N$ in Group~1 ($215/216$ among the $320$ requests). The change in joint success is small ($G{-}N = -1$) and the net change on shared original successes is $0$ ($0/215$).
On Qwen2.5-7B, most of the pooled gain for $G{-}N$ thus comes from Groups~2--3 ($+9$ and $+3$). In Group~3, $H$ leads $G$ by $3$ requests ($G{-}H = -3$). On Llama-3.1-8B, each cohort shows an overall gain ($+24/+28/+26$), yet among requests that both rules passed on the original the net changes are $-1$, $+2$ and $0$. The change in which requests pass on the original therefore recurs across cohorts.

\begin{table}[t]
\centering
\caption{Per-group reset breakdown across the three disjoint 320-request cohorts (Groups 1--3, five 64-request batches each). Columns report $O\cap L\cap F$ counts for $N, E, H, G$, net differences $G{-}N$ and $G{-}H$, shared-start net retention on $C_{NG} = O_N \cap O_G$, and survival inside each cohort's fixed native start $O_N$.}
\label{tab:ev-groups}
\vspace{4pt}
\footnotesize
\setlength{\tabcolsep}{4.6pt}
\begin{tabular}{@{}lcrrrrrrrc@{}}
\toprule
Model & Grp & $N$ & $E$ & $H$ & $G$ & $G{-}N$ & $G{-}H$ & Shared-$O$ ($N{\to}G$) & Fix $O_N$ ($N{\to}G / |O_N|$) \\
\midrule
\multirow{3}{*}{Qwen2.5-1.5B}
 & 1 & 184 & 190 & 192 & 193 & $+9$  & $+1$ & $+9$ / 194  & $184{\to}193$ / 194 \\
 & 2 & 180 & 186 & 189 & 189 & $+9$  & $0$  & $+8$ / 189  & $180{\to}188$ / 190 \\
 & 3 & 165 & 176 & 180 & 181 & $+16$ & $+1$ & $+15$ / 180 & $165{\to}179$ / 184 \\
\midrule
\multirow{3}{*}{Qwen2.5-7B}
 & 1 & 215 & 215 & 214 & 214 & $-1$  & $0$  & $0$ / 215   & $215{\to}214$ / 216 \\
 & 2 & 211 & 223 & 220 & 220 & $+9$  & $0$  & $+7$ / 221  & $211{\to}218$ / 222 \\
 & 3 & 190 & 194 & 196 & 193 & $+3$  & $-3$ & $+3$ / 199  & $190{\to}192$ / 201 \\
\midrule
\multirow{3}{*}{Llama-3.1-8B}
 & 1 & 151 & 127 & 176 & 175 & $+24$ & $-1$ & $-1$ / 151  & $151{\to}150$ / 153 \\
 & 2 & 129 & 110 & 156 & 157 & $+28$ & $+1$ & $+2$ / 131  & $129{\to}130$ / 133 \\
 & 3 & 124 & 102 & 150 & 150 & $+26$ & $0$  & $0$ / 122   & $124{\to}122$ / 128 \\
\bottomrule
\end{tabular}
\end{table}

We assess the sensitivity of net changes in $O\cap L\cap F$ in three post hoc checks (Table~\ref{tab:ev-sensitivity}). First, we restrict the analysis to requests with identical binary decisions on $O, L, F$ before editing. Small differences in BF16 margins can remain (Table~\ref{tab:protocol-preedit}). Second, we omit one batch of $64$ requests at a time and report the leave-one-batch-out (LOBO) range. For sequential editing we regroup the final $320$ outcomes by the batch in which each request was edited. We do not rerun a shorter sequence. Third, we take the smallest post-edit margin over all three versions and four prompts for each request. Holding the scores fixed, we vary the threshold $\varepsilon$ over every exact breakpoint in $[0, 0.1]$.

The gain in joint success for $N \to G$ persists in all six settings. It remains positive on the subsets matched before editing, after omitting any one batch and at every breakpoint in $[0, 0.1]$. The first breakpoint is $0.015625$, so $\varepsilon = 0.01$ gives exactly the same results as $\varepsilon = 0$. The difference for $E \to G$ also retains its sign throughout $[0, 0.1]$ and under LOBO. On Qwen2.5-7B with batch resets it stays negative ($[-5, -1]$ over $[0, 0.1]$ and $[-6, -3]$ under LOBO).
For $H \to G$, the exact breakpoints distinguish a change of sign from a departure from an initial tie. On Qwen2.5-1.5B, $H \to G$ changes sign at $\varepsilon = 0.0625$ ($+2 \to +1 \to -1$ with resets and $+1 \to -1$ in sequential editing). With resets on Llama-3.1-8B, the difference starts at $0$ ($\varepsilon = 0$) and falls to $-1$ at $\varepsilon = 0.015625$. It returns to $0$ at $0.0277$, drops to $-1$ at $0.0710$ and reaches $+1$ at $0.09375$.

\begin{table}[t]
\centering
\caption{Post-hoc sensitivity checks on $O\cap L\cap F$ net differences for $N{\to}G$ and $H{\to}G$, reporting the pre-edit-matched subset net (with subset size shown per block), the leave-one-batch-out (LOBO) range (regrouped by source batch in sequential runs without retraining), the exact min--max range across every breakpoint in $[0, 0.1]$, and the earliest zero event (sign reversal across zero vs.\ leaving an initial $0$, with --- indicating constant sign throughout $[0, 0.1]$).}
\label{tab:ev-sensitivity}
\vspace{4pt}
\footnotesize
\setlength{\tabcolsep}{4.8pt}
\begin{tabular}{@{}llrrrrc@{}}
\toprule
Model (pre-match) & Pair & $\varepsilon{=}0$ & Pre-match & LOBO range & Exact $[0, 0.1]$ & Zero event \\
\midrule
\multicolumn{7}{@{}l}{\textit{Per-batch reset ($n = 960$, 15 batches of 64)}} \\
\multirow{2}{*}{Qwen2.5-1.5B (935)}
 & $N{\to}G$ & $+34$ & $+33$ & $[+28, +34]$ & $[+33, +34]$ & --- \\
 & $H{\to}G$ & $+2$  & $+2$  & $[+1, +2]$   & $[-1, +2]$   & cross $0.0625$ \\
\multirow{2}{*}{Qwen2.5-7B (948)}
 & $N{\to}G$ & $+11$ & $+10$ & $[+6, +12]$  & $[+9, +12]$  & --- \\
 & $H{\to}G$ & $-3$  & $-4$  & $[-4, -1]$   & $[-3, -1]$   & --- \\
\multirow{2}{*}{Llama-3.1-8B (950)}
 & $N{\to}G$ & $+78$ & $+77$ & $[+69, +77]$ & $[+77, +80]$ & --- \\
 & $H{\to}G$ & $0$   & $0$   & $[-1, +1]$   & $[-1, +1]$   & leave $0$ ($0.015625$) \\
\midrule
\multicolumn{7}{@{}l}{\textit{Five-batch sequential ($n = 320$, 5 batches of 64)}} \\
\multirow{2}{*}{Qwen2.5-1.5B (313)}
 & $N{\to}G$ & $+35$ & $+34$ & $[+25, +31]$ & $[+35, +35]$ & --- \\
 & $H{\to}G$ & $+1$  & $+1$  & $[-1, +2]$   & $[-1, +1]$   & cross $0.0625$ \\
\multirow{2}{*}{Qwen2.5-7B (315)}
 & $N{\to}G$ & $+9$  & $+9$  & $[+5, +8]$   & $[+9, +12]$  & --- \\
 & $H{\to}G$ & $+2$  & $+2$  & $[-1, +4]$   & $[+2, +6]$   & --- \\
\multirow{2}{*}{Llama-3.1-8B (317)}
 & $N{\to}G$ & $+20$ & $+20$ & $[+12, +19]$ & $[+19, +20]$ & --- \\
 & $H{\to}G$ & $+2$  & $+2$  & $[+1, +3]$   & $[+2, +4]$   & --- \\
\bottomrule
\end{tabular}
\end{table}

\subsection{Sequential Batch-Order Sensitivity}
\label{app:robustness-order}

To test whether sequential edits depend on batch order, we moved the last batch to the front on MIT-AWQ ($F$), changing $(1,2,3,4,5)$ to $(5,1,2,3,4)$. We repeated all five rounds from an empty history with the same initial projector and scored Group~1 ($n = 320$) after the last round. We tested only $N$ and $E$. When taking intersections, we kept $O$ and $L$ in their original order.
Moving batch~5 to the front changes at least one decision on $50$--$67$ of $320$ requests (Table~\ref{tab:ev-order}). Counting each direction separately gives $10$ to $27$ changes in pass status per direction. The reordered runs gain $13$--$27$ successes and lose $10$--$22$. On Qwen2.5-7B, $N$ gives the same total in both orders ($214 \to 214$) because $21$ gains offset $21$ losses. In that run, $61$ requests change at least one decision. Reusing Group~1 holds the requests fixed as their order changes. In SPHERE, edited weights, the accumulated key history, soft attenuation and the targets fitted in each round all contribute to the trajectory.

\begin{table}[t]
\centering
\caption{Sequential batch-order sensitivity on MIT-AWQ ($F$, Group 1, $n = 320$, $N$ and $E$ only), based on full five-round re-execution from an empty history under schedule $(5,1,2,3,4)$ versus natural $(1,2,3,4,5)$ evaluated after round~5. $F$ G/L and Any-flip compare the two schedules on standalone $F$, whereas $O\cap F$ and $O\cap L\cap F$ hold $O$ and $L$ in natural order.}
\label{tab:ev-order}
\vspace{4pt}
\footnotesize
\setlength{\tabcolsep}{4.8pt}
\begin{tabular}{@{}lcrrrrr@{}}
\toprule
Model & Frm & $F$ (Nat${\to}$Swap) & $F$ G/L (net) & $F$ Any-flip & $O{\cap}F$ (Nat${\to}$Swap) & $O{\cap}L{\cap}F$ (Nat${\to}$Swap) \\
\midrule
Qwen2.5-1.5B & $N$ & $181{\to}192$ & 21 / 10 ($+11$) & 52 & $172{\to}175$ & $134{\to}136$ \\
Qwen2.5-1.5B & $E$ & $185{\to}176$ & 13 / 22 ($-9$)  & 50 & $171{\to}161$ & $165{\to}155$ \\
Qwen2.5-7B   & $N$ & $214{\to}214$ & 21 / 21 ($0$)   & 61 & $196{\to}196$ & $185{\to}186$ \\
Qwen2.5-7B   & $E$ & $204{\to}209$ & 27 / 22 ($+5$)  & 67 & $185{\to}192$ & $178{\to}183$ \\
Llama-3.1-8B & $N$ & $187{\to}183$ & 18 / 22 ($-4$)  & 54 & $172{\to}158$ & $168{\to}156$ \\
Llama-3.1-8B & $E$ & $161{\to}162$ & 18 / 17 ($+1$)  & 56 & $158{\to}148$ & $146{\to}136$ \\
\bottomrule
\end{tabular}
\end{table}

\section{Measured Runtime, GPU Event Timings, and Memory Cost}
\label{app:runtime}

The solver updates only the BF16 down projections $D$ and leaves the model architecture unchanged. The cost of aligning coordinates has two parts, preparation and work per edit. For a given copy, compatible frames can share the background second moment $C$. Under Reset, $H$ also reuses the eigendecomposition of $E$ with cutoff $\tau / a_{\ell, X}^2$. For each new frame we compute the multipliers $B$, transform the moment ($C^* = B C B$) and construct the spectral projector. Table~\ref{tab:ev-runtime-prep} includes the cost for $N, E, G$ in the preparation time for each copy under Reset. In sequential editing each frame is built separately before round~1 (Table~\ref{tab:ev-runtime-seq}).
During editing we map the keys ($K^* = B K$), accumulate their outer products in sequential runs and map the update back ($\Delta D = \Delta D^* B$) before casting to BF16. We report elapsed time in seconds unless an entry is labeled as a CUDA event measurement. The timing intervals for individual stages do not form an additive breakdown. We report shared preparation costs once per copy. For relative compute times we compare runs on the same copy in the same session and on the same device, with no other jobs sharing the GPU.

For Qwen2.5-7B and Llama-3.1-8B, Tables~\ref{tab:ev-runtime-prep} and~\ref{tab:ev-runtime-reset} separate the shared preparation cost from the cost per reset batch ($64$ requests, layers 4--8). On the original Qwen2.5-7B model $O$, we reused $N$ and $E$ scores for Groups~1--2. We excluded the time to reconstruct diagnostics from the editing times. For this model and representation, only the $5$ batches in Group~3 have paired timings for all four frames. The other five rows cover all $15$ batches in Groups~1--3.
Across all six rows, $G$ and $E$ add $9.2$--$9.9$~ms of GPU mapping and BF16 writeback time per batch over $N$ (as does $H$ on five rows), whereas $H$ on Qwen2.5-7B $O$ adds $13.0$~ms ($27.3$ vs.\ $14.3$~ms). Rounded to $0.01$~GiB, peak batch GPU memory increases by $0.11$--$0.13$~GiB across $E, H, G$ ($+0.13$~GiB on Qwen2.5-7B and $+0.11$--$0.12$~GiB on Llama-3.1-8B, or about $0.3\%$--$0.5\%$ of $N$'s peak). Evaluation wall time stays steady across all frames and representations at $0.63$--$0.66$~s on Qwen2.5-7B and $0.44$--$0.48$~s on Llama-3.1-8B.
The $-9.2\%$ to $+7.7\%$ change reported in the main text compares $G$ with $N$ in the six matched Reset runs on Qwen2.5-7B and Llama-3.1-8B. The endpoints correspond to Qwen2.5-7B $L$ and Llama-3.1-8B $O$. With the same comparison, $E$ ranges from $-14.0\%$ to $+4.2\%$ and $H$ from $-9.0\%$ to $+7.7\%$. We used a single fixed execution order. Cache state, clock frequency and temperature can affect batch times, so a negative difference alone does not establish a speedup.

We ran the Qwen2.5-1.5B reset experiments locally, pacing the runs to limit heating while other CPU jobs were active. Rule $H$ reused the eigendecomposition from $E$. Collecting background statistics took $43.7$, $344.2$ and $332.3$~s on $(O, L, F)$, respectively. CPU eigendecomposition took $272.9$--$509.6$~s across $(N, E, G)$ and $(O, L, F)$. Across the four frames, computation per batch took $10.15$--$10.60$~s on $O$ and $4.66$--$5.44$~s on $(L, F)$. Evaluation took $3.28$--$3.53$~s across $(O, L, F)$, and rounded peak memory ranged from $3.97$ to $4.33$~GiB. Given the temperature controls and concurrent jobs, we omit overhead ratios and timings by phase for the Qwen2.5-1.5B reset runs.

\begin{table}[t]
\centering
\caption{One-time shared reset preparation per representation on Qwen2.5-7B and Llama-3.1-8B in $O/L/F$ order (wall-clock seconds for WT103 $400 \times 512$ moment collection, FP64 spectral decomposition, and total setup including ancillary initialization, plus spectral peak GPU memory). Preparation is shared across compatible runs on each representation and cannot be charged to a single method or summed with per-batch timings.}
\label{tab:ev-runtime-prep}
\vspace{4pt}
\footnotesize
\setlength{\tabcolsep}{4.5pt}
\begin{tabular}{@{}lcccc@{}}
\toprule
Model & Moments (s) & Spectral (s) & Prep total (s) & Spectral peak (GiB) \\
      & ($O/L/F$)   & ($O/L/F$)    & ($O/L/F$)      & ($O/L/F$) \\
\midrule
Qwen2.5-7B   & 50.98/51.67/50.94 & 160.35/162.74/161.27 & 212.59/236.82/234.75 & 39.14/44.56/40.95 \\
Llama-3.1-8B & 14.12/12.49/13.89 & 149.16/149.98/150.17 & 164.72/191.42/195.07 & 25.90/25.94/25.94 \\
\bottomrule
\end{tabular}
\end{table}

\begin{table}[t]
\centering
\caption{Matched per-batch reset editing cost ($64$ requests, $5$ layers) on Qwen2.5-7B and Llama-3.1-8B in $N/E/H/G$ order (and $E/H/G$ for relative compute change vs.\ $N$). Solve and Map+BF16 report CUDA GPU event times summed over layers 4--8 and averaged across paired batches (overlapping with compute wall time), while Peak gives maximum batch memory (rounded to $0.01$~GiB) for $N$ vs.\ $E$--$G$. Negative shifts under a fixed execution order do not demonstrate speedup.}
\label{tab:ev-runtime-reset}
\vspace{4pt}
\footnotesize
\setlength{\tabcolsep}{4.0pt}
\begin{tabular}{@{}lccccc@{}}
\toprule
Rep.\ (batches) & Compute (s) & $\Delta$ vs.\ $N$ (\%) & Solve GPU (ms) & Map+BF16 (ms) & Peak (GiB) \\
                & ($N/E/H/G$) & ($E/H/G$)              & ($N/E/H/G$)    & ($N/E/H/G$)   & ($N$ / $E$--$G$) \\
\midrule
\multicolumn{6}{@{}l}{\textit{Qwen2.5-7B}} \\
$O$ (5)  & 0.35/0.37/0.37/0.37 & $+4.2/+5.8/+5.5$  &  60.3/62.5/65.9/69.2  & 14.3/24.1/27.3/24.2 & 32.84 / 32.97 \\
$L$ (15) & 0.44/0.38/0.40/0.40 & $-14.0/-9.0/-9.2$ & 141.8/72.1/91.8/92.6  & 14.3/24.2/24.2/24.2 & 38.25 / 38.38 \\
$F$ (15) & 0.40/0.39/0.40/0.40 & $-4.9/-0.2/-0.5$  & 102.9/72.4/92.8/92.2  & 14.3/24.2/24.2/24.2 & 34.66 / 34.79 \\
\midrule
\multicolumn{6}{@{}l}{\textit{Llama-3.1-8B}} \\
$O$ (15) & 0.38/0.39/0.40/0.41 & $+2.3/+7.0/+7.7$  & 183.7/183.1/199.7/203.2 & 12.4/21.6/21.6/21.6 & 22.80 / 22.91--22.92 \\
$L$ (15) & 0.38/0.39/0.40/0.40 & $+2.7/+7.7/+6.8$  & 181.7/181.9/201.0/197.3 & 12.4/21.7/21.7/21.7 & 22.85 / 22.96 \\
$F$ (15) & 0.39/0.38/0.40/0.41 & $-1.8/+3.7/+5.0$  & 192.0/176.1/196.9/202.4 & 12.3/21.6/21.6/21.6 & 22.84 / 22.95 \\
\bottomrule
\end{tabular}
\end{table}

Table~\ref{tab:ev-runtime-seq} reports time and memory for five successive batches in their original order (SPHERE, Group~1, $320$ requests). The totals include target optimization, writeback, cumulative evaluation and saving. They exclude the initial preparation of the projector. We did not time the solve and writeback separately. Dashes indicate missing logs or sessions that could not be compared. On Qwen2.5-1.5B, other jobs ran concurrently on all three representations, and the background log for $F$ covered only the primary process.
On Qwen2.5-7B, the nine natural-order $N, E, G$ runs shown here (together with the two $F$ order-swap runs) reused prior trajectories whose upfront stages were logged differently. Because $H$ ran separately and its tail on $F$ overlapped subsequent task loading, same-session ratios are available only for $E$ on $(O, L, F)$ and $G$ on $L$. On Llama-3.1-8B, $O$ ran on one host while $L$ and $F$ ran independently on separate GPUs of another host, keeping every ratio strictly within-representation without cross-host comparison.
Across all thirteen matched same-session comparisons in Table~\ref{tab:ev-runtime-seq}, the change in five-round wall time ranges from $-4.3\%$ (Llama-3.1-8B $L$, $H$) to $+5.0\%$ (Qwen2.5-7B $L$, $E$) relative to $N$. Specifically, $G$ spans $-3.9\%$ (Llama-3.1-8B $L$) to $+3.5\%$ (Qwen2.5-7B $L$), while on Llama-3.1-8B $O$ the time for $H$ remains essentially unchanged ($+0.0\%$ at rounded $830$~s). Rounded to $0.1$~GiB, reported peak allocated memory matches across all four frames within each model ($6.6$, $31.1$, and $25.7$~GiB).

\begin{table}[t]
\centering
\caption{Measured wall-clock time and peak allocated GPU memory in natural-order five-batch sequential editing (SPHERE path, Group 1, 320 requests). Five-round totals exclude upfront projection preparation, and peak allocated memory (rounded to $0.1$~GiB) matches across $N, E, H, G$ in every row. Dashes (---) mark missing logs or non-comparable sessions. $^*$Primary logged process only under multi-process concurrency.}
\label{tab:ev-runtime-seq}
\vspace{4pt}
\footnotesize
\setlength{\tabcolsep}{4.8pt}
\begin{tabular}{@{}llrrrrr@{}}
\toprule
Model & Rep. & Bg  & Proj.\ prep (s) & 5-round (s) & Peak  & 5-round $\Delta$ vs.\ $N$ (\%) \\
      &      & (s) & ($N/E/H/G$)     & ($N/E/H/G$) & (GiB) & ($E/H/G$) \\
\midrule
Qwen2.5-1.5B & $O$ & 105.5     & 74/84/98/141    & 762/791/798/778 & 6.6  & --- / --- / --- \\
Qwen2.5-1.5B & $L$ & 136.8     & 92/102/100/133  & 775/761/777/791 & 6.6  & --- / --- / --- \\
Qwen2.5-1.5B & $F$ & 133.8$^*$ & 134/101/101/84  & 808/835/784/777 & 6.6  & --- / --- / --- \\
\midrule
Qwen2.5-7B   & $O$ & ---       & ---/---/820/--- & 751/754/871/778 & 31.1 & $+0.4$ / --- / --- \\
Qwen2.5-7B   & $L$ & ---       & ---/---/816/--- & 807/847/868/835 & 31.1 & $+5.0$ / --- / $+3.5$ \\
Qwen2.5-7B   & $F$ & ---       & ---/---/825/--- & 827/829/874/795 & 31.1 & $+0.2$ / --- / --- \\
\midrule
Llama-3.1-8B & $O$ & 70.5      & 356/372/366/369 & 830/843/830/825 & 25.7 & $+1.6$ / $+0.0$ / $-0.6$ \\
Llama-3.1-8B & $L$ & 86.0      & 358/377/373/375 & 867/853/830/833 & 25.7 & $-1.6$ / $-4.3$ / $-3.9$ \\
Llama-3.1-8B & $F$ & 95.1      & 361/376/373/373 & 848/863/828/829 & 25.7 & $+1.8$ / $-2.4$ / $-2.2$ \\
\bottomrule
\end{tabular}
\end{table}

\section{Cross-Editor Comparison Under Controlled Intermediate Scaling}
\label{app:legacy}

An earlier experiment tested sensitivity to the choice of coordinates in the original implementations of four editors (Table~\ref{tab:ev-legacy}). We rescaled only the intermediate channels ($S$). We compared the original checkpoint ($O$) with a power-of-two SmoothQuant-style copy ($D$) and an AWQ-style copy ($A$). For the latter we divided each channel's mean absolute activation by the geometric mean for its layer, took the square root and clipped the result to $[1/16, 16]$. We calibrated both sets of scales on 24 RACE passages \citep{lai2017race} and held the gate projections and RMSNorm gains fixed.
For each editor we compare Native ($N$) and Mid-Balance ($E$) on the same $320$ CounterFact requests, in five batches of $64$. We require all four checks to pass and evaluate both per-batch reset and sequential editing. The implementations differ in model, edited layers, precision and calibration. Two share a projected update rule through their common AlphaEdit base. \textbf{AlphaEdit} (\texttt{b84624f4}, \citealp{fang2025alphaedit}) edits layers 4--8 of \textbf{Meta-Llama-3-8B-Instruct}. The main study uses Llama-3.1-8B-Instruct. This earlier run uses FP32 with a BF16 rescaling round trip, the authors' second moments, $\tau = 0.02$, $\lambda = 10$ and the upstream Llama-3 settings.
The other three editors run on Qwen2.5-7B-Instruct.
\textbf{CrispEdit} (\texttt{09035f16}, \citealp{ikram2026crispedit}) edits layers 15--19 in BF16 (learning rate $5 \times 10^{-4}$, $25$ steps, minibatch $32$, energy threshold $0.99$) with November 2023 English Wikipedia calibration, an external input-scaling wrapper, and the upstream sequential cache.
\textbf{AdaPE} (\texttt{fab2a1f5}, \citealp{qian2026adape}) edits layers 4--8 in FP32, replacing Wikipedia statistics with precomputed FP64 WikiText-103 moments over $204{,}800$ tokens \citep{merity2017pointer} while keeping the upstream kernel and context generator.
\textbf{SPHERE} (\texttt{0c28c000}, \citealp{liu2026sphere}) builds on AlphaEdit ($\alpha = \beta = 0.5$) and edits layers 4--8 using BF16 weights and FP32 computation. It estimates WikiText-103 moments separately on each version and fits targets in every round. These earlier experiments used a separate calibration for $S$ alone. They did not include upstream scaling $T$, rules $H$ and $G$ or the full preprocessing pipelines $L/F$. We tested CrispEdit and AdaPE on one checkpoint each. We therefore report these scales and counts separately from those in Appendix~\ref{app:protocol-controlled} and Section~\ref{sec:tools}.

\begin{table}[t]
\centering
\caption{Four authors' original implementations under archived controlled intermediate-channel ($S$-only) rescaling comparing original $O$, power-of-two SmoothQuant-style $D$, and geometric-mean-normalized AWQ-style $A$ ($320$ paired CounterFact requests per row, Native $N \to$ Mid-Balance $E$ only). The left $O$ count is $|O_N|$, while $E$ in $O_N$ counts three-way ($O\cap D\cap A$) successes of $E$ inside fixed $O_N$, and $A$ G/L reports bidirectional gained / lost requests on standalone $A$. AlphaEdit uses Meta-Llama-3-8B-Instruct, distinct from Llama-3.1-8B-Instruct.}
\label{tab:ev-legacy}
\vspace{4pt}
\footnotesize
\setlength{\tabcolsep}{3.6pt}
\begin{tabular}{@{}lllrrrrrr@{}}
\toprule
Editor & Checkpoint & Schedule & $O$ ($N{\to}E$) & $D$ ($N{\to}E$) & $A$ ($N{\to}E$) & $O{\cap}D{\cap}A$ & $E$ in $O_N$ & $A$ G/L \\
\midrule
AlphaEdit & Meta-Llama-3-8B & Reset      & $198{\to}198$ & $73{\to}198$  & $200{\to}198$ & $71{\to}197$  & 197 & 0 / 2 \\
CrispEdit & Qwen2.5-7B      & Reset      & $46{\to}48$   & $36{\to}48$   & $45{\to}45$   & $22{\to}44$   & 43  & 3 / 3 \\
AdaPE     & Qwen2.5-7B      & Reset      & $226{\to}226$ & $226{\to}226$ & $226{\to}227$ & $226{\to}226$ & 226 & 1 / 0 \\
SPHERE    & Qwen2.5-7B      & Reset      & $220{\to}222$ & $223{\to}222$ & $223{\to}224$ & $206{\to}215$ & 214 & 4 / 3 \\
\midrule
AlphaEdit & Meta-Llama-3-8B & Sequential & $208{\to}210$ & $120{\to}210$ & $209{\to}212$ & $109{\to}207$ & 203 & 5 / 2 \\
CrispEdit & Qwen2.5-7B      & Sequential & $40{\to}41$   & $27{\to}42$   & $35{\to}39$   & $16{\to}38$   & 36  & 6 / 2 \\
AdaPE     & Qwen2.5-7B      & Sequential & $202{\to}204$ & $200{\to}204$ & $198{\to}202$ & $192{\to}199$ & 197 & 7 / 3 \\
SPHERE    & Qwen2.5-7B      & Sequential & $212{\to}210$ & $177{\to}210$ & $221{\to}210$ & $169{\to}199$ & 196 & 9 / 20 \\
\bottomrule
\end{tabular}
\end{table}

In sequential editing, Mid-Balance increases the number of joint successes $O\cap D\cap A$ for all four editors. The gains are $+98$ for AlphaEdit, $+22$ for CrispEdit, $+7$ for AdaPE and $+30$ for SPHERE ($+2.2$ to $+30.6$ percentage points). Most of each net gain comes from the corresponding native list $O_N$ ($94/98$, $20/22$, $5/7$ and $27/30$). Under Reset the count rises for three editors and stays the same for AdaPE. Which copies account for these changes? When we pool the four sequential runs, the count for $O\cap D$ rises ($495 \to 664$, a change of $+169$), while the count for $O\cap A$ changes by much less, $634 \to 644$ ($+10$). The corresponding change for $O\cap D\cap A$ is $486 \to 643$ ($+157$).
The number of requests in $O\cap D$ increased more than the number in $O\cap A$ for AlphaEdit ($109 \to 210$ vs.\ $204 \to 207$), CrispEdit ($16 \to 40$ vs.\ $32 \to 39$) and SPHERE ($172 \to 210$ vs.\ $205 \to 199$). AdaPE gained equally on both ($198 \to 204$ and $193 \to 199$). The two sets $O\cap D$ and $O\cap A$ overlap, so their gains cannot be added. With batch resets, the three improvements over baseline were also concentrated on $O\cap D$ ($+127$, $+25$ and $+12$, compared with $0$, $+1$ and $+2$ on $O\cap A$).

On $A$ alone, pooling the four editors gives the same total for both rules under Reset ($694 \to 694$, with $8$ gains and $8$ losses) and sequential editing ($663 \to 663$, with $27$ gains and $27$ losses). These totals count editor--request pairs on a common set of $320$ requests. Individual editors can move in different directions. For sequential SPHERE on $A$, successes fall from $221$ to $210$ ($9$ gained and $20$ lost). Of the $20$ losses, $19$ fail just one neighborhood prompt. The number of neighborhood prompts passed falls from $507$ to $497$ out of $640$. For CrispEdit, even on $O$ the native editor passes only $46/320$ requests under Reset and $40/320$ under sequential editing.
For CrispEdit, Mid-Balance raises the number of sequential edits that pass all four checks on $D$ from $27$ to $42$, contributing to the increase ($16 \to 38$) in $O\cap D\cap A$. Of the $539$ neighborhood prompts answered correctly before editing, the number still correct falls from $472$ to $366$. Under Reset the number of successes on $D$ also rises ($36 \to 48$), while the number retained among the same $539$ prompts falls from $495$ to $421$. Together, the results for AlphaEdit, its SPHERE extension, AdaPE and CrispEdit show that the choice of intermediate-channel coordinates matters across implementations. The differences between scalings motivate testing gain folding on the full preprocessing pipelines in Section~\ref{sec:tools}.

\section{Shared-Target Configuration Transfer on the 1.5B Model}
\label{app:transfer}

To test whether settings transfer across versions, we selected $(\tau, \lambda)$ on the original $O$ and reused them on $L$ and $F$ with the targets held fixed. On Qwen2.5-1.5B-Instruct we used our hard-projection adaptation of AlphaEdit, resetting after each batch and supplying all floating-point versions $\{O, L, F\}$ with the original target vectors. We designed this follow-up after examining the main results on 960 requests and fixed all choices on the development set before evaluating the test set. We did not preregister the study publicly.
We continue along the same greedily deduplicated CounterFact sequence (seed \texttt{12232027}, Appendix~\ref{app:protocol-data}) to obtain two new splits of 320 requests each. We use $[1408, 1728)$ for development and $[1728, 2048)$ for testing. Neither split shares requests with the other or with the earlier records $[0, 1408)$, which include the 960 main requests. Sampling disjoint sets from one benchmark does not ensure statistical independence.
We divide each split of 320 requests into five batches of 64. We write the 64 requests in a batch jointly on each floating-point version $O, L, F$, solving in FP64 and writing back in BF16 at layers 4--8. After scoring the batch, we restore the pre-edit BF16 weights. As in the main Reset experiment, each batch uses targets $Z$ fitted on $O$. We compute background moments and projectors separately on each version and choose working coordinates without task labels (Appendix~\ref{app:protocol-editors}).

For each method in $\{N, E, H, G\}$, we evaluate the nine settings $(\tau, \lambda) \in \{0.01, 0.02, 0.04\} \times \{1, 10, 100\}$ on the development set. We select a setting separately for each of the 12 method--copy pairs. The criterion is the number of requests that pass all four checks on that copy ($\mu > 0$ on each, with ties counted as failures). We do not optimize $O \cap L \cap F$. If settings tie for the highest count, we first minimize the $L_1$ distance $|\log_2(\tau / 0.02)| + |\log_{10}(\lambda / 10)|$ from the default $(0.02, 10)$ in grid steps. We break any remaining ties by minimizing $|\log_2(\tau / 0.02)|$, then $\tau$, then $\lambda$.
Under this locked rule, all four methods select $(0.04, 10)$ on $O$, each breaking a two-way grid tie at its top development count ($180, 180, 181, 180$ of $320$ for $N, E, H, G$). On $L$, $N, H, G$ retain $(0.04, 10)$ while $E$ shifts to $(0.04, 1)$. On $F$, $N$ and $H$ shift to $(0.04, 1)$ and $E$ shifts to $(0.02, 1)$, whereas $G$ remains at $(0.04, 10)$.
For $G$ the same setting $(0.04, 10)$ wins on every version, but on each of $O$, $L$ and $F$ another setting attains the same count. When we omit each development batch in turn and repeat selection, $(0.04, 10)$ wins for $G$ in $2/5$ folds on $O$, $5/5$ on $L$ and $3/5$ on $F$. The common choice for $G$ thus depends on how we resolve ties among settings with similar scores.

Because all four methods select $(0.04, 10)$ on $O$, reusing each method's choice on $O$ gives exactly the same settings as assigning every method the pair selected by $N$ on $O$. Table~\ref{tab:transfer} compares three policies on the held-out requests $[1728, 2048)$. Transfer uses each method's selection on $O$ for all $\{O, L, F\}$. Reselected repeats selection separately for each copy. Default uses the main setting $(0.02, 10)$. Reselecting on the development set need not improve test accuracy.
We run each distinct configuration once per method and copy. When two policies select the same settings they share the output. This happens for all four methods on $O$, for $N$ and $H$ on $L$, and for $G$ on all three versions. Every method, including $N$, can reuse the settings chosen on $O$. On the same $320$ development requests, tuning only on $O$ requires $9$ evaluations per method ($45$ batches), compared with $27$ ($135$ batches) for separate tuning. This reduces the number of grid evaluations by a factor of three. Labeling costs and total runtime, which includes shared preparation and target fitting, need not fall by the same factor.

\begin{table}[t]
\caption{Held-out Qwen2.5-1.5B per-batch reset outcomes on $[1728, 2048)$ ($320$ requests, requiring strict $\mu > 0$ on all four checks with ties failing). Columns $O, L, F$ report single-copy passes, OLF reports three-copy joint passes ($O \cap L \cap F$), Flip counts requests with at least one probe decision flip on $L$ or $F$ relative to own $O$ (counted once per request), and Loss counts requests passing own $O$ that fail on $L$ or $F$. Sharing $N$'s $O$ choice coincides identically with Transfer for all methods, and Reselected reuses Transfer outputs on $O$ (all methods), $L$ ($N, H$), and all three copies ($G$).}
\label{tab:transfer}
\begin{center}
\setlength{\tabcolsep}{3.5pt}
\begin{tabular}{@{}llrrrrrr@{}}
\toprule
Regime & Method & $O$ & $L$ & $F$ & OLF & Flip & Loss \\
\midrule
Transfer & $N$ & 209 & 207 & 208 & 202 & 15 & 7 \\
Transfer & $E$ & 208 & 209 & 212 & 205 & 13 & 3 \\
Transfer & $H$ & 210 & 207 & 209 & 207 & 5 & 3 \\
Transfer & $G$ & 209 & 207 & 210 & 207 & 4 & 2 \\
\midrule
Reselected & $N$ & 209 & 207 & 206 & 200 & 17 & 9 \\
Reselected & $E$ & 208 & 209 & 209 & 205 & 11 & 3 \\
Reselected & $H$ & 210 & 207 & 209 & 206 & 7 & 4 \\
Reselected & $G$ & 209 & 207 & 210 & 207 & 4 & 2 \\
\midrule
Default & $N$ & 207 & 196 & 206 & 191 & 28 & 16 \\
Default & $E$ & 208 & 207 & 207 & 205 & 10 & 3 \\
Default & $H$ & 209 & 206 & 207 & 205 & 8 & 4 \\
Default & $G$ & 209 & 205 & 206 & 204 & 6 & 5 \\
\bottomrule
\end{tabular}
\end{center}
\end{table}

On the held-out set, the gap in joint successes ($G{-}N$) narrows from $+13$ at the default $(0.02, 10)$ to $+5$ at $(0.04, 10)$, the setting selected on $O$ (Table~\ref{tab:transfer}). On this split and grid, $N$ still loses original successes whether we reuse settings from $O$ or tune each copy separately. Under Transfer, $N$ and $G$ agree on every binary check ($0/1$) on $O$ after editing, across all $320$ test requests. They thus pass the same $209$ requests, although their margins can differ.
With these identical decisions on $O$, Transfer $G$ gains $5$ joint successes and loses $0$ on $O \cap L \cap F$ relative to Transfer $N$. It also retains more of its successes on $O$ across copies and produces fewer flips. Reselecting on $F$ reduces joint success for both $N$ and $H$. Transfer $G$ then gains $7$ and loses $0$ against Reselected $N$, again with identical decisions on $O$. Transfer $H$ and $G$ pass exactly the same $207$ requests in $O \cap L \cap F$. On this split the layerwise correction already captures all of the gain over $N$, so the joint success count does not distinguish $H$ from $G$.

Two test batches account for the entire gain of Transfer $G$ over Transfer $N$. The differences in joint successes across the five batches are $+2, 0, +3, 0, 0$. Each is nonnegative, and omitting any one batch leaves a net gain of $+2$ to $+5$. Against Reselected $N$, the differences are $+2, +1, +3, 0, +1$, with a leave-one-batch-out range of $+4$ to $+7$.
On the $313/320$ requests whose pre-edit four-check decisions match across $\{O, L, F\}$, joint passes are $200$ for Transfer $N$, $205$ for Transfer $G$, and $198$ for Reselected $N$. Raising the strict pass threshold from $\mu > 0$ to $\mu > 0.05$ on every probe leaves the full-split joint totals for Transfer $N$, Transfer $G$, and Reselected $N$ unchanged. Excluding any request where either compared method has $|\mu| \le 0.05$ on any copy and probe narrows $G$'s net edge to $+4$ against both baselines (denominators $315$ vs.\ Transfer $N$ and $312$ vs.\ Reselected $N$).
Table~\ref{tab:transfer} illustrates the distinction between passing on a copy and retaining an original success. Under Transfer, $N$ and $G$ pass the same number of requests on $L$, but the count shared with the original ($O \cap L$) rises from $203$ to $207$. Transfer $E$ has the most successes on $F$ alone, yet fewer joint successes and more flips. Of the $640$ neighborhood prompts per copy, Transfer $G$ passes $(505, 505, 505)$ on $(O, L, F)$ and Transfer $N$ passes $(505, 507, 504)$. Thus $G$ trails $N$ by two neighborhood prompts on $L$.
We inspected the $5$ joint successes that Transfer $G$ gains over Transfer $N$ on these $320$ test requests. This post hoc comparison concerns a different set from the $7$ gains over Reselected $N$. It is also separate from the $17/13$ breakdown of the $18$ requests that passed on the original but failed on SQ in the Qwen2.5-7B sequential run (Appendix~\ref{app:robustness-reps}). On the requests examined here, Transfer $N$ fails only neighborhood checks. Of the $5$ requests, $4$ passed all the relevant neighborhood checks before editing. Thus we cannot attribute every gain to preventing collateral damage.

\section{Which Failures Recur Under Isolated Tool Scales?}
\label{app:matching}

\subsection{Matching the same request across three original runs}
\label{app:match-design}

Figure~\ref{fig:match}b compares records across runs we had already examined. We matched each full-copy outcome post hoc to the corresponding records from both isolated-scale runs. Neither pipeline was rerun with the other tool's scales. Each run used native editing with hard projection, batch resets and targets fixed on the original at $(\tau,\lambda)=(0.02,10)$. The synthetic control, isolated tool scales and full preprocessing pipelines used the same 640 requests per model in the same order. We checked request IDs, groups, batches and positions within batches before applying the four strict margin tests. Requiring success in all three runs on the original left 1,105 model--request pairs drawn from 500 distinct requests. We excluded the later transfer split and the sequential runs.

For each eligible pair, let $f_L,f_F$ indicate failures on the full copies and $s_L,s_F$ failures under the corresponding isolated scales. We count one event per failing copy. The seven pairs that fail on both copies therefore contribute fourteen events. Across $2\cdot 1{,}105=2{,}210$ trials, $38$ pairs account for $45$ failures. Of these 45 failures, isolated scaling reproduces 27 with only the same tool's scales, 2 with only the other tool's scales and 12 with either set of scales. Neither set reproduces the remaining 4. Thus we count $27+12=39$ matches for the same tool and $2+12=14$ for the other tool. In the reverse comparison, 39 of 41 failures under isolated scaling recur on the corresponding full copy. In all 39 cases the four binary decisions agree, although the margins may differ.

\begin{table}[htbp]
\centering
\caption{\textbf{Where the overlap occurs.} Starts counts model--request pairs, whereas all other columns count model--request--tool events. Columns Full and Scale only report losses under each protocol. Same and Other restrict to full-tool losses and check the matched or crossed isolated-scale outcome. The last two columns partition Same by failing probe type, where Write includes the rewrite and paraphrase and Locality covers the two neighborhood probes. No matched event fails both types. Groups are disjoint, whereas the bottom sensitivity rows apply separate restrictions to the pooled sample.}
\label{tab:match-sens}
\small\setlength{\tabcolsep}{3pt}
\begin{tabular*}{\linewidth}{@{\extracolsep{\fill}}lrrrrrrrr@{}}
\toprule
Condition & Starts & Full & Scale only & Same & Other & Gap & Write & Locality \\
\midrule
Pooled & 1105 & 45 & 41 & 39 & 14 & 25 & 25 & 14 \\
\midrule
Qwen 1.5B & 383 & 21 & 20 & 19 & 3 & 16 & 12 & 7 \\
Qwen 7B & 438 & 15 & 15 & 14 & 6 & 8 & 10 & 4 \\
Llama 8B & 284 & 9 & 6 & 6 & 5 & 1 & 3 & 3 \\
\midrule
Group 1 & 562 & 14 & 11 & 10 & 2 & 8 & 5 & 5 \\
Group 2 & 543 & 31 & 30 & 29 & 12 & 17 & 20 & 9 \\
\midrule
Pre-edit agreement & 1093 & 44 & 41 & 39 & 14 & 25 & 25 & 14 \\
Neighbors pass before editing & 1094 & 41 & 38 & 36 & 12 & 24 & 25 & 11 \\
Original margins above $0.1$ & 1094 & 38 & 35 & 33 & 13 & 20 & 24 & 9 \\
\bottomrule
\end{tabular*}

\end{table}

\paragraph{Which requests determine the overlap gap?}
The difference between the two overlap counts is
\begin{equation}
 \sum (f_Ls_L+f_Fs_F)-\sum(f_Ls_F+f_Fs_L)
 =\sum(f_L-f_F)(s_L-s_F).
 \label{eq:pair-diff}
\end{equation}
The two overlap counts differ only on pairs for which exactly one full copy fails and exactly one isolated copy fails. Of the 31 pairs that fail on just one full copy, 20 fail only with $L$ in both comparisons and five only with $F$. None switch tools. Both isolated copies fail on two pairs and both pass on four. Any attempt to identify the failing tool must count all 31 pairs, including these six ambiguous cases. Since $26/31$ full-copy failures involve $L$ alone, always choosing $L$ would already give 26 correct answers. Our comparison measures the overlap between failure sets. It does not establish the accuracy of a classifier. Matching versus crossing the scales gives overlaps of $29/33$ versus $7/33$ for $L$ and $10/12$ versus $7/12$ for $F$. Weighting the two tools equally gives $85.6\%$ and $39.8\%$.

\paragraph{A synthetic scale control on the exact same starts.}
The three models contribute $383,438,284$ eligible pairs, respectively. Under the synthetic continuous control $\mathrm C$, the corresponding failure counts are $19,13,193$. Of these, $7,4,4$ also fail on $L$ and $2,4,3$ on $F$. On Llama, all 193 failures under the synthetic control involve only write checks. The seven overlaps with the full copies involve four distinct requests. All four decisions agree in two of these seven request--tool pairs. A control with many failures can therefore identify the same requests while failing on different prompts.

\paragraph{Sensitivity to the initial margins.}
The last three rows of Table~\ref{tab:match-sens} apply separate filters. The first requires identical pre-edit decisions across seven records (the three originals and $L,F,L_S,F_S$). The second requires both neighborhood checks to pass before editing in all seven. The third requires every post-edit margin on all three originals to exceed $0.1$ in mean log probability. If we also require pre-edit agreement on the synthetic control, $1{,}092$ original successes remain. The overlap counts are still $39$ versus $14$ among $44$ failures. Agreement in sign allows small differences in margins. The number of failures is small, especially on Llama, where the gap falls to one event. This comparison cannot fully disentangle tool calibration, changes to other layers, background estimation and rounding.

\paragraph{Sensitivity to the edited batches.}
Within each request group we sample five batches with replacement. For each batch we keep all models, copies and prompts together. We enumerate the $5^{10}$ ordered resamples by grouping repeated draws and retaining their multiplicities. The central $95\%$ of the resulting distribution spans $21$--$29$ events for the overlap difference. For the difference in overlap rates, the central $95\%$ interval is $44.0$--$72.2$ percentage points, using the number of full-copy failures in each draw as the denominator. Every draw contains at least one failure. Omitting one batch at a time gives a difference of $21$--$24$ events. These ranges describe sensitivity to the request batches at the observed models, scales and calibration. They do not measure variation across a population of tools or checkpoints.

\paragraph{Sensitivity to score ties.}
As a post-hoc check, we take the smallest absolute post-edit margin across the four probes on each of the seven copies (three original runs, two full tools, and two isolated scalings). Excluding ties leaves 1,089 eligible model--request pairs and 26 full-tool losses, of which matched and crossed scales reproduce 24 and seven, respectively. Requiring every absolute margin to exceed $0.1$ leaves 1,069 pairs and 20 losses, with matched and crossed overlaps of 20 and six, and no remaining Llama losses. These filters retain the originally recorded scores while selecting requests far from the decision boundary.

\subsection{Restoring space and cost under actual intermediate scales}
\label{app:scale-arms}

\paragraph{Construction.}
For layers 4--8 we extract the column scales $s$ of $D$ from the full tool replay. We apply $(D,U)\mapsto(DS,S^{-1}U)$ to the original BF16 weights, leaving all other parameters, including $\Gamma$ and $\Wgate$, unchanged. The scales here come from tool calibration, unlike the synthetic controls in Appendix~\ref{app:controlled}. By isolating the intermediate channels, we omit the upstream rescaling of the up projection and its intermediate cast. We transport the original moment as $S^{-1}CS^{-1}$ in FP64 and fix the original targets. On each physical copy, all four arms receive identical inputs before the first write. Later keys and residuals can diverge as updates accumulate within a batch.

\begin{table}[htbp]
\centering
\caption{\textbf{Layer 4, before the first write.} Summary statistics of the actual diagonal of $S$ on the down projection. Counts report the protected directions under the original and scaled native rules together with the remaining writable dimension on the scaled copy. Rank alone does not identify a subspace.}
\label{tab:isolated-geometry}
\small\setlength{\tabcolsep}{3pt}
\begin{tabular*}{\linewidth}{@{\extracolsep{\fill}}llrrrrrr@{}}
\toprule
Model & Scale & Geometric mean & Min. & Max. & $O$ protected & Scaled protected & Writable \\
\midrule
Qwen 1.5B & $L_S$ & 0.353 & 0.143 & 7.031 & 3682 & 8690 & 270 \\
 & $F_S$ & 0.832 & 0.447 & 2.234 & 3682 & 4821 & 4139 \\
\midrule
Qwen 7B & $L_S$ & 0.242 & 0.087 & 11.500 & 2083 & 12608 & 6336 \\
 & $F_S$ & 0.651 & 0.148 & 6.781 & 2083 & 4174 & 14770 \\
\midrule
Llama 8B & $L_S$ & 0.695 & 0.377 & 2.656 & 22 & 63 & 14273 \\
 & $F_S$ & 0.772 & 0.559 & 1.805 & 22 & 40 & 14296 \\
\bottomrule
\end{tabular*}

\end{table}

\paragraph{Across the five edited layers.}
At each layer we divide the absolute difference in native writable dimensions under $L_S$ and $F_S$ by the layer width. The mean gaps over layers 4--8 are 21.09, 25.63 and 0.22 percentage points on Qwen 1.5B, Qwen 7B and Llama 8B, respectively. The two Qwen models also show larger differences in failure overlap (Table~\ref{tab:match-sens}). This comparison describes dimension alone. Subspaces of equal dimension can still differ in orientation.

In scaled coordinates, $R,M$ use $S\mathcal V$ and $V,N$ use $\mathcal V'$. The penalty is $\lambda\|S^{-1}x'\|^2$ for $R,V$ and $\lambda\|x'\|^2$ for $M,N$. Restoration uses reference information that Algorithm~\ref{alg:frame} does not need. \textbf{Recovery under isolated scaling.} We paired archived outcomes at damping 10 by model, request and tool for the 1,105 original successes in Figure~\ref{fig:match}b. Among the 39 failures reproduced by isolated scaling, 20 passed under $M$ but failed under $V$, three showed the reverse, and ten passed under both. All 33 passed under $R$. Of the six that failed under both single interventions, four passed under $R$, all with isolated SQ scales. Across all 2,210 trials, $M$, $V$ and $R$ recovered 32, 14 and 39 of the 41 native failures and introduced eight, 17 and two new failures, respectively. This left 17, 44 and four failures.

\begin{table}[htbp]
\centering
\caption{\textbf{Paired changes underlying Table~\ref{tab:intervene}.} All contrasts measure differences in loss counts over the shared original starts across both damping levels within a run. Regained and Lost track transitions from $M$ to $N$, so their difference equals $L_M-L_N$. Omit one gives the range after dropping one of the ten batches. Resample gives the central $95\%$ of the empirical distribution of ten-batch sums drawn with replacement from all ten batches, paired within each model and scale. The interaction term is $\mathcal I=L_N-L_V-L_M+L_R$. Sites reports counts failing write probes alone, neighborhood probes alone, or both, in that order.}
\label{tab:paired-arms}
\footnotesize\setlength{\tabcolsep}{2pt}
\begin{tabular*}{\linewidth}{@{\extracolsep{\fill}}llrrrrrrrrrr@{}}
\toprule
Model & Scale & $\lambda$ & Regained & Lost & $M{-}N$ & Omit one & Resample & $M{-}V$ & $\mathcal I$ & $M$ sites & $N$ sites \\
\midrule
Qwen 1.5B & $\mathrm{C}$ & 10 & 69 & 10 & $+59$ & $[48,58]$ & $[44,74]$ & $+65$ & $-70$ & 75/2/0 & 6/12/0 \\
 &  & 1 & 3 & 11 & $-8$ & $[-10,-6]$ & $[-15,0]$ & $-6$ & $-4$ & 3/3/0 & 0/14/0 \\
 & $L_S$ & 10 & 2 & 13 & $-11$ & $[-12,-9]$ & $[-16,-5]$ & $-15$ & $-9$ & 1/4/0 & 11/5/0 \\
 &  & 1 & 1 & 14 & $-13$ & $[-13,-10]$ & $[-20,-6]$ & $-7$ & $+2$ & 2/3/0 & 9/9/0 \\
 & $F_S$ & 10 & 1 & 2 & $-1$ & $[-1,0]$ & $[-3,0]$ & $-4$ & $-3$ & 0/1/0 & 2/0/0 \\
 &  & 1 & 2 & 0 & $+2$ & $[1,2]$ & $[0,5]$ & $-2$ & $-5$ & 1/1/0 & 0/0/0 \\
\midrule
Qwen 7B & $\mathrm{C}$ & 10 & 23 & 4 & $+19$ & $[15,19]$ & $[10,29]$ & $+28$ & $-23$ & 28/4/0 & 5/7/1 \\
 &  & 1 & 2 & 6 & $-4$ & $[-5,-2]$ & $[-10,1]$ & $-1$ & $0$ & 2/2/1 & 0/9/0 \\
 & $L_S$ & 10 & 1 & 8 & $-7$ & $[-8,-4]$ & $[-16,1]$ & $-6$ & $-1$ & 1/1/0 & 7/2/0 \\
 &  & 1 & 2 & 8 & $-6$ & $[-7,-3]$ & $[-14,1]$ & $-5$ & $-3$ & 2/2/0 & 6/4/0 \\
 & $F_S$ & 10 & 0 & 5 & $-5$ & $[-5,-2]$ & $[-11,0]$ & $-4$ & $+1$ & 0/1/0 & 3/3/0 \\
 &  & 1 & 1 & 5 & $-4$ & $[-5,-1]$ & $[-11,1]$ & $-2$ & $+1$ & 1/1/0 & 3/3/0 \\
\midrule
Llama 8B & $\mathrm{C}$ & 10 & 5 & 0 & $+5$ & $[4,5]$ & $[2,8]$ & $+194$ & $-8$ & 197/0/0 & 192/0/0 \\
 &  & 1 & 0 & 2 & $-2$ & $[-2,-1]$ & $[-5,0]$ & $0$ & $0$ & 0/2/0 & 0/4/0 \\
 & $L_S$ & 10 & 2 & 1 & $+1$ & $[0,2]$ & $[-2,4]$ & $-2$ & $-5$ & 2/2/0 & 2/1/0 \\
 &  & 1 & 2 & 0 & $+2$ & $[1,2]$ & $[0,5]$ & $+5$ & $-2$ & 2/4/0 & 2/2/0 \\
 & $F_S$ & 10 & 0 & 2 & $-2$ & $[-2,-1]$ & $[-5,0]$ & $-4$ & $+1$ & 0/0/0 & 1/1/0 \\
 &  & 1 & 1 & 0 & $+1$ & $[0,1]$ & $[0,3]$ & $+1$ & $-2$ & 1/2/0 & 1/1/0 \\
\bottomrule
\end{tabular*}

\end{table}

\paragraph{Reference variation and denominators.}
For each run in Table~\ref{tab:intervene}, we compare damping levels on requests that pass on the original at both levels. The synthetic and isolated-scale runs give identical lists for both Qwen models. On Llama the lists contain 283 and 286 requests, respectively, and share 281. On these 281 requests, $L_M-L_N$ for $\mathrm C,L_S,F_S$ takes values $+5,+1,-1$ under strong damping and $-2,+2,+1$ under weak damping. Figure~\ref{fig:match}b holds damping fixed instead and retains the $284$ Llama pairs that pass on the original in all three runs. We measure the layer-4 residual $\|Y-\Delta D' K'\|_F/\|Y\|_F$ before writeback and average over all ten batches, including requests that failed on the original.

On 7B, both runs on the original model use the same type of accelerator. The hashes of the weights after each layer write agree in all 100 cases. On Llama, the synthetic and isolated-scale runs use different accelerators. The ten target sets and five protected dimensions agree, but all five moment digests on the original and all 100 hashes of the weights after writeback differ. At damping 10 the original pass count rises from 286 to 288 (two losses and four gains). At damping 1 it falls from 356 to 353 (four losses and one gain). These differences cannot be attributed to a particular hardware cause from this comparison alone. Even $R$ can lose a few original successes on copies with non-dyadic scales, so small differences on Llama warrant caution.

\paragraph{What changes across scales?}
On Qwen 1.5B under $\mathrm C$ and strong damping, the difference of $+59$ corresponds to 69 gains and ten losses when moving from $M$ to $N$. With $L_S$ on the same model, the direction reverses, with two gains and thirteen losses. The ranking of the two single-factor interventions also depends on damping. Under $\mathrm C$ the $M{-}V$ differences in failure counts across the three models change from $+65,+28,+194$ with strong damping to $-6,-1,0$ with weak damping. Even when changing the penalty alone causes many more failures than changing the subspace alone, keeping the scaled subspace may help little. On Llama with strong damping, $M{-}V$ is 194 while $M{-}N$ is only five. The per-request and per-batch records also give the corresponding results for each damping level's own set of original successes.

\subsection{Do the same requests recover?}
\label{app:trace}

Figure~\ref{fig:match}b counts failures separately for each tool in a post hoc analysis. Joint success counts each of the 1,105 original model--request pairs once, even if the request fails on both copies. Under $N$, a pair fails if either full copy fails. Seven pairs fail on both, so the 45 failures involve 38 distinct pairs. We call a pair \emph{traced} if a tool's isolated scales reproduce a failure on its full copy. Five pairs satisfy this criterion for both tools, so the 39 matched failures identify 34 of the 38 pairs.

For each rule, we re-evaluate the pass checks on the archived scores for $O,L,F$, including the original copy. Across these same 1,105 pairs, a recovery turns a failure into a joint pass, a loss turns a joint pass into a failure, and the net change is their difference. Recoveries on the traced subset are included in the overall recovery count.

\begin{table}[htbp]
\centering
\caption{\textbf{Recoveries and new losses on the same requests.} Arrows indicate switching from native editing $N$ to each listed rule on the fixed list from \S\ref{sec:matching}. A joint pass requires passing all four checks on all three copies, and each row counts both directions of change. Traced reports joint passes among pairs whose native failure recurred under the matching isolated scales.}
\label{tab:trace}
\small\setlength{\tabcolsep}{3pt}
\begin{tabular*}{\linewidth}{@{\extracolsep{\fill}}lrc rrr rr r@{}}
\toprule
Model & Starts & Rule & Recovered & Lost & Net & Joint passes & Failures & Traced \\
\midrule
Qwen 1.5B & 383 & $E$ & 16 & 5 & $+11$ & $363\to 374$ & $20\to 9$ & 14/18 \\
 &  & $H$ & 18 & 2 & $+16$ & $363\to 379$ & $20\to 4$ & 16/18 \\
 &  & $G$ & 18 & 1 & $+17$ & $363\to 380$ & $20\to 3$ & 16/18 \\
\midrule
Qwen 7B & 438 & $E$ & 10 & 0 & $+10$ & $426\to 436$ & $12\to 2$ & 10/12 \\
 &  & $H$ & 8 & 1 & $+7$ & $426\to 433$ & $12\to 5$ & 8/12 \\
 &  & $G$ & 7 & 1 & $+6$ & $426\to 432$ & $12\to 6$ & 7/12 \\
\midrule
Llama 8B & 284 & $E$ & 5 & 47 & $-42$ & $278\to 236$ & $6\to 48$ & 3/4 \\
 &  & $H$ & 2 & 1 & $+1$ & $278\to 279$ & $6\to 5$ & 1/4 \\
 &  & $G$ & 2 & 1 & $+1$ & $278\to 279$ & $6\to 5$ & 1/4 \\
\midrule
All & 1105 & $E$ & 31 & 52 & $-21$ & $1067\to 1046$ & $38\to 59$ & 27/34 \\
 &  & $H$ & 28 & 4 & $+24$ & $1067\to 1091$ & $38\to 14$ & 25/34 \\
 &  & $G$ & 27 & 3 & $+24$ & $1067\to 1091$ & $38\to 14$ & 24/34 \\
\bottomrule
\end{tabular*}

\end{table}

Both gain-aware rules yield 1,091 joint successes, each passing just one pair that the other misses. Under $E$, Llama accounts for 47 of the 52 new losses. Under $G$, the Qwen models contribute 23 of the 24 net gains. The choice of reference set affects the comparison on Llama. Table~\ref{tab:trace} requires success in all three runs on the original used for matching, whereas Table~\ref{tab:main_tools} covers all 15 Reset batches. Switching from $N$ to $G$ improves retention on the matched list ($278\to279$) but reduces it on the full native list ($404\to402$).

\section{Reusing Settings When the Copy Supplies Its Own Targets}
\label{app:independent}

\subsection{What travels to the other copies?}
\label{app:ind-design}

In the Reset comparison in Table~\ref{tab:main_tools}, all copies use targets fitted on the original. We now test whether the editor can reuse the selected settings when those targets are unavailable. Given only the current copy, the settings and the usual data, the editor fits targets \emph{independently} on each version. The editing requests, six context templates and optimization procedure are identical across versions (Appendix~\ref{app:protocol-editors}). The prompts and background corpus remain paired.

We reuse the development and test splits from Appendix~\ref{app:transfer}, each in five batches of 64 requests. These splits and the preceding three groups of 320 have no request IDs in common. The same 1,600 distinct requests serve all models. We use seed 12232027 for the split and 1223 for computation. After the earlier experiments, we fixed the protocol internally before starting the new runs. We saved the choices made on the development set for each checkpoint before evaluating it on the test set. The 1.5B study used the same lists but shared its targets, so it supplies no third test of independent target fitting.

For each floating-point version $X\in\{O,L,F\}$, we estimate background moments from its own forward pass. We edit layers 4--8 by hard projection, solve in FP64, write back in BF16 and restore the unedited weights between batches. We fit $Z_X$ on the unedited version $X$ for each batch. Given the same copy, batch and split, all rules and settings can share those targets. The target records identify the batch, copy, model, context and protocol. The projection records identify the physical representation, working rule and cutoff for each spectrum and basis. We can reuse a spectrum when a scalar correction gives an algebraically equivalent solution. Editing $L,F$ independently requires no targets or projector from the original model. We use known tool scales to construct the copies. The working coordinates depend only on the current weights and normalization gains.

\paragraph{Selection.}
For each method and copy, we choose the setting that passes all four checks on the largest number of development requests. We search the grid
\[
 (\tau,\lambda)\in\{0.01,0.02,0.04\}\times\{1,10,100\}.
\]
Ties break lexicographically by minimizing $(a+b,a,\tau,\lambda)$, where $a=|\log_2(\tau/0.02)|$ and $b=|\log_{10}(\lambda/10)|$. This search runs $3\cdot4\cdot9\cdot5=540$ batch evaluations per model. On $O$, the selected development pass counts in $N,E,H,G$ order are $221,220,220,220$ on 7B and $173,174,174,175$ on 8B, with no held-out outcomes entering selection. Because each search maximizes single-copy passes, per-copy reselection need not maximize the three-copy intersection.

\paragraph{Four policies.}
Under Reuse, each method applies its settings from $O$ to both preprocessed copies. Under Reselection, it searches the same grid on the same development requests separately for each copy. The default policy uses $(0.02,10)$ everywhere. All three fit targets $Z_X$ locally. To isolate the effect of refitting targets, a fourth policy keeps the Reuse settings but supplies $Z_O$. In switching from $Z_X$ to $Z_O$, we hold the background, basis and scoring procedure fixed on each copy and reuse the same result on $O$. After we remove duplicate test runs, the four policies require 155 distinct batch evaluations on 7B and 190 on 8B. These counts alone do not measure end-to-end speedup.

\begin{table}[htbp]
\centering
\caption{\textbf{What changes when the source of the settings or targets changes?} All policies evaluate the same 320 held-out requests per model. Columns $O,L,F$ report single-copy passes, $J$ counts the three-copy intersection, and Flips counts requests with any binary probe verdict change. All / Tools counts passes on reused $N$'s original pass list (229 and 178 requests), first across all three copies and then across the two tool copies alone. Lost counts failures on either tool among each row's own $O$ passes, i.e., $|O_m|-|J_m|$. Compared with Reuse, the Shared rows alter only the source of the optimized target vectors.}
\label{tab:copy-policies}
\footnotesize\setlength{\tabcolsep}{1.8pt}
\begin{tabular*}{\linewidth}{@{\extracolsep{\fill}}lllrrrrrrrrrr@{}}
\toprule
Model & Policy & Rule & $(\tau,\lambda)_O$ & $(\tau,\lambda)_L$ & $(\tau,\lambda)_F$ & $O$ & $L$ & $F$ & $J$ & Flips & All / Tools & Lost \\
\midrule
Qwen 7B & Reuse & $N$ & $(0.01,10)$ & $(0.01,10)$ & $(0.01,10)$ & 229 & 219 & 226 & 213 & 25 & 213 / 213 & 16 \\
 &  & $E$ & $(0.01,10)$ & $(0.01,10)$ & $(0.01,10)$ & 228 & 229 & 228 & 224 & 10 & 224 / 225 & 4 \\
 &  & $H$ & $(0.02,10)$ & $(0.02,10)$ & $(0.02,10)$ & 230 & 228 & 231 & 225 & 10 & 225 / 225 & 5 \\
 &  & $G$ & $(0.02,10)$ & $(0.02,10)$ & $(0.02,10)$ & 230 & 227 & 230 & 224 & 11 & 223 / 224 & 6 \\
\addlinespace[3pt]
 & Reselect & $N$ & $(0.01,10)$ & $(0.04,1)$ & $(0.02,10)$ & 229 & 225 & 227 & 221 & 13 & 221 / 221 & 8 \\
 &  & $E$ & $(0.01,10)$ & $(0.01,10)$ & $(0.01,1)$ & 228 & 229 & 228 & 222 & 14 & 222 / 223 & 6 \\
 &  & $H$ & $(0.02,10)$ & $(0.04,10)$ & $(0.01,1)$ & 230 & 227 & 225 & 219 & 20 & 219 / 219 & 11 \\
 &  & $G$ & $(0.02,10)$ & $(0.02,10)$ & $(0.01,1)$ & 230 & 227 & 225 & 221 & 18 & 221 / 221 & 9 \\
\addlinespace[3pt]
 & Shared $Z_O$ & $N$ & $(0.01,10)$ & $(0.01,10)$ & $(0.01,10)$ & 229 & 218 & 224 & 213 & 23 & 213 / 213 & 16 \\
 &  & $E$ & $(0.01,10)$ & $(0.01,10)$ & $(0.01,10)$ & 228 & 231 & 230 & 225 & 11 & 225 / 226 & 3 \\
 &  & $H$ & $(0.02,10)$ & $(0.02,10)$ & $(0.02,10)$ & 230 & 230 & 228 & 226 & 10 & 225 / 225 & 4 \\
 &  & $G$ & $(0.02,10)$ & $(0.02,10)$ & $(0.02,10)$ & 230 & 232 & 228 & 225 & 13 & 225 / 226 & 5 \\
\addlinespace[3pt]
 & Default & $N$ & $(0.02,10)$ & $(0.02,10)$ & $(0.02,10)$ & 229 & 225 & 227 & 216 & 26 & 216 / 219 & 13 \\
 &  & $E$ & $(0.02,10)$ & $(0.02,10)$ & $(0.02,10)$ & 228 & 230 & 229 & 225 & 12 & 224 / 224 & 3 \\
 &  & $H$ & $(0.02,10)$ & $(0.02,10)$ & $(0.02,10)$ & 230 & 228 & 231 & 225 & 10 & 225 / 225 & 5 \\
 &  & $G$ & $(0.02,10)$ & $(0.02,10)$ & $(0.02,10)$ & 230 & 227 & 230 & 224 & 11 & 223 / 224 & 6 \\
\midrule
Llama 8B & Reuse & $N$ & $(0.02,1)$ & $(0.02,1)$ & $(0.02,1)$ & 178 & 176 & 180 & 167 & 28 & 167 / 167 & 11 \\
 &  & $E$ & $(0.04,1)$ & $(0.04,1)$ & $(0.04,1)$ & 179 & 176 & 180 & 169 & 25 & 167 / 168 & 10 \\
 &  & $H$ & $(0.01,1)$ & $(0.01,1)$ & $(0.01,1)$ & 168 & 170 & 174 & 163 & 24 & 160 / 161 & 5 \\
 &  & $G$ & $(0.04,1)$ & $(0.04,1)$ & $(0.04,1)$ & 177 & 177 & 181 & 170 & 21 & 169 / 170 & 7 \\
\addlinespace[3pt]
 & Reselect & $N$ & $(0.02,1)$ & $(0.02,1)$ & $(0.01,1)$ & 178 & 176 & 177 & 167 & 30 & 167 / 167 & 11 \\
 &  & $E$ & $(0.04,1)$ & $(0.02,1)$ & $(0.02,1)$ & 179 & 175 & 180 & 168 & 30 & 166 / 167 & 11 \\
 &  & $H$ & $(0.01,1)$ & $(0.01,1)$ & $(0.02,1)$ & 168 & 170 & 178 & 163 & 28 & 161 / 163 & 5 \\
 &  & $G$ & $(0.04,1)$ & $(0.01,1)$ & $(0.01,1)$ & 177 & 170 & 172 & 160 & 36 & 159 / 160 & 17 \\
\addlinespace[3pt]
 & Shared $Z_O$ & $N$ & $(0.02,1)$ & $(0.02,1)$ & $(0.02,1)$ & 178 & 172 & 177 & 171 & 17 & 171 / 171 & 7 \\
 &  & $E$ & $(0.04,1)$ & $(0.04,1)$ & $(0.04,1)$ & 179 & 176 & 176 & 172 & 15 & 171 / 172 & 7 \\
 &  & $H$ & $(0.01,1)$ & $(0.01,1)$ & $(0.01,1)$ & 168 & 169 & 167 & 166 & 6 & 163 / 163 & 2 \\
 &  & $G$ & $(0.04,1)$ & $(0.04,1)$ & $(0.04,1)$ & 177 & 174 & 176 & 173 & 9 & 173 / 173 & 4 \\
\addlinespace[3pt]
 & Default & $N$ & $(0.02,10)$ & $(0.02,10)$ & $(0.02,10)$ & 135 & 153 & 153 & 132 & 55 & 131 / 146 & 3 \\
 &  & $E$ & $(0.02,10)$ & $(0.02,10)$ & $(0.02,10)$ & 135 & 108 & 114 & 107 & 62 & 104 / 104 & 28 \\
 &  & $H$ & $(0.02,10)$ & $(0.02,10)$ & $(0.02,10)$ & 157 & 158 & 163 & 152 & 26 & 150 / 153 & 5 \\
 &  & $G$ & $(0.02,10)$ & $(0.02,10)$ & $(0.02,10)$ & 158 & 159 & 164 & 154 & 26 & 152 / 154 & 4 \\
\bottomrule
\end{tabular*}

\end{table}

\subsection{Which comparisons support reuse?}
\label{app:ind-pairs}

\paragraph{Where does a new search help?}
Tuning $N$ separately on each copy raises joint passes from 213 to 221 on 7B and leaves 167 on 8B (Tables~\ref{tab:copy-policies} and~\ref{tab:copy-diff}). Reusing the settings for $G$ gives 224 and 170, a lead of three on each model. With settings fixed, paired batch resampling gives central 95\% ranges of $[-2,7]$ and $[-2,9]$ for the differences. Both policies calibrate each copy and fit local targets. The counts of nine and 27 include only grid settings tested on the development set per model and method.

Under identical defaults, $G$ outperforms $N$ by eight joint passes on 7B and 22 on 8B. Tuning on $O$ lowers $N$'s threshold on 7B and reduces its joint passes from 216 to 213, whereas on 8B it lowers $N$'s damping and lifts joint passes from 132 to 167. Original-copy tuning can therefore move joint success in either direction.

\paragraph{Preserving a native approval list.}
We compare $N$ and $G$ with reused settings on the 229 native successes on the original 7B model. The switch recovers 12 requests and loses three on $L$, recovers five and loses one on $F$, and recovers fourteen and loses three when both copies must pass. On 8B (178 native successes), $L$ gains two and loses none, $F$ gains two and loses one, and requiring both gives four gains and one loss. A request can change status on both copies, so the counts need not add up. Under $G$, two sets happen to have the same size on each model. One contains native successes on the original that pass on both copies. The other contains requests that pass on all three versions. They overlap on 223 of 224 requests on 7B and 169 of 170 on 8B.

\paragraph{Explaining an apparent advantage over a simpler rule.}
At the default settings on 8B, $G$ and $H$ differ by two joint passes. After selection the gap widens to seven, but $G$ selects $\tau=0.04$ whereas $H$ selects $0.01$. Among the 165 requests both methods pass on the original, $G$ has a net advantage of two joint successes. The other five come from differences in which requests pass on the original. On 7B, both methods select the same point and $H$ leads by one joint pass. The ordering therefore depends on the model and settings.

\begin{table}[htbp]
\centering
\caption{\textbf{Paired differences in joint passes on the full holdout.} Unmarked methods reuse their own selected settings with local targets, subscript $\mathrm{ret}$ denotes per-copy reselection, and subscript $O$ on a method denotes shared targets at unchanged settings. For left minus right, Gain and Loss count joint passes unique to the left or right method, and Common and Starts decompose the net difference by~\eqref{eq:start-decomp}. The last two columns report the leave-one-batch-out range and the central $95\%$ of the empirical distribution of resampled totals.}
\label{tab:copy-diff}
\footnotesize\setlength{\tabcolsep}{2pt}
\begin{tabular*}{\linewidth}{@{\extracolsep{\fill}}llrrrrrrrr@{}}
\toprule
Model & Contrast & Gain & Loss & Net & Common & Starts & Batches 1--5 & Omit one & Resample \\
\midrule
Qwen 7B & $G{-}N$ & 14 & 3 & $+11$ & $+11$ & $0$ & $1,\,2,\,5,\,1,\,2$ & $[6,10]$ & $[6,18]$ \\
 & $G{-}E$ & 2 & 2 & $0$ & $-1$ & $+1$ & $1,\,0,\,0,\,0,\,-1$ & $[-1,1]$ & $[-3,3]$ \\
 & $G{-}H$ & 1 & 2 & $-1$ & $0$ & $-1$ & $1,\,0,\,0,\,0,\,-2$ & $[-2,1]$ & $[-6,3]$ \\
 & $G{-}N_{\rm ret}$ & 6 & 3 & $+3$ & $+3$ & $0$ & $1,\,2,\,1,\,-1,\,0$ & $[1,4]$ & $[-2,7]$ \\
 & $N_{\rm ret}{-}N$ & 9 & 1 & $+8$ & $+8$ & $0$ & $0,\,0,\,4,\,2,\,2$ & $[4,8]$ & $[2,14]$ \\
\addlinespace[3pt]
 & $N{-}N_{O}$ & 2 & 2 & $0$ & $0$ & $0$ & $0,\,0,\,-1,\,1,\,0$ & $[-1,1]$ & $[-3,3]$ \\
 & $E{-}E_{O}$ & 1 & 2 & $-1$ & $-1$ & $0$ & $0,\,0,\,-1,\,-1,\,1$ & $[-2,0]$ & $[-4,2]$ \\
 & $H{-}H_{O}$ & 2 & 3 & $-1$ & $-1$ & $0$ & $-2,\,0,\,-1,\,0,\,2$ & $[-3,1]$ & $[-6,5]$ \\
 & $G{-}G_{O}$ & 1 & 2 & $-1$ & $-1$ & $0$ & $0,\,0,\,-1,\,0,\,0$ & $[-1,0]$ & $[-3,0]$ \\
\midrule
Llama 8B & $G{-}N$ & 4 & 1 & $+3$ & $+2$ & $+1$ & $1,\,0,\,-1,\,0,\,3$ & $[0,4]$ & $[-2,9]$ \\
 & $G{-}E$ & 6 & 5 & $+1$ & $+2$ & $-1$ & $0,\,-1,\,0,\,1,\,1$ & $[0,2]$ & $[-2,4]$ \\
 & $G{-}H$ & 10 & 3 & $+7$ & $+2$ & $+5$ & $1,\,2,\,3,\,-1,\,2$ & $[4,8]$ & $[1,12]$ \\
 & $G{-}N_{\rm ret}$ & 4 & 1 & $+3$ & $+2$ & $+1$ & $1,\,0,\,-1,\,0,\,3$ & $[0,4]$ & $[-2,9]$ \\
 & $N_{\rm ret}{-}N$ & 0 & 0 & $0$ & $0$ & $0$ & $0,\,0,\,0,\,0,\,0$ & $[0,0]$ & $[0,0]$ \\
\addlinespace[3pt]
 & $N{-}N_{O}$ & 2 & 6 & $-4$ & $-4$ & $0$ & $-1,\,0,\,2,\,-2,\,-3$ & $[-6,-1]$ & $[-11,4]$ \\
 & $E{-}E_{O}$ & 3 & 6 & $-3$ & $-3$ & $0$ & $-1,\,0,\,1,\,-2,\,-1$ & $[-4,-1]$ & $[-7,2]$ \\
 & $H{-}H_{O}$ & 1 & 4 & $-3$ & $-3$ & $0$ & $-1,\,0,\,-1,\,0,\,-1$ & $[-3,-2]$ & $[-5,-1]$ \\
 & $G{-}G_{O}$ & 2 & 5 & $-3$ & $-3$ & $0$ & $-1,\,0,\,-1,\,-1,\,0$ & $[-3,-2]$ & $[-5,-1]$ \\
\bottomrule
\end{tabular*}

\end{table}

\paragraph{What a target switch can change.}
Table~\ref{tab:copy-diff} holds the hyperparameters fixed to isolate the effect of refitting targets. On 8B, the 177 requests that $G$ passes on the original stay fixed by design. Refitting targets increases the number of passes on each copy individually, yet across all three versions it adds two joint successes and loses five. On 7B, $G$ gains one joint success and loses two. For $N$ on 7B, two gains offset two losses.

\paragraph{Dependence within an edit batch.}
Each update is shared by 64 requests, so we assess sensitivity at the batch level. We omit one batch at a time and also enumerate all $5^5$ ordered samples of five batches drawn with replacement. The central 95\% range of the paired sums describes variation conditional on the observed batches and selected settings.

\subsection{Where the disagreements go}
\label{app:transitions}
A request can fail on every copy for different reasons. To distinguish these cases from identical failures, we paired the archived probe margins for Table~\ref{tab:reuse} by request after evaluation. Each request either passes on every copy, fails identically on every copy, or receives different decisions on at least one probe. Reproducing the editing runs from scratch requires licensed checkpoints and corpora.

\begin{table}[htbp]
\centering
\caption{\textbf{Paired outcomes on the same 320 requests per model.} Rows report native reuse and columns report gain-folded reuse.}
\label{tab:states}
\small\setlength{\tabcolsep}{3.8pt}
\begin{tabular}{lrrrrrrrr}
\toprule
&\multicolumn{4}{c}{Qwen2.5-7B}&\multicolumn{4}{c}{Llama-3.1-8B}\\
\cmidrule(lr){2-5}\cmidrule(lr){6-9}
$N\to G$ & All pass & Flip & Same failure & Total & All pass & Flip & Same failure & Total \\
\midrule
All pass &210&2&1&213&166&1&0&167\\
Flip &14&4&7&25&4&19&5&28\\
Same failure &0&5&77&82&0&1&124&125\\
\midrule
Total &224&11&85&320&170&21&129&320\\
\bottomrule
\end{tabular}
\end{table}
On 7B, six gains arise from writing alone and eight from the neighborhood alone, whereas all three losses involve the neighborhood. On 8B, every gain and loss involves writing alone.

\paragraph{Eligibility before editing.}
We first retain requests for which every copy fails the direct rewrite but passes both neighborhood checks before editing. This gives $189\to197$ joint passes out of 227 on 7B and $150\to153$ out of 230 on 8B. Further requiring a strict preference for the old answer on both rewrite prompts gives $182\to188$ out of 218 and $141\to144$ out of 220. We apply both filters after editing, leaving the original batches intact.

\end{document}